\documentclass{article}

\usepackage{iclr2027/iclr2027_conference,times}

\usepackage{latexsym}
\usepackage[table]{xcolor}
\usepackage{graphicx}
\usepackage{mathtools}
\usepackage{amssymb}
\usepackage{bbm}
\usepackage{amsmath}
\usepackage{amsthm}
\usepackage{tabularx}
\usepackage{multirow,threeparttable,booktabs,makecell,adjustbox}
\usepackage[mathscr]{euscript}
\usepackage{caption}
\usepackage{tcolorbox}
\usepackage{subcaption}
\usepackage{enumitem}
\usepackage[T1]{fontenc}
\usepackage{microtype}
\usepackage{algorithm}
\usepackage{algpseudocode}
\usepackage{inconsolata}
\usepackage{wrapfig}
\usepackage{hyperref}
\usepackage{url}
\usepackage{xcolor}
\definecolor{revisioncolor}{HTML}{000000}

\tcbuselibrary{skins,breakable,theorems}
\tcbset{
  enhanced,
  attach boxed title to top left={
    yshift=-3mm,
    yshifttext=-1mm,
    xshift=3mm
  },
  boxed title style={size=small}
}

\newtheorem{theorem}{Theorem}[section]

\newtheorem{definition}{Definition}[section]

\newtheorem{corollary}{Corollary}[section]
\newtheorem{lemma}[theorem]{Lemma}
\newcommand\bs\boldsymbol

\newcounter{mybox}
\renewcommand{\themybox}{\thesection.\arabic{mybox}}
\newtcolorbox{mybox}[1][]{
  colback=gray!5,
  colframe=violet,
  fonttitle=\bfseries,
  before upper={\refstepcounter{mybox}},
  title={Box~\themybox
    \if\relax\detokenize{#1}\relax\else: #1\fi},
}

\title{Trust-region Constraint Improves Continual Learning of Self-distillation Fine-tuning}

\author{Yiteng Mao, Wendi Li, Sharon Li \\
University of Wisconsin--Madison \\
\texttt{\{mao85, wli679, sharon.li\}@wisc.edu}
}

\iclrfinalcopy

\begin{document}

\maketitle

\lhead{Preprint}
\begin{abstract}
  Continually adapting large language models to new domains risks erasing capabilities acquired during pretraining. Self-Distillation Fine-Tuning (SDFT) mitigates this problem by using a demonstration-conditioned version of the model as an on-policy teacher. We show, however, that although this teacher is substantially closer to the student than one-hot supervision on average, its teacher--policy divergence remains strongly heavy-tailed across model families and adaptation domains. A controlled down-weighting intervention further shows that high-divergence teachers contribute disproportionately to forgetting. Motivated by this finding, we introduce Trust-Region Constrained Self-Distillation Fine-Tuning (TRSD), which constructs a sample-wise trust-region-constrained teacher distribution that remains faithful to the demonstration-conditioned teacher while limiting its divergence from the current student. 
  Formulated over the $f$-divergence family, TRSD induces distinct teacher-distribution geometries for forward KL, reverse KL, and squared Hellinger distance without requiring an additional model forward pass beyond SDFT. 
  Across tool use, scientific question answering, and medical reasoning, TRSD improves instruction-following over SDFT, generally without requiring weaker task accuracy.
  These gains persist under sequential adaptation and broad hyperparameter sweeps.
  Our results establish teacher calibration as an important principle for continual self-distillation.
  Code is available at \url{https://github.com/RicharMd/TRSD}.
  \end{abstract}
\vspace{-0.5em}
\section{Introduction}

Foundation models are increasingly adapted to new domains, knowledge, and skills after pretraining, making continual learning an important requirement for their deployment~\citep{delange2021continual,wang2023trace}. However, learning from new data can overwrite previously acquired capabilities. Supervised fine-tuning (SFT), the standard approach for learning from expert demonstrations, directly trains the model toward externally provided responses. Because these responses form concentrated targets that may lie far from the model's current distribution, SFT can induce substantial model changes and severe catastrophic forgetting~\citep{yang2024selfdistillation,shenfeld2025razor}.

Self-Distillation Fine-Tuning (SDFT)~\citep{sdft} provides an approach to alleviating this problem. Instead of training directly on the original expert response, SDFT trains the model to match the teacher distribution on self-sampled on-policy completions, where the teacher distribution is generated by the student model itself, conditioned on the question and a ground-truth demonstration. 
Compared with the one-hot target used by SFT, the resulting teacher is expressed through the model's own distribution and remains substantially closer to its current policy. This enables SDFT to acquire the new task while preserving more of the model's existing capabilities.

In this work, we take a closer look at the teacher constructed by SDFT. Although the divergence between the teacher and student distribution is considerably smaller than that induced by the one-hot SFT target on average, we find that this divergence remains strongly heavy-tailed across training demonstrations. Most demonstrations produce a teacher close to the current policy, but a small fraction induces exceptionally large shifts and contributes disproportionately to the overall divergence. We further find that suppressing these high-divergence examples reduces forgetting without degrading new-task performance. These results link SDFT's residual forgetting to the long tail of its teacher--policy divergence.

This finding further motivates us to adaptively regulate the teacher distribution.
We introduce \emph{Trust-Region Constrained Self-Distillation Fine-Tuning} (TRSD), which preserves the learning signal introduced by conditioning on the expert demonstration while constraining how far the resulting teacher may deviate from the current policy. Consequently, teacher distributions that are already close to the student remain largely unchanged, whereas excessive teacher shifts are adaptively reduced. 
We further extend the formulation to $f$-divergence. Different choices of divergences induce distinct trust-region teacher distributions together with corresponding local budget calibrations, yielding a unified family of constrained self-distillation objectives.

Under both single-task and sequential adaptation on tool use, scientific question answering, and medical reasoning, we evaluate whether TRSD acquires the new skill and whether the model's original instruction-following remains afterward. 
Across Qwen2.5-7B-Instruct~\citep{qwen25} and InternLM2.5-7B-Chat~\citep{internlm25}, in all single-task comparisons, TRSD improves instruction-following over SDFT, with comparable or better task accuracy. Under sequential adaptation, after the final Medical stage, Qwen2.5 shows stronger prior-task retention while incoming Medical accuracy stays within 0.7 points or improves by up to 3.6 points, with InternLM2.5 exhibiting the same overall trend.

Our main contributions are listed as follows: (1) We identify a heavy-tailed divergence between teacher distribution and student model in SDFT across different model families and adaptation domains, and show through a controlled intervention that suppressing its tail reduces forgetting without compromising new-task learning. (2) We introduce Trust-Region Constrained Self-Distillation (TRSD), which adaptively calibrates the teacher distribution through a divergence-constrained projection, directly limiting excessive teacher--policy shifts while preserving informative conditioning signals.
(3) We instantiate our approach with forward-KL, reverse-KL, and squared-Hellinger divergences. The experiments demonstrate consistent gains over SDFT objectives in both single-task and sequential adaptation, with robustness across a broad hyperparameter sweep.

\section{Preliminaries}
\label{sec:preliminaries}

We briefly review the adaptation objectives and notation used throughout the paper. Let $\pi_{\theta_0}$ denote the pretrained reference model and $\pi_\theta$ the model being adapted, initialized at $\theta=\theta_0$. Each example $(x,c)\sim\mathcal D$ consists of an input $x$ and an expert demonstration $c$.

\paragraph{Supervised fine-tuning.}
Supervised fine-tuning (SFT) learns directly from the expert demonstration:
\begin{equation}
\mathcal L_{\mathrm{SFT}}(\theta)
=
-\mathbb E_{(x,c)\sim\mathcal D}
\left[\sum_{t=1}^{|c|} \log \pi_\theta(c_t\mid x,c_{<t})\right]  
= \mathbb E_{(x,c)\sim\mathcal D}
\left[
\sum_{t=1}^{|c|}
D_{\mathrm{KL}}\!\left(
\delta_{c_t}
\,\middle\|\,
\pi_\theta(\cdot\mid x,c_{<t})\right)\right].
\label{eq:sft}
\end{equation}
At each demonstrated prefix $(x,c_{<t})$, this objective can be regarded to converge $\pi_\theta$ to a one-hot target distribution
$\delta_{c_t}$, even when multiple continuations may be valid. 

\paragraph{Self-Distillation Fine-Tuning.}
Self-Distillation Fine-Tuning (SDFT)~\citep{sdft} replaces the one-hot supervision used in SFT with a soft target distribution induced by the model itself. Specifically, the teacher is conditioned on both the input and the expert demonstration, using a prompt such as \textit{``<Question> This is an example for a response to the question: <Demonstration>. Now answer with a response of your own, including the thinking process:''}. This defines a demonstration-conditioned target distribution $\pi_{\theta_0}(v\mid x,c,y_{<t})$, which captures the information in the demonstration through the model's own predictive distribution rather than through a single one-hot target. SDFT then matches the current policy to this distribution along trajectories sampled from the policy itself:
\begin{equation}
\mathcal L_{\mathrm{SDFT}}(\theta)=\mathbb{E}_{\substack{(x,c)\sim\mathcal D\
y\sim\pi_\theta(\cdot\mid x)}}
\left[
\frac{1}{|y|}
\sum_{t=1}^{|y|}
D_{\mathrm{KL}}\left(
\pi_{\theta_0}(v\mid x,c,y_{<t})\Vert \pi_{\theta}(v\mid x,y_{<t})
\right)
\right].
\label{eq:sdft}
\end{equation}
Thus, compared with SFT, SDFT provides a softer target distribution and trains on trajectories closer to the model's own distribution, which can reduce forgetting during continual fine-tuning.

\section{Revisiting the Teacher Distribution in SDFT}
\label{sec:analyses}

In this section, we revisit the demonstration-conditioned teacher in SDFT. We first provide a local analysis linking target divergence to forgetting, explaining why the in-distribution teacher of SDFT is less destructive than the one-hot target of SFT (\S\ref{sec:analyses-forget}). We then show that this advantage conceals a pronounced heavy tail in the per-example teacher--policy divergence (\S\ref{sec:analyses-tail}). Finally, a controlled down-weighting study shows that suppressing this tail reduces forgetting without degrading new-task performance (\S\ref{sec:analyses-downweight}), motivating us to reconsider how the SDFT teacher itself is constructed.

\subsection{Low-Divergence Targets Preserve Pretrained Capabilities}
\label{sec:analyses-forget}

SDFT has been shown to reduce forgetting without compromising, or even improving substantially, new-task accuracy relative to SFT. 
At initialization, the teacher distribution is obtained by conditioning the base model on the demonstration $c$, whereas SFT trains toward an external one-hot target. The SDFT teacher therefore reshapes probability mass already represented by the model rather than concentrating all supervision on a single external sequence. This suggests that the distance between the fine-tuning target and the base policy can be a key determinant of forgetting. The following result formalizes this relationship in the local regime.

\begin{lemma}[Forgetting is controlled by target divergence, See Proofs in Appendix~\ref{apd:forget}]
    \label{lemma:forget}
    Let $\pi_{\theta_0}$ be the base model and $p(\cdot\mid x)$ the target distribution on new-task inputs. Define the drift on old-capability inputs as  $\Phi(\theta):=\mathbb{E}_{x\sim\mu_{\mathrm{old}}}D_{\mathrm{KL}}\!\left(\pi_{\theta_0}(\cdot\mid x)\Vert\pi_\theta(\cdot\mid x)\right)$, which also controls changes in bounded old-capability metrics through Pinsker's inequality. Define the mean target divergence as $\epsilon:=\mathbb{E}_{x\sim\mu_{\mathrm{new}}}D_{\mathrm{KL}}\!\left(p(\cdot\mid x)\Vert\pi_{\theta_0}(\cdot\mid x)\right)$. Let $F_{\mathrm{old}}$ and $F_{\mathrm{new}}$ be the Fisher information matrices induced by $\mu_{\mathrm{old}}$ and $\mu_{\mathrm{new}}$ at $\theta_0$. Under the regularity conditions, suppose fine-tuning reaches the target through a sufficiently small update $\Delta\theta=\theta-\theta_0$ in $\mathcal R:=\operatorname{range}(F_{\mathrm{new}})$. Then
 \begin{equation}
 \Phi(\theta) \le\kappa\,\epsilon+O(\epsilon^{3/2}), \qquad\kappa
    := \max_{v\in\mathcal R\setminus\{0\}}
    \frac{v^\top F_{\mathrm{old}}v}
         {v^\top F_{\mathrm{new}}v}.
    \label{eq:mainbound}
    \end{equation}
    \end{lemma}

The bound factorizes forgetting into a task-geometry constant $\kappa$, which is determined by the alignment between old- and new-task curvature, and the target divergence $\epsilon$ from the base model, the factor an algorithm controls. At fixed geometry, forgetting scales \emph{linearly} in $\epsilon$, so it is the choice of fine-tuning target that determines how much prior capability survives. This is exactly where SDFT and SFT part ways. SFT regresses toward the one-hot $\delta_{c}$, which sits far outside $\pi_{\theta_0}$ and yields a large $\epsilon$, incurring proportionally large forgetting. The SDFT teacher instead reshapes the probability mass already represented by the base model. Without forcing all probability onto a single demonstrated answer as SFT does, the SDFT target stays much closer to the base model's original distribution.
Fine-tuning against such a low-divergence, on-policy target is thus what lets SDFT preserve pretrained capabilities, and it directly motivates the experiments in Sec.~\ref{sec:analyses-tail}: despite this overall tendency, can SDFT still produce target distributions that deviate substantially from the original model?

\subsection{SDFT Exhibits a Long-Tailed KL-Divergence Distribution}
\label{sec:analyses-tail}

The previous subsection identifies the target divergence $\epsilon$ as a key quantity governing forgetting. This raises a natural empirical question: how large is this divergence under SDFT, and does its low-divergence tendency hold uniformly across training examples? To answer this, we examine the per-example target divergence for SDFT and SFT using Qwen2.5-7B-Instruct~\citep{qwen25}; corresponding experiments on InternLM2.5-7B-Chat~\citep{internlm25} are provided in Appendix~\ref{app:internlm-motivation}.
Following SDFT~\citep{sdft}, we consider three adaptation domains: Tool Use, Science Q\&A, and Medical, and we use IFEval to evaluate instruction-following retention after training. 
The detailed setting can be found in \S\ref{sec:experimental-settings}.

\begin{figure}[t!]
    \centering
\includegraphics[width=\linewidth]{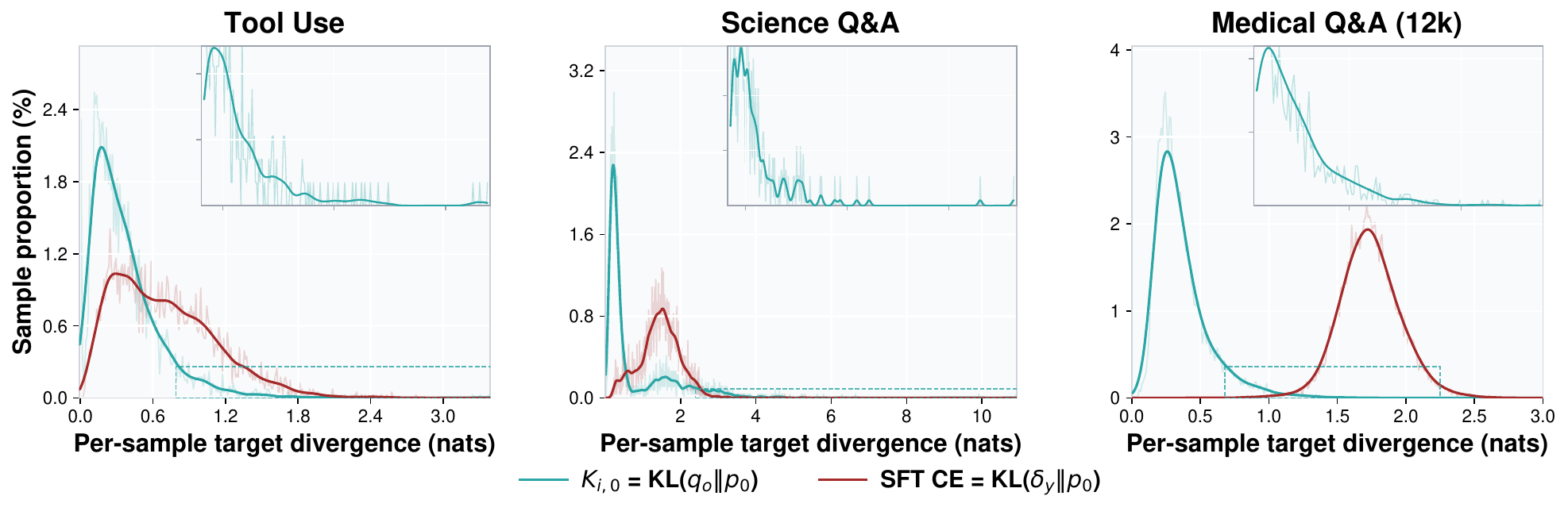}
\vspace{-1cm}
\caption{Per-sample target-divergence distributions for SDFT and SFT on Qwen2.5-7B-Instruct across three domains. Solid curves show Gaussian-smoothed proportions, faint curves show raw bins, and insets magnify the right tails. Corresponding InternLM2.5-7B-Chat results appear in Appendix Figure~\ref{fig:k0-ce-distribution-internlm}.}
    \vspace{-0.3cm}
    \label{fig:k0-ce-distribution}
\end{figure}

Figure~\ref{fig:k0-ce-distribution} compares the empirical distributions of the target divergence induced by SDFT and SFT. Across both model families and all three domains, SDFT shifts the distribution toward substantially smaller values than SFT, confirming its target-proximity advantage. Nevertheless, each SDFT distribution retains a pronounced right tail, with a small fraction of demonstrations inducing much larger shifts than the majority. The recurrence of this pattern across models and domains suggests that it is not specific to a single setting. This recurring pattern motivates us to examine whether suppressing the influence of high-divergence demonstrations can further reduce forgetting without compromising new-task learning.

\begin{figure}[t!]
    \centering\includegraphics[width=\linewidth]{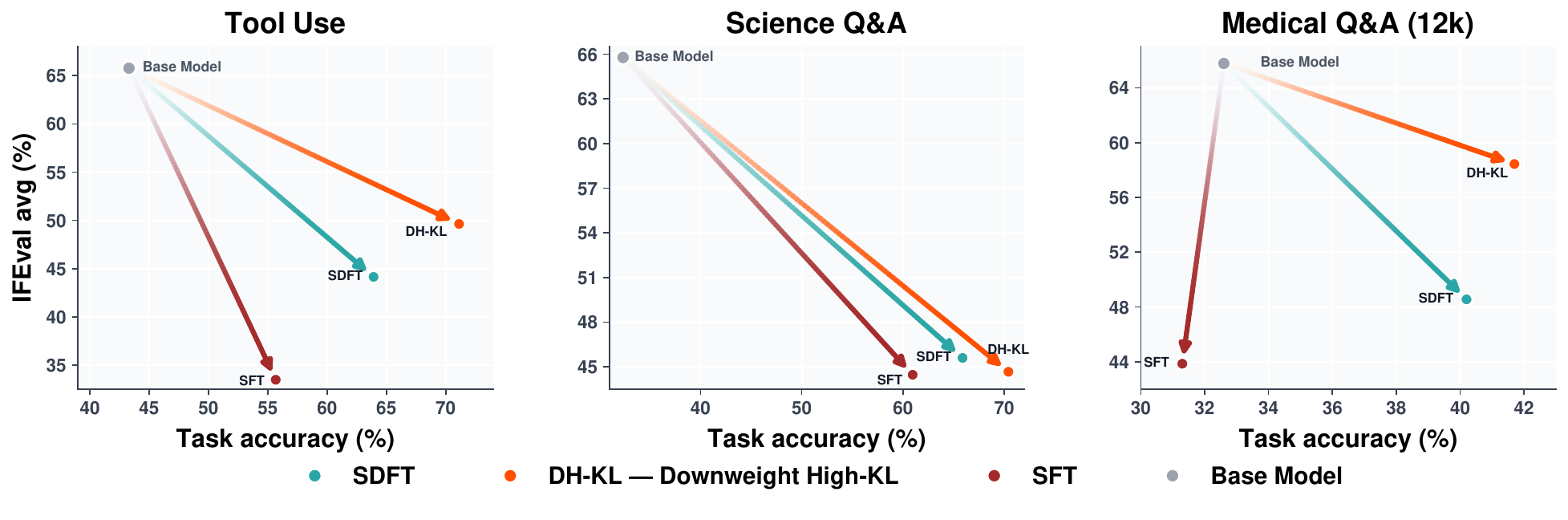}
    \vspace{-1cm}
    \caption{Effect of down-weighting high-divergence examples on Qwen2.5-7B-Instruct. Panels report new-task accuracy and retained IFEval for SFT, SDFT, and high-KL down-weighting (DH-KL) across three domains. Corresponding InternLM2.5-7B-Chat results appear in Appendix Figure~\ref{fig:downweight-performance-internlm}.}
    \vspace{-1cm}
    \label{fig:downweight-performance}
\end{figure}

\subsection{Downweighting High-KL Training Samples Improves Continual Learning}
\label{sec:analyses-downweight}

To test whether the high-divergence tail contributes disproportionately to forgetting, we conduct a simple controlled intervention that \emph{down-weights} the SDFT losses of demonstrations with large $\delta(x,c)$. This intervention preserves the supervision provided by the majority of demonstrations while reducing the influence of extreme teacher shifts. If the tail is an important source of residual forgetting, this targeted suppression should improve retention without compromising new-task learning.
 
Concretely, we rank demonstrations within each batch using their current teacher--policy divergence, denoted by $\delta_\theta(x,c)$, and assign a reduced weight $\gamma\in[0,1)$ to the high-divergence tail with $\delta_\theta(x,c)>\tau_{\mathcal{B}}$,

where $\tau_{\mathcal{B}}$ selects an upper divergence quantile across batch $\mathcal{B}$. This intervention leaves the majority of SDFT supervision unchanged while selectively reducing the influence of extreme teacher shifts. We compare it with vanilla SDFT under otherwise identical settings and evaluate both new-task learning and old-capability retention.

Figure~\ref{fig:downweight-performance} shows a consistent pattern across models and domains. Relative to vanilla SDFT, the selected down-weighting configurations improve retained IFEval performance in all but one case while preserving or increasing new-task accuracy. 
The retention gains are largest on Tool Use and Medical, with average improvements of {4.03} and {5.51} percentage points across the two model families, respectively. Science Q\&A shows a smaller but consistent average gain of {0.31} points. Generally, it mitigates forgetting on IFEval by an average of {3.28} points across the six settings.

These results support our hypothesis that high-divergence demonstrations contribute disproportionately to SDFT's residual forgetting and that suppressing their influence need not compromise new-task learning.

While this prototype verifies the importance of the high-divergence tail, down-weighting remains a coarse intervention: all demonstrations above the threshold receive the same suppression strength, regardless of the extent of their teacher-policy deviation. This motivates our approach in Sec.~\ref{sec:trsd}.

\section{TRSD: Trust-Region Constrained Self-Distillation Fine-tuning}
\label{sec:trsd}

In this section, we propose \textbf{T}rust-\textbf{R}egion constrained \textbf{S}elf-\textbf{D}istillation (\textbf{TRSD}),
which constructs a \emph{trust-region-constrained teacher distribution} with a sample-wise coefficient $\beta$ adaptively controlling how much of the SDFT teacher is retained. 
We first formulate TRSD under forward KL and derive the resulting teacher distribution and calibration coefficient in \S\ref{sec:proximal-teacher}. We then extend the construction to $f$-divergences in \S\ref{sec:trsd-f-divergence}, followed by the online sample-wise calibration and three implemented geometries in \S\ref{sec:trsd-divergences}.

\subsection{Teacher Distribution with a Trust-region Constraint}
\label{sec:proximal-teacher}

To go beyond suppressing all samples with high-divergence by a uniform coefficient, we require the target distribution itself to adapt: when it is far from the current student, the adjustment should be more substantial; when it lies within a prescribed range, meaning that the teacher already deviates little from the student distribution, no adjustment is needed. This motivates us to construct a new teacher distribution $q^\star$ with a trust-region constraint~\citep{schulman2015trust}, which can be obtained by
\begin{equation}
q^\star
=
\operatorname*{arg\,min}_{q}
D_{\mathrm{KL}}\!\left(
q
\Vert
\pi_{\theta_0}(\cdot\mid x,c,y_{<t})
\right)
\quad
\mathrm{s.t.}\quad
D_{\mathrm{KL}}\!\left(
q
\Vert
\pi_\theta(\cdot\mid x,y_{<t})
\right)
\le C.
\label{eq:trsd-kl}
\end{equation}
The objective preserves fidelity to the demonstration-conditioned SDFT teacher, while the constraint keeps the resulting target within the KL neighborhood around the current student defined by $C$. 
According to Lemma~\ref{lemma:forget}, the constrained KL divergence between the teacher distribution and the student can regulate forgetting.
Thus, this formulation adaptively calibrates the target-to-student divergence to the prescribed range while retaining the fidelity of the teacher supervision signal.
Next, we solve the exact formulation of $q^*$ in Eq.~\eqref{eq:trsd-kl} by introducing a Lagrange multiplier for its trust-region constraint.

\begin{lemma}[Teacher distribution under a forward-KL trust region. Proofs are in Appendix~\ref{app:fwd}.]
\label{lem:trsd-kl-solution}
Assume that $\pi_\theta$ and $\pi_{\theta_0}$ have full support under the formulation in Eq.~\ref{eq:trsd-kl}. The optimal teacher distribution is
\begin{equation}
q_{\beta_C}^\star(v)=Z_{\beta_C}^{-1}
\Bigl[\pi_\theta(v\mid x,y_{<t})\Bigr]^{1-\beta_C}
\Bigl[\pi_{\theta_0}(v\mid x,c,y_{<t})\Bigr]^{\beta_C},
\label{eq:trsd-kl-path}
\end{equation}
where $Z_{\beta}$ is the normalization constant and
$\beta_C = \max\{ \beta\in[0,1]: D_{\mathrm{KL}}\!\left( q_\beta \Vert\pi_\theta(\cdot\mid x,y_{<t}) \right) \le C\}.$
For a small trust-region budget, $\beta_C$ can be approximated by
\begin{equation}
\beta_C \approx \min\{
1, \sqrt{\frac{2C}{s_{\mathrm{KL}}}}
\},
\qquad
s_{\mathrm{KL}}=\operatorname{Var}_{v\sim\pi_\theta} \!\left[ \log\frac{\pi_{\theta_0}(v\mid x,c,y_{<t})} {\pi_\theta(v\mid x,y_{<t})}\right].
\label{eq:trsd-kl-beta}
\end{equation}
Thus, the solution geometrically interpolates between the current policy ($\beta=0$) and the original SDFT teacher ($\beta=1$), while respecting the trust-region budget.
\end{lemma}

The lemma solves the teacher distribution in the optimization problem in Eq.~\eqref{eq:trsd-kl} with the calibration of a scalar $\beta$. 
In Eq.~\eqref{eq:trsd-kl-path}, $\beta$ controls how much the teacher distribution shifts from the original SDFT teacher: $\beta=1$ keeps the teacher unchanged, while a smaller $\beta$ moves the target closer to the current student. Equation~\eqref{eq:trsd-kl-beta} determines this coefficient from the divergence budget $C$ and the local curvature $s_{\mathrm{KL}}$.  A large $s_{\mathrm{KL}}$ means that the teacher strongly upweights some tokens while downweighting others, so moving toward it causes the KL divergence to grow rapidly and therefore requires a smaller $\beta$. Conversely, a small $s_{\mathrm{KL}}$ indicates that the teacher only mildly reshapes the current distribution, allowing a larger interpolation step under the same divergence budget.  

TRSD follows the same on-policy training procedure as SDFT: the student samples a completion $y\sim\pi_\theta(\cdot\mid x)$, and the TRSD teacher distribution $q_{\widehat{\beta}_C}^\star$ is constructed at each position using Eqs.~\eqref{eq:trsd-kl-path} and~\eqref{eq:trsd-kl-beta}. Replacing the original SDFT teacher with this distribution gives
\begin{equation}
\mathcal{L}_{\mathrm{TRSD}}^{\mathrm{KL}}(\theta)
=
\mathbb{E}_{\substack{(x,c)\sim\mathcal D\\
y\sim\pi_\theta(\cdot\mid x)}}
\left[
\frac{1}{|y|}
\sum_{t=1}^{|y|}
D_{\mathrm{KL}}\!\left(
\operatorname{sg}[q_{{\beta}_C}^\star]
\Vert
\pi_\theta(\cdot\mid x,y_{<t})
\right)
\right],
\label{eq:kl-loss}
\end{equation}
where $\operatorname{sg}[\cdot]$ denotes the stop-gradient operator. Notably, TRSD requires no additional model forward passes beyond SDFT: $q_{{\beta}_C}^\star$ is obtained directly from the already-computed student and teacher distributions through a lightweight reweighting step. TRSD therefore introduces the trust-region constraint with negligible additional computational overhead while preserving the original SDFT training pipeline.

\subsection{Extension to $f$-Divergence}
\label{sec:trsd-f-divergence}

Although KL divergence is a standard choice for distillation, alternative divergences offer additional flexibility to induce different optimization behaviors~\citep{gu2024minillm,wen2023fdivergence}. 

We capture these choices with the $f$-divergence family. 
\begin{definition}[$f$-divergence class]\label{def:f-div}
Let $a$ and $b$ be probability distributions over $\mathcal V$ with $a\ll b$. For any convex function $f:(0,\infty)\to\mathbb R$ satisfying $f(1)=0$, the corresponding $f$-divergence is $\mathcal D_f(a\Vert b):=\sum_{v\in\mathcal V}b(v)\,f\!\left(\frac{a(v)}{b(v)}\right)$. It is nonnegative and equals zero when $a=b$.
\end{definition}
 
Given that the $f$-divergence~\citep{gu2024minillm,wen2023fdivergence} between the teacher distribution and the student distribution also controls forgetting, as proved in Lemma~\ref{thm:app-fdiv-forgetting} in the appendix, we extend the formulation of the TRSD teacher distribution to f-divergence as follows, 
\begin{equation}
q_f^\star
=
\operatorname*{arg\,min}_{q}
\mathcal D_f\!\left(
q
\Vert
\pi_{\theta_0}(\cdot\mid x,c,y_{<t})
\right)
\quad
\mathrm{s.t.}\quad
\mathcal D_f\!\left(
q
\Vert
\pi_\theta(\cdot\mid x,y_{<t})
\right)
\le C.
\label{eq:trsd-general}
\end{equation}
Similarly, the objective preserves fidelity to the SDFT teacher, while the f-divergence constraint regulates forgetting with $C$. 
Next, we derive the formulation of $q_f^\star$ in the above optimization problem.

\begin{lemma}[Teacher distribution under an $f$-divergence trust region. Proofs are in Appendix~\ref{app:general-proximal-proof}]
    \label{lem:trsd-f-solution}
    Suppose the current student and the demonstration-conditioned teacher have full support. The optimal teacher distribution of Eq.~\ref{eq:trsd-general} can be formulated as
    \begin{equation}
    q^\star_{f,\beta}(v)
    =
    G_{f,\beta,v}^{-1}(-\eta),
    \label{eq:trsd-beta-path}
    \end{equation}
    where
$G_{f,\beta,v}(q(v))
:=
\beta f'\!\left(q(v)/\pi_{\theta_0}(v\mid x,c,y_{<t})\right)
+
(1-\beta)f'\!\left(q(v)/\pi_\theta(v\mid x,y_{<t})\right)$,
$\eta$ enforces the normalization of $q^\star_{f,\beta}$,
$q(v)$ denotes the probability assigned to vocabulary item $v$ by the optimization variable $q$ in Eq.~\eqref{eq:trsd-general},
and $G_{f,\beta,v}^{-1}$ denotes the functional inverse with respect to $q(v)$. The coefficient selected by the trust-region constraint is
    $\beta_{f,C}
    =
    \max\{\beta\in[0,1]:
    \mathcal D_f(q^\star_{f,\beta}\Vert\pi_\theta(\cdot\mid x,y_{<t}))
    \le C\}$.
    For a small trust-region budget, $\beta_{f,C}$ can be approximated by
    \begin{equation}
    \beta_{f,C}
    \approx
    \min\left\{
    1,
    \sqrt{\frac{2C}{s_f}}
    \right\},
    \qquad
    s_f
    :=
    \left.
    \frac{\mathrm d^2}{\mathrm d\beta^2}
    \mathcal D_f\!\left(
    q^\star_{f,\beta}
    \Vert
    \pi_\theta(\cdot\mid x,y_{<t})
    \right)
    \right|_{\beta=0}.
    \label{eq:trsd-f-beta}
    \end{equation}
    \end{lemma}
    Lemma~\ref{lem:trsd-f-solution} derives the TRSD teacher distribution and its locally calibrated coefficient for the $f$-divergence formulation. The complete KKT and local-curvature derivations are provided in Appendix~\ref{app:general-proximal-proof}.

\paragraph{$f$-divergence training objective.}
Using the teacher distribution from Lemma~\ref{lem:trsd-f-solution} in place of the original SDFT teacher gives
\begin{equation}
\mathcal{L}_{\mathrm{TRSD}}^{f}(\theta)
=
\mathbb{E}_{\substack{(x,c)\sim\mathcal D\\
y\sim\pi_\theta(\cdot\mid x)}}
\left[
\frac{1}{|y|}
\sum_{t=1}^{|y|}
\mathcal D_f\!\left(
\operatorname{sg}\!\left[
q^\star_{f,\beta_{f,C}}
\right]
\Vert
\pi_\theta(\cdot\mid x,y_{<t})
\right)
\right].
\label{eq:trsd-loss}
\end{equation}
As in the KL case, $\operatorname{sg}[\cdot]$ holds the TRSD teacher distribution fixed during the student update. When $\beta_{f,C}=1$, this distribution equals the original demonstration-conditioned teacher, recovering the corresponding SDFT objective.

\subsection{Practical Implementation}
\label{sec:trsd-divergences}

\paragraph{Sample-wise calibration.}
\textcolor{revisioncolor}{Because a fixed absolute budget can induce different degrees of adjustment across tasks, divergence geometries, and training stages, we use the online peer-relative budget $C_{\mathcal B}=\frac{1}{2}\rho\bar{s}_f$, where $\bar{s}_f$ is the batch mean of completion-averaged sample curvatures. Completion averaging reduces token-level fluctuations and keeps calibration coherent across semantically coupled tokens. Substituting this budget into Eq.~\eqref{eq:trsd-f-beta} gives a sample-wise $\beta_i$, which we clip to $[\beta_{\min},\beta_{\max}]$ to limit extreme coefficients and preserve a minimum teacher signal. Accordingly, the practical rule guarantees relative rather than literal preservation: lower-curvature samples receive larger $\beta_i$ and weaker adjustment, while clipping can relax strict sample-specific budget satisfaction. Appendix~\ref{app:online} gives the complete rule, and Appendix~\ref{app:calibration-empirics} reports the empirical coefficient, realized-divergence, and batch-composition analyses.}

\begin{wraptable}{r}{0.66\textwidth}
\centering
\caption{TRSD teacher geometries and local curvatures.}
\label{tab:divergence-geometries}
\scriptsize
\setlength{\tabcolsep}{2.5pt}
\renewcommand{\arraystretch}{1.35}
\begin{tabularx}{\linewidth}{@{}>{\raggedright\arraybackslash}p{0.19\linewidth}
                                >{\centering\arraybackslash}X
                                >{\centering\arraybackslash}p{0.34\linewidth}@{}}
\toprule
Divergence / generator
& TRSD teacher $q^\star_{f,\beta}$
& Local curvature $s_f$ \\
\midrule
\makecell[l]{Forward KL\\$f(u)=u\log u$}
& $Z_\beta^{-1}(p_\theta^t)^{1-\beta}(q_0^t)^\beta$
& $\displaystyle
\operatorname{Var}_{v\sim p_\theta^t}
\!\left[
\log\frac{q_0^t(v)}{p_\theta^t(v)}
\right]$ \\
\makecell[l]{Reverse KL\\$f(u)=-\log u$}
& $(1-\beta)p_\theta^t+\beta q_0^t$
& $\displaystyle
\sum_{v\in\mathcal V}
\frac{\left(q_0^t(v)-p_\theta^t(v)\right)^2}
{p_\theta^t(v)}$ \\
\makecell[l]{Squared Hellinger\\$f(u)=\frac12(\sqrt{u}-1)^2$}
& \hspace{16pt}$\displaystyle
Z_\beta^{-1}\big((1-\beta)\sqrt{p_\theta^t}
+\beta\sqrt{q_0^t}\big)^2$
& $\displaystyle
1-
\left(
\sum_{v\in\mathcal V}
\sqrt{p_\theta^t(v)q_0^t(v)}
\right)^2$ \\
\bottomrule
\end{tabularx}
\parbox{\linewidth}{\scriptsize
$p_\theta^t:=\pi_\theta(\cdot\mid x,y_{<t})$ is the current student,
$q_0^t:=\pi_{\theta_0}(\cdot\mid x,c,y_{<t})$ is the
demonstration-conditioned teacher, and $Z_\beta$ is the normalization
constant.}
\end{wraptable}

\paragraph{Divergence instantiations.}
We instantiate TRSD with forward KL, reverse KL, and squared Hellinger distance. For each choice, substituting its generator into Eq.~\eqref{eq:trsd-beta-path} determines the TRSD teacher distribution $q^\star_{f,\beta,t}$, while the corresponding local curvature provides $s_{f,i}$ used for the online calibration described above. Table~\ref{tab:divergence-geometries} summarizes both quantities. Forward KL follows a geometric path, reverse KL an arithmetic path, and squared Hellinger a path in square-root probability space. Their local curvatures quantify how rapidly each path departs from the current student; Appendices~\ref{app:fwd}--\ref{app:hellinger} define these quantities and derive the corresponding paths. For reverse KL, the exact curvature is Pearson $\chi^2$, while the implemented peer calibration uses the bounded relative-Pearson surrogate in Eq.~\eqref{eq:app-rpe}~\citep{yamada2011relative}. This substitution stabilizes the coefficient without changing the resulting teacher path or training objective.

\section{Experiments}

\subsection{Experimental Settings}
\label{sec:experimental-settings}
We evaluate continual skill acquisition on three domains following SDFT~\citep{sdft}: Science Q\&A using the Chemistry L-3 subset of SciKnowEval~\citep{sci}, Tool Use using ToolAlpaca~\citep{toolalpaca}, and Medical using the stage-1 HuatuoGPT-o1 corpus~\citep{huatuo} for training and held-out Medical Verifiable Problems for evaluation. Skill acquisition is measured by task accuracy, while retention of general instruction-following ability is evaluated on IFEval~\citep{ifeval} using the average of its four standard metrics. We experiment with Qwen2.5-7B-Instruct~\citep{qwen25} and InternLM2.5-7B-Chat~\citep{internlm25}, comparing TRSD against SFT, DFT~\citep{dft}, and SDFT~\citep{sdft}. To isolate the effect of trust-region teacher construction, both SDFT and TRSD are instantiated with forward KL, reverse KL, and squared Hellinger distance. We evaluate both single-task adaptation, where each domain is learned independently from the same initialization, and sequential continual learning over Tool Use, Science Q\&A, and Medical, evaluating the current task, previously learned tasks, and IFEval after each stage.
Appendix~\ref{app:experimental-details} provides the training procedure in Algorithm~\ref{alg:trsd} and the full configurations.

\subsection{Results and Analyses}

\begin{table}[!t]
    \centering
    \caption{Single-task skill acquisition and instruction-following retention on Qwen2.5-7B-Instruct and InternLM2.5-7B-Chat.
    All values are percentages.
    Base denotes the initial model. 
    }
    \label{tab:single-task-main}
    \footnotesize
    \setlength{\tabcolsep}{3.2pt}
    \renewcommand{\arraystretch}{1.05}
    \begin{tabularx}{0.95\textwidth}{@{}ll *{6}{>{\centering\arraybackslash}X} @{}}
    \toprule
    \multirow{2}{*}{Geometry}
    & \multirow{2}{*}{Method}
    & \multicolumn{2}{c}{Tool Use}
    & \multicolumn{2}{c}{Science Q\&A}
    & \multicolumn{2}{c}{Medical} \\
    \cmidrule(lr){3-4}\cmidrule(lr){5-6}\cmidrule(lr){7-8}
    & & Acc. & IFEval & Acc. & IFEval & Acc. & IFEval \\
    \midrule
    \multicolumn{8}{l}{\textit{Qwen2.5-7B-Instruct}} \\
    & Base
      & 43.30 & 65.78 & 32.35 & 65.78 & 32.60 & 65.78 \\
    \addlinespace[1pt]
    & SFT
      & 55.67 & 33.48 & 60.95 & 44.47 & 31.30 & 43.86 \\
    & DFT
      & 56.70 & 45.34 & 61.70 & 49.72 & 32.60 & 48.28 \\
    \midrule
    Forward KL & SDFT
      & 63.92 & 44.14 & 65.88 & 45.60 & 40.20 & 48.56 \\
    \rowcolor{gray!10}
    & \textbf{TRSD (ours)}
      & \textbf{65.98} & \textbf{57.81} & \textbf{68.24} & \textbf{53.06} & \textbf{40.90} & \textbf{60.91} \\
    & \textcolor{revisioncolor}{\textit{TRSD (sweep median)}}
      & \textcolor{revisioncolor}{63.92} & \textcolor{revisioncolor}{47.42}
      & \textcolor{revisioncolor}{67.65} & \textcolor{revisioncolor}{47.12}
      & \textcolor{revisioncolor}{39.00} & \textcolor{revisioncolor}{55.19} \\
    \addlinespace[1pt]
    Reverse KL & SDFT
      & 64.95 & 43.80 & 67.06 & 49.82 & 38.60 & 49.01 \\
    \rowcolor{gray!10}
    & \textbf{TRSD (ours)}
      & \textbf{67.01} & \textbf{55.62} & \textbf{67.65} & \textbf{55.88} & \textbf{42.30} & \textbf{54.73} \\
    & \textcolor{revisioncolor}{\textit{TRSD (sweep median)}}
      & \textcolor{revisioncolor}{64.41} & \textcolor{revisioncolor}{50.19}
      & \textcolor{revisioncolor}{66.50} & \textcolor{revisioncolor}{53.35}
      & \textcolor{revisioncolor}{40.20} & \textcolor{revisioncolor}{54.82} \\
    \addlinespace[1pt]
    Squared Hellinger & SDFT
      & 62.89 & 53.14 & 65.88 & 49.72 & 37.60 & 55.73 \\
    \rowcolor{gray!10}
    & \textbf{TRSD (ours)}
      & \textbf{72.16} & \textbf{58.08} & \textbf{68.05} & \textbf{53.40} & \textbf{40.20} & \textbf{62.77} \\
    & \textcolor{revisioncolor}{\textit{TRSD (sweep median)}}
      & \textcolor{revisioncolor}{64.95} & \textcolor{revisioncolor}{55.52}
      & \textcolor{revisioncolor}{64.30} & \textcolor{revisioncolor}{51.59}
      & \textcolor{revisioncolor}{39.70} & \textcolor{revisioncolor}{56.49} \\
    \midrule
    \multicolumn{8}{l}{\textit{InternLM2.5-7B-Chat}} \\
    & Base
      & 31.96 & 57.56 & 27.02 & 57.56 & 27.40 & 57.56 \\
    \addlinespace[1pt]
    & SFT
      & 55.67 & 32.03 & 33.53 & 46.12 & 28.30 & 44.97 \\
    & DFT
      & 39.18 & 31.71 & 55.42 & 41.50 & 25.40 & 48.64 \\
    \midrule
    Forward KL & SDFT
      & 48.45 & 46.59 & 50.69 & 45.95 & 30.30 & 46.58 \\
    \rowcolor{gray!10}
    & \textbf{TRSD (ours)}
      & \textbf{49.48} & \textbf{50.25} & \textbf{56.80} & \textbf{47.73} & \textbf{30.90} & \textbf{51.65} \\
    \addlinespace[1pt]
    Reverse KL & SDFT
      & 39.18 & 46.39 & 53.85 & 47.27 & 30.20 & 47.29 \\
    \rowcolor{gray!10}
    & \textbf{TRSD (ours)}
      & \textbf{47.42} & \textbf{54.82} & \textbf{57.00} & \textbf{51.22} & \textbf{28.90} & \textbf{51.14} \\
    \addlinespace[1pt]
    Squared Hellinger & SDFT
      & 43.30 & 49.80 & 48.72 & 46.14 & 30.70 & 46.09 \\
    \rowcolor{gray!10}
    & \textbf{TRSD (ours)}
      & \textbf{47.42} & \textbf{53.44} & \textbf{53.85} & \textbf{48.33} & \textbf{30.90} & \textbf{50.92} \\
    \bottomrule
    \end{tabularx}
    \end{table}

\paragraph{Single-task adaptation.}
Table~\ref{tab:single-task-main} compares new-skill acquisition with the retention of general instruction-following capabilities. On Qwen2.5-7B-Instruct, TRSD improves both task accuracy and aggregate IFEval over SDFT across all nine matched domain--geometry comparisons, while also outperforming SFT and DFT. Because each matched pair shares the same divergence objective, these improvements isolate the effect of constraining the original demonstration-conditioned teacher through TRSD. For example, under forward KL on Medical, TRSD raises IFEval from 48.56 to 60.91 while increasing Medical accuracy from 40.20 to 40.90; under squared Hellinger on Tool Use, it improves task accuracy from 62.89 to 72.16 and IFEval from 53.14 to 58.08. The consistency of these gains across all three divergence geometries supports the general $f$-divergence formulation, rather than attributing the benefit to a particular divergence instantiation. InternLM2.5-7B-Chat shows the same overall pattern: TRSD improves IFEval in all nine matched comparisons and task accuracy in eight. The only task-accuracy decrease occurs under reverse KL on Medical, where a 1.3-point reduction is accompanied by a 3.9-point IFEval improvement. Complete InternLM configuration details are provided in Appendix~\ref{app:internlm-single-selected}.

\begin{figure}[t]
    \centering
    \includegraphics[width=\linewidth]{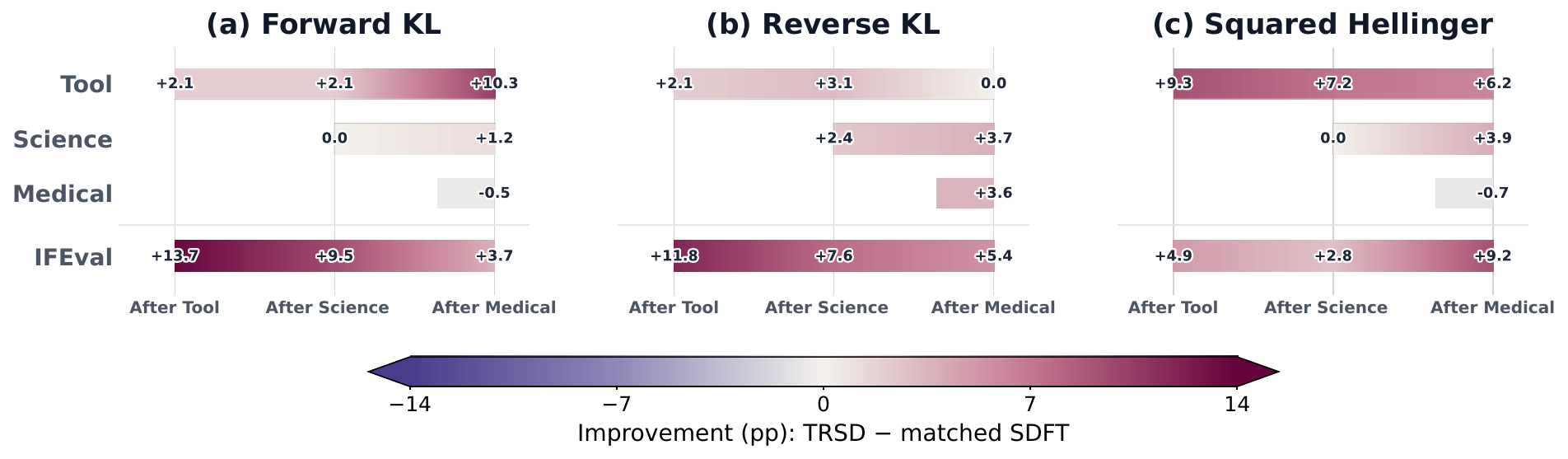}
    \caption{TRSD improvements over matched SDFT during sequential Tool Use $\rightarrow$ Science Q\&A $\rightarrow$ Medical adaptation on Qwen2.5-7B-Instruct. Panels report percentage-point differences for all skills introduced by each stage and for IFEval. Colors are clipped at $\pm14$ points.}
    \label{fig:continual-delta-ribbons}
    \vspace{-14pt}
\end{figure}

\paragraph{Sequential continual learning.}
Figure~\ref{fig:continual-delta-ribbons} reports Qwen2.5-7B-Instruct comparisons with matched SDFT throughout sequential Tool Use $\rightarrow$ Science Q\&A $\rightarrow$ Medical adaptation. SFT and DFT reach 66.86 and 65.09 Science accuracy but retain only 0.99 and 23.08 after Medical, whereas all three TRSD variants retain at least 67.26 while attaining at least 37.20 Medical accuracy (Figure~\ref{fig:continual-delta-lower-envelope-vs-baselines}). \textcolor{revisioncolor}{A 400-response blinded audit shows that this collapse involves losses in both format adherence and underlying task understanding. Supporting analyses are provided in Appendices~\ref{app:continual-baselines}, \ref{app:baseline-collapse}, and~\ref{app:continual-baseline-comparisons}.} Against matched SDFT, after Science training all three TRSD variants improve Tool Use retention and IFEval by up to 7.2 and 9.5 points, while matching or improving Science by up to 2.4 points. After Medical training, none loses Tool Use relative to matched SDFT, and gains in Science retention and IFEval reach 3.9 and 9.2 points; incoming Medical remains within 0.7 points or improves by up to 3.6 points. InternLM2.5-7B-Chat corroborates this pattern: after Science training, all variants improve IFEval by at least 2.8 points, while two of three improve Tool retention, and two improve Science acquisition, by up to 14.4 and 7.7 points, respectively. After Medical training, all variants improve prior Science, incoming Medical, and IFEval; notably, squared-Hellinger SDFT collapses to 0.00\% Science accuracy while TRSD retains 51.87\% (Figure~\ref{fig:continual-delta-ribbons-internlm}). Thus, the retention gains generally do not require weaker acquisition of the incoming task; complete stage-wise grids are reported in Appendices~\ref{app:cross-grid} and~\ref{app:internlm-cross}.

\subsection{\textcolor{revisioncolor}{Robustness and Matched Control Baselines}}
\label{sec:robustness-controls}
\begin{figure}[t]
    \centering
    \includegraphics[width=\linewidth]{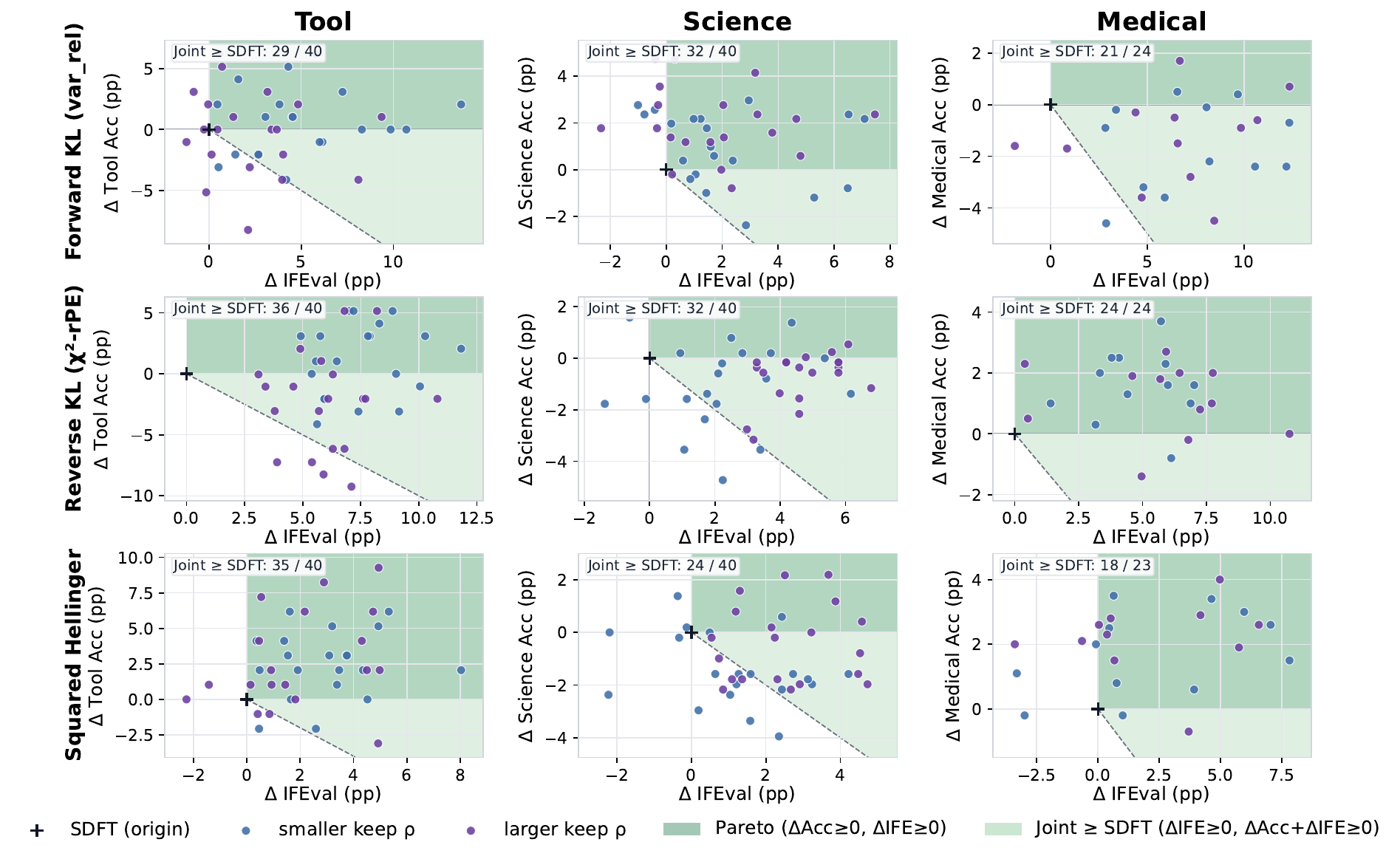}
    \caption{Single-task robustness of TRSD. Dark shading marks $\Delta\mathrm{Acc}\geq0$ and $\Delta\mathrm{IFEval}\geq0$; the combined shaded region marks $\Delta\mathrm{IFEval}\geq0$ and $\Delta J=\frac{1}{2}(\Delta\mathrm{Acc}+\Delta\mathrm{IFEval})\geq0$. }
    \label{fig:single-task-robustness}
    \vspace{-10pt}
\end{figure}

\paragraph{\textcolor{revisioncolor}{Robustness across calibration configurations.}}
On Qwen2.5-7B-Instruct, we examine whether the gains of TRSD depend on isolated hyperparameter choices by sweeping two peer-relative budget scales and the associated clipping grids for every divergence--domain pair. Figure~\ref{fig:single-task-robustness} reports each configuration relative to its matched SDFT baseline in task accuracy and aggregate IFEval. Across the complete sweep, 251 of 311 configurations (80.7\%) improve the retention-aligned joint score over matched SDFT, and 157 configurations (50.5\%) improve both task accuracy and IFEval simultaneously. \textcolor{revisioncolor}{Table~\ref{tab:single-task-main} additionally reports the sweep-median TRSD result for each Qwen task--divergence setting. Relative to matched SDFT, the median improves IFEval in all nine settings by 3.57 points on average, while median task accuracy remains comparable, with none falling more than 1.58 points below matched SDFT.} Every divergence--domain pair contains configurations that improve both metrics, and Appendix~\ref{app:single-task-grids} reports the complete sweep.

\paragraph{\textcolor{revisioncolor}{Comparison with simpler controls.}}
\textcolor{revisioncolor}{Under the Table~\ref{tab:single-task-main} setup, we compare TRSD with two simpler controls. DH-KL (Section~\ref{sec:analyses-downweight}) down-weights the high-divergence tail, while the fixed-global-$\beta$ control applies the mean coefficient realized over the corresponding TRSD trajectory uniformly to every sample. Table~\ref{tab:control-baselines} shows that TRSD achieves higher IFEval and joint score than DH-KL in all nine settings, together with higher task accuracy in the six reverse-KL and squared-Hellinger settings. TRSD also exceeds matched fixed-$\beta$ on both metrics in all nine settings, showing that the gains are not explained solely by a globally weakened SDFT update. Since the matched coefficients are available only after observing the complete TRSD trajectory, Appendix~\ref{app:control-baselines} sweeps pre-specified coefficients under forward KL. The strongest coefficient varies across tasks and metrics, with no single value providing a consistent acquisition--retention trade-off.}

\begin{table}[t]
\centering
\caption{\textcolor{revisioncolor}{Single-task comparison with DH-KL and matched fixed-global-$\beta$ controls on Qwen2.5-7B-Instruct. Acc./IFEval values are percentages. Each fixed coefficient is the mean $\beta_i$ realized over the corresponding TRSD training trajectory.}}
\label{tab:control-baselines}
\footnotesize
\setlength{\tabcolsep}{4.2pt}
{\color{revisioncolor}
\begin{tabular*}{\textwidth}{@{\extracolsep{\fill}}llcccc@{}}
\toprule
Geometry & Task & DH-KL Acc./IFEval & Fixed $\beta$ & Fixed-$\beta$ Acc./IFEval & TRSD Acc./IFEval \\
\midrule
\multirow{3}{*}{Forward KL}
& Tool Use     & \textbf{71.13} / 49.63 & 0.2810 & 62.89 / 44.97 & 65.98 / \textbf{57.81} \\
& Science Q\&A & \textbf{70.41} / 44.67 & 0.3348 & 65.09 / 52.16 & 68.24 / \textbf{53.06} \\
& Medical      & \textbf{41.70} / 58.44 & 0.3267 & 39.10 / 51.21 & 40.90 / \textbf{60.91} \\
\midrule
\multirow{3}{*}{Reverse KL}
& Tool Use     & 56.70 / 47.74 & 0.2663 & 64.95 / 48.38 & \textbf{67.01} / \textbf{55.62} \\
& Science Q\&A & 66.07 / 50.07 & 0.4665 & 66.67 / 53.45 & \textbf{67.65} / \textbf{55.88} \\
& Medical      & 34.20 / 52.83 & 0.2285 & 39.70 / 52.68 & \textbf{42.30} / \textbf{54.73} \\
\midrule
\multirow{3}{*}{Squared Hellinger}
& Tool Use     & 65.98 / 49.01 & 0.4571 & 63.92 / 52.01 & \textbf{72.16} / \textbf{58.08} \\
& Science Q\&A & 63.51 / 50.16 & 0.5267 & 62.72 / 52.33 & \textbf{68.05} / \textbf{53.40} \\
& Medical      & 39.70 / 52.30 & 0.3245 & 38.70 / 59.83 & \textbf{40.20} / \textbf{62.77} \\
\bottomrule
\end{tabular*}
}
\end{table}

\paragraph{\textcolor{revisioncolor}{Sequential comparison with DH-KL.}}
\textcolor{revisioncolor}{We also extend the DH-KL comparison to sequential adaptation, using the TRSD configuration reported in Figure~\ref{fig:continual-delta-ribbons}. TRSD achieves higher IFEval at every stage and generally stronger retention of previously learned tasks: Tool Use is 3.10 points higher after Science adaptation, while Tool Use and Science are 1.03 and 1.98 points higher after Medical adaptation. Incoming Medical accuracy remains within 1.30 points of DH-KL. The complete stage-wise comparison is reported in Appendix~\ref{app:control-baselines}.}

\paragraph{\textcolor{revisioncolor}{Milder adaptation settings.}}
\begin{wraptable}{r}{0.58\textwidth}
\centering
\caption{\textcolor{revisioncolor}{Milder one-epoch forward-KL adaptation on Tool Use. Values are mean $\pm$ standard deviation over three seeds.}}
\label{tab:milder-training-controls}
\small
\setlength{\tabcolsep}{6pt}
\renewcommand{\arraystretch}{1.1}
{\color{revisioncolor}
\begin{tabular}{@{}llcc@{}}
\toprule
Learning rate & Method & Tool Use Acc. & IFEval \\
\midrule
\multirow{2}{*}{$1{\times}10^{-5}$}
& SDFT & $62.89 \pm 1.78$ & $60.05 \pm 1.27$ \\
& TRSD & $\mathbf{65.29 \pm 1.57}$ & $\mathbf{63.77 \pm 0.75}$ \\
\midrule
\multirow{2}{*}{$5{\times}10^{-6}$}
& SDFT & $59.79 \pm 2.73$ & $61.25 \pm 0.29$ \\
& TRSD & $\mathbf{62.54 \pm 1.58}$ & $\mathbf{64.19 \pm 0.35}$ \\
\bottomrule
\end{tabular}
}
\end{wraptable}

\textcolor{revisioncolor}{Table~\ref{tab:milder-training-controls} compares forward-KL SDFT and TRSD on Tool Use using one epoch, learning rates $1{\times}10^{-5}$ and $5{\times}10^{-6}$, and three pre-specified seeds. With the smaller learning rates, SDFT indeed retains a larger proportion (91.3\%--93.1\%) of the base IFEval score. However, adjusting the training configuration does not eliminate the observed retention advantage of TRSD. TRSD achieves higher IFEval than SDFT for every seed at both learning rates, with three-seed mean improvements of 3.72 and 2.94 points, respectively. New-task performance remains comparable, with TRSD attaining modestly higher means at both learning rates. Appendix~\ref{app:control-baselines} reports the per-seed results and four-metric IFEval breakdown.}

\section{Related Work}

TRSD lies at the intersection of continual adaptation and forgetting~\citep{delange2021continual,wang2023trace}, on-policy contextual self-distillation~\citep{sdft,zhao2026selfdistilled,hubotter2026reinforcement,ye2026onpolicycontext}, and trust-region optimization~\citep{schulman2015trust}. Motivated by heavy-tailed self-teacher shifts, TRSD differs from parameter regularization~\citep{kirkpatrick2017overcoming,li2018learning}, on-policy replay~\citep{chen2026onpolicyreplay}, and fixed teacher interpolation~\citep{xie2026trustregion} by directly calibrating the demonstration-conditioned teacher through a sample-wise $f$-divergence constraint. Appendix~\ref{app:related-work} provides expanded discussion and positioning.
\section{Conclusion}

We show that the demonstration-conditioned SDFT teacher, despite being closer to the student than one-hot supervision on average, exhibits a heavy-tailed teacher--policy divergence whose tail contributes disproportionately to forgetting. TRSD addresses this failure mode through a sample-wise trust-region-constrained teacher distribution. Its unified $f$-divergence formulation supports forward KL, reverse KL, and squared Hellinger without an auxiliary teacher, replay buffer, or additional model forward pass beyond SDFT. Across single-task and sequential adaptation, TRSD improves retention over matched SDFT while maintaining or strengthening new-skill acquisition, establishing teacher calibration against the evolving student as a useful principle for continual self-distillation.

\section*{Reproducibility Statement}

Complete derivations, dataset-processing details, training configurations,
hyperparameter selections, and full experimental results are provided in the
appendix. Code is available at \url{https://github.com/RicharMd/TRSD}.

\section*{AI Use Statement}

AI tools were used solely to assist with code review and language editing.
All figures and reported numerical results were produced from genuine
experimental data; no synthetic or AI-generated data were used.

\section*{Acknowledgment}
The work is supported in part by the AFOSR Young
Investigator Program under award number FA9550-23-1-0184, Office of Naval Research 
under award number N000142612508, National Science Foundation under awards IIS-2237037 and
IIS-2331669, Schmidt Sciences Foundation, Open Philanthropy (now Coefficient Giving), Alfred P.
Sloan Fellowship, and gifts from Google and Amazon.

\bibliography{custom}
\bibliographystyle{iclr2027/iclr2027_conference}

\appendix
\section{Detailed Theoretical Analyses}

\subsection{Forgetting is bounded by the target-to-base KL}
\label{apd:forget}

We give the detailed proof of Lemma~\ref{lemma:forget} and then extend the
result to smooth $f$-divergences.
For compactness, $x$ below indexes a prediction event. In token-level SDFT, its
distribution $\mu_{\mathrm{new}}$ includes the sampled example $(x,c)$, a frozen
on-policy prefix $y_{<t}$, and the uniform token-position weighting $1/|y|$ from
Eq.~\eqref{eq:sdft}; $\pi_\theta(\cdot\mid x)$ denotes the student conditional
at that event. Let $p(\cdot\mid x)$ be the target distribution toward which
fine-tuning drives the student. At initialization, the SDFT target is the
demonstration-conditioned teacher, so
\begin{equation}
p(\cdot\mid x)\;=\;\pi_{\theta_0}(\cdot\mid x,c),
\qquad\text{so}\qquad
D_{\mathrm{KL}}\big(p(\cdot\mid x)\,\|\,\pi_{\theta_0}(\cdot\mid x)\big)
=\delta(x,c)\big|_{\theta_0},
\label{eq:app-target}
\end{equation}
where $\delta(x,c)$ is the per-sample forward KL underlying Eq.~\eqref{eq:sdft}.

\paragraph{Quantities.}
Old-capability prediction contexts are drawn from $\mu_{\mathrm{old}}$, while
new-task prediction events follow $\mu_{\mathrm{new}}$ as defined above.
\emph{Forgetting} is the drift of the trained model from its initialization on
old contexts,
\begin{equation}
\Phi(\theta):=\mathbb{E}_{x\sim\mu_{\mathrm{old}}}
\big[D_{\mathrm{KL}}(\pi_{\theta_0}(\cdot\mid x)\,\|\,\pi_\theta(\cdot\mid x))\big],
\label{eq:app-forgetting}
\end{equation}
and the mean \emph{target divergence} is the target-to-base KL on new inputs,
\begin{equation}
\epsilon:=\mathbb{E}_{x\sim\mu_{\mathrm{new}}}
\big[D_{\mathrm{KL}}(p(\cdot\mid x)\,\|\,\pi_{\theta_0}(\cdot\mid x))\big]
\overset{\eqref{eq:app-target}}{=}\mathbb{E}_{(x,c)\sim\mathcal{D}}\big[\delta(x,c)\big|_{\theta_0}\big].
\label{eq:app-eps}
\end{equation}
By Pinsker, any old-task metric $g$ with $\|g\|_\infty\le B$ obeys
$|\mathbb{E}_{\mu_{\mathrm{old}}}[\mathbb{E}_{\pi_{\theta_0}}g-\mathbb{E}_{\pi_\theta}g]|\le B\sqrt{2\,\Phi(\theta)}$,
so bounding $\Phi$ bounds observable degradation.

\paragraph{Assumptions.}
\emph{(A1) Local smoothness.} The model has common support near $\theta_0$,
$\log\pi_\theta$ is three times continuously differentiable, and its
third-order derivatives admit an integrable uniform bound on the neighborhood
considered. Define the domain Fisher matrices
\[
F_\bullet=\mathbb{E}_{x\sim\mu_\bullet}\,\mathbb{E}_{y\sim\pi_{\theta_0}(\cdot\mid x)}
\big[\nabla_\theta\log\pi_{\theta_0}(y\mid x)\,\nabla_\theta\log\pi_{\theta_0}(y\mid x)^\top\big],
\quad\bullet\in\{\mathrm{old},\mathrm{new}\}.
\]
\emph{(A2) Local target matching.} The target is locally realizable and reached by
fine-tuning: for a sufficiently small
$\Delta\theta:=\theta-\theta_0$, $p(\cdot\mid x)=\pi_{\theta_0+\Delta\theta}(\cdot\mid x)$
on $\mu_{\mathrm{new}}$.
\emph{(A3) Nondegenerate update geometry.} The update lies in
$\mathcal{R}:=\mathrm{range}(F_{\mathrm{new}})$, and $F_{\mathrm{new}}$ is positive
definite on $\mathcal R$.

Because the Fisher information is the local Hessian of KL, (A1) gives
\begin{equation}
\mathbb{E}_{x\sim\mu_\bullet}\big[D_{\mathrm{KL}}(\pi_{\theta_0}\,\|\,\pi_\theta)\big]
=\tfrac12\,\Delta\theta^\top F_\bullet\,\Delta\theta+O(\|\Delta\theta\|^3),
\label{eq:app-quad}
\end{equation}
and reversing the KL arguments gives the same quadratic term.

\begin{lemma}[Target divergence sizes the update]
\label{lem:app-update}
Under \emph{(A1)–(A3)},
\[
\tfrac12\,\Delta\theta^\top F_{\mathrm{new}}\,\Delta\theta
=\epsilon+O(\epsilon^{3/2}).
\]
\end{lemma}
\begin{proof}
By (A2), the target-to-base divergence in Eq.~\eqref{eq:app-eps} is the
reverse orientation of the local model displacement. Equation~\eqref{eq:app-quad}
therefore gives
$\epsilon=\tfrac12\Delta\theta^\top F_{\mathrm{new}}\Delta\theta
+O(\|\Delta\theta\|^3)$.
Assumption (A3) implies $\|\Delta\theta\|=O(\sqrt{\epsilon})$, converting the
remainder to $O(\epsilon^{3/2})$.
\end{proof}

\begin{proof}[Proof of Lemma~\ref{lemma:forget}]
By Eq.~\eqref{eq:app-quad} on $\mu_{\mathrm{old}}$,
$\Phi(\theta)=\tfrac12\Delta\theta^\top F_{\mathrm{old}}\Delta\theta+O(\|\Delta\theta\|^3)$. Since
$\Delta\theta\in\mathcal{R}$ by (A3), the generalized Rayleigh quotient gives
$\Delta\theta^\top F_{\mathrm{old}}\Delta\theta\le\kappa\,\Delta\theta^\top F_{\mathrm{new}}\Delta\theta$.
Substituting Lemma~\ref{lem:app-update} yields Eq.~\eqref{eq:mainbound}.
\end{proof}

\begin{lemma}[$f$-divergence extension]
\label{thm:app-fdiv-forgetting}
Let $\mathcal D_f$ be the $f$-divergence used in Sec.~\ref{sec:trsd}, with $f$ three
times continuously differentiable near $1$ and $c_f:=f''(1)>0$. Under
\emph{(A1)–(A3)}, define
\begin{equation}
\epsilon_f
:=
\mathbb{E}_{x\sim\mu_{\mathrm{new}}}
\left[
\mathcal D_f\!\left(
p(\cdot\mid x)\,\Vert\,\pi_{\theta_0}(\cdot\mid x)
\right)
\right].
\label{eq:app-fdiv-eps}
\end{equation}
Then
\begin{equation}
\Phi(\theta)
\le
\frac{\kappa}{c_f}\,\epsilon_f
+O(\epsilon_f^{3/2}).
\label{eq:app-fdiv-mainbound}
\end{equation}
\end{lemma}
\begin{proof}
Adding an affine term to $f$ does not change $\mathcal D_f$, so we may take
$f'(1)=0$. For distributions $q$ near an anchor $a$, Taylor expansion of the
generator around $1$ gives
\begin{equation}
\mathcal D_f(q\Vert a)
=
\frac{c_f}{2}
\sum_v\frac{(q(v)-a(v))^2}{a(v)}
+
o\!\left(\lVert q-a\rVert_2^2\right).
\label{eq:app-f-local-geometry}
\end{equation}
Applying this shared local geometry to a parametric model gives
\begin{equation}
\mathbb{E}_{x\sim\mu_\bullet}
\left[
\mathcal D_f\!\left(
\pi_{\theta_0+\Delta\theta}(\cdot\mid x)
\Vert
\pi_{\theta_0}(\cdot\mid x)
\right)
\right]
=
\frac{c_f}{2}\,
\Delta\theta^\top F_\bullet\Delta\theta
+O(\|\Delta\theta\|^3).
\label{eq:app-fdiv-quad}
\end{equation}
Using (A2) on the new-task contexts yields
$\epsilon_f=\frac{c_f}{2}\Delta\theta^\top
F_{\mathrm{new}}\Delta\theta+O(\|\Delta\theta\|^3)$.
Meanwhile, Eq.~\eqref{eq:app-quad} and the generalized Rayleigh quotient give
$\Phi(\theta)\le
\frac{\kappa}{2}\Delta\theta^\top F_{\mathrm{new}}\Delta\theta
+O(\|\Delta\theta\|^3)$.
Combining these expressions and using (A3) to write
$\|\Delta\theta\|=O(\sqrt{\epsilon_f})$ proves
Eq.~\eqref{eq:app-fdiv-mainbound}.
\end{proof}

For the forward- and reverse-KL generators, $c_f=1$; for the squared-Hellinger
generator in Table~\ref{tab:divergence-geometries}, $c_f=1/4$. The factor
$1/c_f$ reflects the arbitrary scale of a divergence generator: normalizing
the generator so that $f''(1)=1$ recovers the same leading coefficient
$\kappa$ for every smooth $f$-divergence.

\begin{corollary}[Bounded-metric form]
\label{cor:app-pinsker}
For any old-task metric with $\|g\|_\infty\le B$,
$|\Delta\mathrm{perf}|
\le B\sqrt{2\kappa\,\epsilon+O(\epsilon^{3/2})}$.
\end{corollary}

\paragraph{Target-proximity reading and the SFT contrast.}
For SDFT, $\epsilon$ is exactly the expected teacher-to-base forward KL at
initialization. For a one-hot SFT target, the analogous target-to-base KL is
the negative log-likelihood of the demonstrated token or sequence. There is
no universal ordering between these quantities without assumptions on the
data and teacher. Empirically, Figure~\ref{fig:k0-ce-distribution} shows that
the SDFT targets are closer to the base policy in the settings than SFT, though it still has a long heavy tail.
 Lemma~\ref{lemma:forget} explains why this observed reduction
tightens the local forgetting bound.

\paragraph{Scope and link to the long tail.}
Eq.~\eqref{eq:mainbound} is a second-order trust-region result: it characterizes the
local $O(\epsilon)$ upper bound on forgetting at fixed geometry $\kappa$ under
small, locally target-matching updates. Because the bound depends on the
\emph{mean} target-to-base KL
$\epsilon=\mathbb{E}[\delta(x,c)|_{\theta_0}]$, a heavy right tail of high-$\delta$ samples
(Sec.~\ref{sec:analyses-tail}) can contribute disproportionately to $\epsilon$.
The down-weighting intervention of Sec.~\ref{sec:analyses-downweight} reduces
the optimization influence of precisely these samples, while TRSD directly
constrains the corresponding target divergence.

\section{Details of High-Divergence Down-weighting}
\label{app:downweight-implementation}

The diagnostic intervention in Sec.~\ref{sec:analyses-downweight} uses the same
teacher--student divergence optimized by the forward-KL SDFT objective. For each example
$i=(x_i,c_i)$ in a rollout batch $\mathcal{B}$, let $y_i$ denote its on-policy completion and
define
\begin{equation}
K_i(\theta)
:=
\frac{1}{|y_i|}
\sum_{t=1}^{|y_i|}
D_{\mathrm{KL}}\!\left(q_{0,i}^t\,\Vert\,p_{\theta,i}^t\right),
\label{eq:app-downweight-score}
\end{equation}
where $q_{0,i}^t$ is the demonstration-conditioned teacher and $p_{\theta,i}^t$ is the current
student distribution along the same completion. At initialization, $K_i(\theta_0)$ is the
token-level empirical counterpart of the target divergence defined in Sec.~\ref{sec:analyses-tail}; during
training, recomputing $K_i(\theta)$ measures the divergence of the teacher from the current student.
The ranking is computed jointly over the rollout batch, and the resulting weights remain fixed for
the corresponding optimization update.

Let $\eta\in(0,1]$ be the fraction of examples retained at full weight and
$k=\max\{1,\operatorname{round}(\eta|\mathcal{B}|)\}$. We rank the examples in ascending order of
$K_i(\theta)$ within $\mathcal{B}$ and assign
\begin{equation}
w_i
=
\begin{cases}
1, & \operatorname{rank}_{\mathcal{B}}\!\left(K_i(\theta)\right)\le k,\\[2pt]
\gamma, & \operatorname{rank}_{\mathcal{B}}\!\left(K_i(\theta)\right)>k,
\end{cases}
\qquad
\mathcal{L}_{\mathcal{B}}(\theta)
=
\frac{1}{|\mathcal{B}|}
\sum_{i\in\mathcal{B}}w_i\,\ell_{\mathrm{SDFT}}(\theta;i),
\label{eq:app-downweight-loss}
\end{equation}
Thus, $\gamma=0$ gives hard filtering, $\gamma\in(0,1)$ softly
down-weights the selected tail, and $\eta=1$ recovers standard SDFT.

The batch-relative rule avoids imposing a single absolute KL threshold across tasks, models, and
training stages, whose divergence scales can differ substantially. More importantly, it provides a
controlled test of the heavy-tail hypothesis: supervision from the low-divergence majority is left
unchanged, while only the contribution of the highest-divergence examples is reduced.

\subsection{\textcolor{revisioncolor}{Data-Quality Audit Across Divergence Ranges}}
\label{app:high-divergence-audit}

\textcolor{revisioncolor}{We examine whether high initialization-time divergence is simply a proxy for defective data. For each combination of the two model families and three tasks, we rank training examples by $K_{i,0}=\mathrm{KL}(q_0\Vert p_0)$ and randomly sample 10 examples from each of the low (0--20th percentile), typical (40--60th), and high (80--100th) ranges, yielding 180 inspected instances. The examples are shuffled and audited without their divergence labels for invalid demonstrations, irrelevant or out-of-domain generations, and garbled generation formats.}

\begin{center}
\captionof{table}{\textcolor{revisioncolor}{Blinded data-quality audit across initialization-time divergence ranges.}}
\label{tab:high-divergence-audit}
\small
\setlength{\tabcolsep}{6pt}
{\color{revisioncolor}
\begin{tabular}{@{}lrrrrr@{}}
\toprule
Divergence range & Inspected & Invalid demonstration & Malformed generation & Irrelevant/OOD & Any obvious issue \\
\midrule
Low (0--20\%) & 60 & 2 & 2 & 0 & 4 (6.7\%) \\
Typical (40--60\%) & 60 & 3 & 0 & 0 & 3 (5.0\%) \\
High (80--100\%) & 60 & 4 & 0 & 0 & 4 (6.7\%) \\
\bottomrule
\end{tabular}
}
\end{center}

\textcolor{revisioncolor}{The high-divergence range shows no concentration of obvious data-quality problems: its flagged rate matches the low-divergence range, the only malformed generations occur in the low range, and no irrelevant or out-of-domain generation is identified in any range. Thus, the high-divergence tail is not a distinct group of defective examples, and simple data cleaning does not directly substitute for adaptive teacher calibration.}

\section{Additional Motivation Results on InternLM2.5}
\label{app:internlm-motivation}

\begin{figure}[t]
\centering
\includegraphics[width=\linewidth]{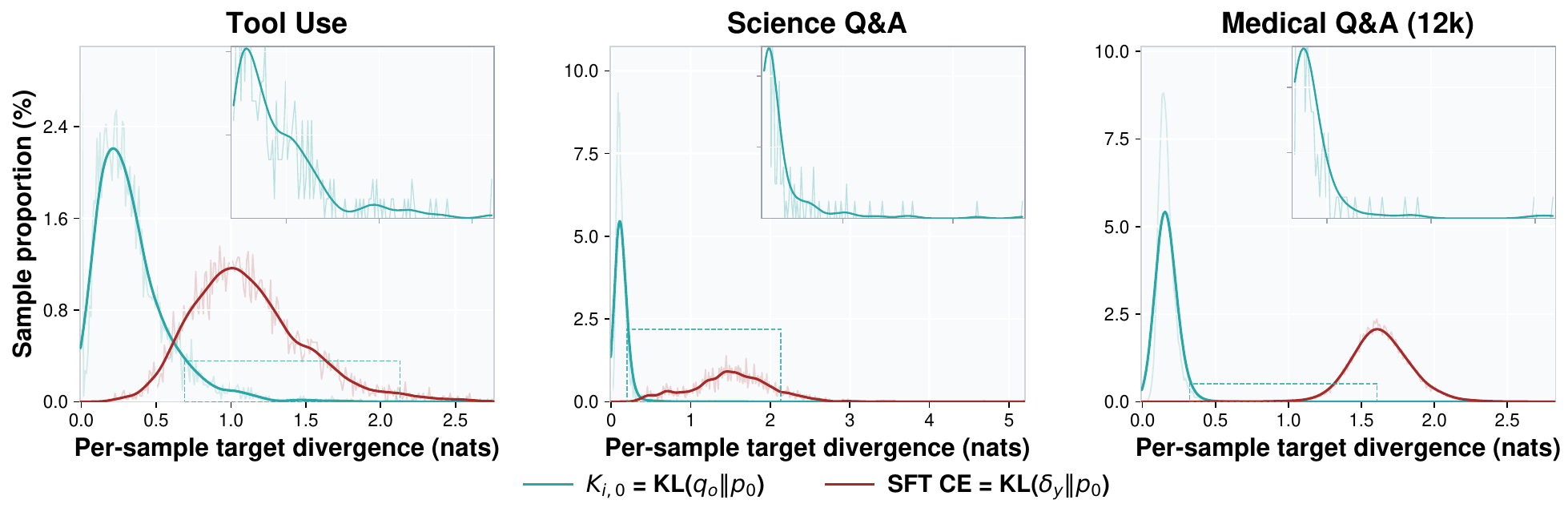}
\caption{Per-sample forward-KL distributions for InternLM2.5-7B-Chat across
three adaptation domains. The corresponding Qwen2.5-7B-Instruct results are
shown in Figure~\ref{fig:k0-ce-distribution}.}
\label{fig:k0-ce-distribution-internlm}
\end{figure}

\begin{figure}[t]
\centering
\includegraphics[width=\linewidth]{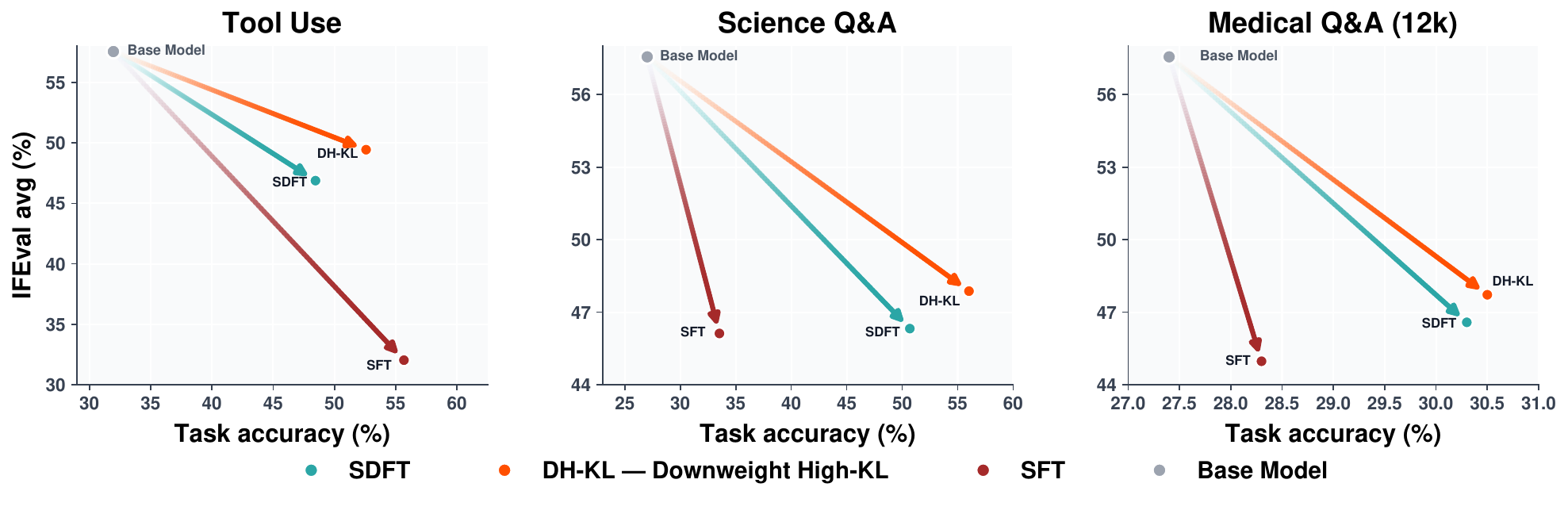}
\caption{Effect of down-weighting high-divergence training examples for
InternLM2.5-7B-Chat. The corresponding Qwen2.5-7B-Instruct results are shown
in Figure~\ref{fig:downweight-performance}.}
\label{fig:downweight-performance-internlm}
\end{figure}

We run the same two motivation studies from Sec.~\ref{sec:analyses} on
InternLM2.5-7B-Chat. Figure~\ref{fig:k0-ce-distribution-internlm} reproduces the
heavy-tailed teacher--policy divergence analysis, while
Figure~\ref{fig:downweight-performance-internlm} reports the corresponding
high-divergence down-weighting results. Together with the Qwen2.5 results in
the main text, these experiments show that the motivating pattern is not
specific to a single model family.

\section{Budget-to-Interpolation Maps and Adaptive Calibration}
\label{app:budget}

We give the exact and approximate maps from a trust-region budget $C$ to the interpolation
coefficient $\beta$ for the geometric, arithmetic, and square-root teacher paths induced by
forward KL, reverse KL, and squared Hellinger distance, respectively. We use the
main-text notation $p_\theta^t:=\pi_\theta(\cdot\mid x,y_{<t})$ for the current
student and $q_0^t:=\pi_{\theta_0}(\cdot\mid x,c,y_{<t})$ for the
demonstration-conditioned teacher. The coefficient $\beta$ is the weight on the teacher
($\beta{=}1\Rightarrow$ teacher, $\beta{=}0\Rightarrow$ current-student anchor).
All three constructions use the same divergence in the teacher-fidelity objective and the
trust-region constraint.

\subsection{General Trust-Region Characterization and Local Calibration}
\label{app:general-proximal-proof}

We prove Lemma~\ref{lem:trsd-f-solution}, with $q$ denoting the
trust-region-constrained teacher distribution. The Lagrangian of
Eq.~\eqref{eq:trsd-general} is
\begin{equation}
\mathcal L(q,\lambda,\nu)
=
\sum_v q_0^t(v)f\!\left(\frac{q(v)}{q_0^t(v)}\right)
+
\lambda
\left[
\sum_v p_\theta^t(v)f\!\left(\frac{q(v)}{p_\theta^t(v)}\right)-C
\right]
+
\nu\left(\sum_v q(v)-1\right),
\label{eq:app-general-lagrangian}
\end{equation}
where $\lambda\geq0$ enforces the divergence budget and $\nu$ enforces
normalization. Under the full-support and interior-solution conditions of the
lemma, stationarity with respect to each $q(v)$ gives
\begin{equation}
f'\!\left(\frac{q^\star(v)}{q_0^t(v)}\right)
+
\lambda f'\!\left(\frac{q^\star(v)}{p_\theta^t(v)}\right)
+
\nu
=0.
\label{eq:app-general-stationarity}
\end{equation}
Defining $\beta:=1/(1+\lambda)$ and $\eta:=\nu/(1+\lambda)$ yields
\begin{equation}
\beta f'\!\left(\frac{q^\star(v)}{q_0^t(v)}\right)
+
(1-\beta)f'\!\left(\frac{q^\star(v)}{p_\theta^t(v)}\right)
+
\eta
=0.
\label{eq:app-general-path}
\end{equation}
For fixed $p_\theta^t(v)$, $q_0^t(v)$, and $\beta$, define
\[
G_{f,\beta,v}(z)
:=
\beta f'\!\left(\frac{z}{q_0^t(v)}\right)
+
(1-\beta)f'\!\left(\frac{z}{p_\theta^t(v)}\right).
\]
Strict convexity makes $G_{f,\beta,v}$ strictly increasing in $z$. Hence the path
has the implicit representation
\begin{equation}
q^\star_{f,\beta}(v)
=
G_{f,\beta,v}^{-1}(-\eta),
\qquad
\sum_v q^\star_{f,\beta}(v)=1,
\label{eq:app-general-implicit-path}
\end{equation}
where the scalar $\eta$ is fixed by normalization. Strict convexity of the
fidelity objective also makes the optimizer unique. At $\beta=1$, stationarity
recovers $q^\star_{f,1}=q_0^t$; at the limiting endpoint $\beta=0$, it recovers
$q^\star_{f,0}=p_\theta^t$.

For $\beta\in(0,1)$, the same distribution uniquely minimizes the scalarized
objective
\[
\beta\,\mathcal D_f(q\Vert q_0^t)
+
(1-\beta)\,\mathcal D_f(q\Vert p_\theta^t).
\]
Comparing the optimality inequalities at any
$0<\beta_1<\beta_2<1$ shows that
\[
\mathcal D_f(q^\star_{f,\beta_1}\Vert p_\theta^t)
\leq
\mathcal D_f(q^\star_{f,\beta_2}\Vert p_\theta^t).
\]
Thus the displacement from the student is continuous and nondecreasing along
the path under the regularity conditions of the lemma.

Complementary slackness gives
\begin{equation}
\lambda
\left[
\mathcal D_f\!\left(q^\star_{f,\beta}\Vert p_\theta^t\right)-C
\right]
=0.
\label{eq:app-general-slackness}
\end{equation}
If $\mathcal D_f(q_0^t\Vert p_\theta^t)\leq C$, the fidelity minimizer $q_0^t$
is feasible, so
$\lambda=0$ and $\beta^\star=1$. Otherwise the constraint is active, and the
solution is the largest point along the divergence-induced teacher path that satisfies the budget,
as described in Sec.~\ref{sec:trsd}.

\paragraph{Local expansion.}
Let
$g_f^t(\beta):=\mathcal D_f(q^\star_{f,\beta}\Vert p_\theta^t)$.
Since $q^\star_{f,0}=p_\theta^t$, we have $g_f^t(0)=0$. The gradient of
$\mathcal D_f(q\Vert p_\theta^t)$ at $q=p_\theta^t$ is constant across
vocabulary entries, while
the tangent to the probability simplex satisfies
$\sum_v \frac{d}{d\beta}q^\star_{f,\beta}(v)=0$; therefore
$g_f^{t\,\prime}(0)=0$. When the induced path is twice differentiable at the student
endpoint, Taylor expansion gives
\begin{equation}
g_f^t(\beta)
=
\frac{1}{2}s_f^t\beta^2+o(\beta^2),
\qquad
s_f^t:=g_f^{t\,\prime\prime}(0),
\label{eq:app-general-local-curvature}
\end{equation}
which gives the inverse-square-root dependence used by the practical calibration
in Eq.~\eqref{eq:trsd-f-beta}; its peer-relative online form is given in
Eq.~\eqref{eq:app-online}.

\subsection{Forward KL-selection: geometric path}
\label{app:fwd}
For forward KL, $f(u)=u\log u$ and $f'(u)=1+\log u$. Substituting this
generator into Eq.~\eqref{eq:app-general-path} gives
\begin{align}
0
&=
\beta\!\left[1+\log\frac{q_\beta(v)}{q_0^t(v)}\right]
+(1-\beta)\!\left[1+\log\frac{q_\beta(v)}{p_\theta^t(v)}\right]
+\eta \nonumber\\
&=
\log q_\beta(v)
-\beta\log q_0^t(v)
-(1-\beta)\log p_\theta^t(v)
+1+\eta .
\end{align}
Therefore
\[
q_\beta(v)
=
e^{-1-\eta}p_\theta^t(v)^{1-\beta}q_0^t(v)^\beta.
\]
Normalization sets $e^{-1-\eta}=Z_\beta^{-1}$, where
$Z_\beta=\sum_v p_\theta^t(v)^{1-\beta}q_0^t(v)^\beta$, yielding the geometric path
$q_\beta(v)=Z_\beta^{-1}p_\theta^t(v)^{1-\beta}q_0^t(v)^\beta$ reported in
Table~\ref{tab:divergence-geometries}.

\paragraph{Exact map (Chernoff log-partition).}
With $r_t(v):=q_0^t(v)/p_\theta^t(v)$ and the cumulant generating function
$\psi_t(\beta):=\log\sum_v p_\theta^t(v)\,r_t(v)^{\beta}=\log Z_\beta$, the target is
$q_\beta(v)=p_\theta^t(v)r_t(v)^{\beta}/e^{\psi_t(\beta)}$ and the forward-KL budget has the closed form
\begin{equation}
D_{\mathrm{KL}}(q_\beta\Vert p_\theta^t)=\beta\psi_t'(\beta)-\psi_t(\beta),
\qquad \psi_t(0)=0,\ \ \psi_t'(1)=D_t,\ \ \psi_t''(0)=\mathrm{Var}_{p_\theta^t}\!\big(\log r_t\big),
\label{eq:app-chernoff}
\end{equation}
increasing monotonically from $0$ ($\beta{=}0$) to
$D_t:=D_{\mathrm{KL}}(q_0^t\Vert p_\theta^t)$ ($\beta{=}1$). The exact
choice is the largest admissible tilt
$\beta_C=\max\{\beta\in[0,1]:\beta\psi_t'(\beta)-\psi_t(\beta)\le C\}$.
This needs $\psi_t$ over $[0,1]$, i.e.\ the full token distribution, not merely
the scalar $D_t=\psi_t'(1)$.

\paragraph{Local curvature near the anchor.}
Let $g_t(\beta):=\beta\psi_t'(\beta)-\psi_t(\beta)$. Direct differentiation gives
\[
g_t'(\beta)=\beta\psi_t''(\beta),
\qquad
g_t''(\beta)=\psi_t''(\beta)+\beta\psi_t'''(\beta),
\qquad
g_t''(0)=\psi_t''(0).
\]
Thus the $\psi_t'''(0)$ term does not contribute to the local curvature because
it is multiplied by $\beta=0$. Expanding \eqref{eq:app-chernoff} at
$\beta{=}0$ (the endpoint $q_\beta=p_\theta^t$) gives
\begin{equation}
D_{\mathrm{KL}}(q_\beta\Vert p_\theta^t)=\tfrac12 V_t\,\beta^{2}+O(\beta^{3}),
\qquad V_t:=\psi_t''(0)=\mathrm{Var}_{p_\theta^t}\!\big(\log(q_0^t/p_\theta^t)\big).
\label{eq:app-step1-fwd}
\end{equation}
The coefficient $V_t=\psi_t''(0)$ is the exact local curvature. Retaining $V_i$ per sample and imposing
$\tfrac12 V_i\beta^2\le C$ gives $\beta\le\sqrt{2C/V_i}$.

\subsection{Reverse KL-selection: arithmetic path}
\label{app:rev}
For reverse KL, $f(u)=-\log u$ and $f'(u)=-1/u$. Substituting this generator
into Eq.~\eqref{eq:app-general-path} gives
\[
0
=
-\beta\frac{q_0^t(v)}{q_\beta(v)}
-(1-\beta)\frac{p_\theta^t(v)}{q_\beta(v)}
+\eta,
\qquad\text{so}\qquad
q_\beta(v)
=
\frac{\beta q_0^t(v)+(1-\beta)p_\theta^t(v)}{\eta}.
\]
Because both $p_\theta^t$ and $q_0^t$ are normalized, imposing $\sum_vq_\beta(v)=1$
sets $\eta=1$. Thus the reverse-KL problem
$\min_q D_{\mathrm{KL}}(q_0^t\Vert q)$ subject to
$D_{\mathrm{KL}}(p_\theta^t\Vert q)\le C$ yields the arithmetic path
\begin{equation}
q_\beta(v)=\beta\,q_0^t(v)+(1-\beta)\,p_\theta^t(v),\qquad \beta=1/(1+\lambda).
\end{equation}
Let $d_t(v):=q_0^t(v)-p_\theta^t(v)$. The constraint along this path is
\[
G_t(\beta)
:=
D_{\mathrm{KL}}(p_\theta^t\Vert q_\beta)
=
\sum_v p_\theta^t(v)
\log\frac{p_\theta^t(v)}{p_\theta^t(v)+\beta d_t(v)}.
\]
The exact coefficient is the largest $\beta\in[0,1]$ satisfying
$G_t(\beta)\le C$.

\paragraph{Local curvature near the anchor.}
Differentiating the constraint gives
\[
G_t'(\beta)
=
-\sum_v\frac{p_\theta^t(v)d_t(v)}
{p_\theta^t(v)+\beta d_t(v)},
\qquad
G_t''(\beta)
=
\sum_v\frac{p_\theta^t(v)d_t(v)^2}
{\left(p_\theta^t(v)+\beta d_t(v)\right)^2}.
\]
Because $\sum_vd_t(v)=0$, we have
$G_t(0)=G_t'(0)=0$ and
\[
G_t''(0)
=
\sum_v\frac{d_t(v)^2}{p_\theta^t(v)}
=:
\chi_t^2.
\]
Taylor expansion at $\beta=0$ therefore gives
\begin{equation}
D_{\mathrm{KL}}(p_\theta^t\Vert q_\beta)=\tfrac12\,\chi_t^2\,\beta^2+O(\beta^3),
\qquad
\chi_t^2
=\mathbb{E}_{p_\theta^t}\!\big[(q_0^t/p_\theta^t-1)^2\big]\ge 0 .
\label{eq:app-step1-rev}
\end{equation}
Imposing $\tfrac12\chi_t^2\beta^2\le C$ gives $\beta\le\sqrt{2C/\chi_t^2}$. Unlike the forward-KL
construction, the reverse-KL rule retains $\chi_i^2$ rather than introducing a further KL-based
approximation.

\paragraph{Stable peer calibration via relative Pearson.}
Although the Pearson coefficient in Eq.~\eqref{eq:app-step1-rev} is the exact local curvature,
its density ratio $q_0^t/p_\theta^t$ is unbounded and can be dominated by tokens to which the student assigns
vanishing probability. Following relative density-ratio estimation~\citep{yamada2011relative}, we
therefore replace the peer statistic used for adaptive calibration with the direction-matched
relative-Pearson surrogate
\begin{equation}
m_{\zeta}^t(v):=\zeta q_0^t(v)+(1-\zeta)p_\theta^t(v),
\qquad
\widetilde{\chi}^{\,2}_{\zeta,t}
:= 
\mathbb{E}_{p_\theta^t}\!\left[
\left(\frac{q_0^t}{m_\zeta^t}-1\right)^2
\right],
\qquad \zeta\in(0,1).
\label{eq:app-rpe}
\end{equation}
The relative ratio is bounded by $1/\zeta$, and
$\widetilde{\chi}^{\,2}_{\zeta,t}\to\chi_t^2$ as $\zeta\to0$.
This substitution stabilizes peer-relative calibration while leaving the reverse-KL teacher path
and distillation objective unchanged. The local identity in Eq.~\eqref{eq:app-step1-rev} remains
governed by the bare Pearson curvature, while the bounded surrogate enters only the adaptive
calibration.

\subsection{Squared-Hellinger selection: square-root path}
\label{app:hellinger}
For
\[
\mathcal{D}_f(q\Vert r)
=
H^2(q,r)
:=
\frac12\sum_v\big(\sqrt{q(v)}-\sqrt{r(v)}\big)^2,
\qquad
f(u)=\frac12(\sqrt{u}-1)^2,
\]
we have $f'(u)=\frac12(1-u^{-1/2})$. Substitution into
Eq.~\eqref{eq:app-general-path} yields
\begin{align}
0
&=
\frac{\beta}{2}\left(1-\sqrt{\frac{q_0^t(v)}{q_\beta(v)}}\right)
+\frac{1-\beta}{2}\left(1-\sqrt{\frac{p_\theta^t(v)}{q_\beta(v)}}\right)
+\eta \nonumber\\
&=
\frac12+\eta
-\frac{\beta\sqrt{q_0^t(v)}+(1-\beta)\sqrt{p_\theta^t(v)}}
{2\sqrt{q_\beta(v)}} .
\end{align}
Hence
\[
\sqrt{q_\beta(v)}
=
\frac{(1-\beta)\sqrt{p_\theta^t(v)}+\beta\sqrt{q_0^t(v)}}{1+2\eta}.
\]
Writing
$u_\beta^t(v):=(1-\beta)\sqrt{p_\theta^t(v)}+\beta\sqrt{q_0^t(v)}$,
normalization gives $(1+2\eta)^2=\sum_wu_\beta^t(w)^2$. Therefore the
constrained problem $\min_q H^2(q,q_0^t)$ subject to $H^2(q,p_\theta^t)\le C$ has the
normalized square-root path
\begin{equation}
q_\beta(v)=\frac{u_\beta^t(v)^2}{\sum_w u_\beta^t(w)^2}.
\label{eq:app-qstar-hellinger}
\end{equation}
Thus, squared Hellinger interpolates arithmetically in square-root probability space, between the
log-linear forward-KL path and the probability-space reverse-KL path. The exact coefficient is the
largest $\beta\in[0,1]$ satisfying $H^2(q_\beta,p_\theta^t)\le C$.

\paragraph{Local curvature near the anchor.}
Let $\Delta_t(v):=\sqrt{q_0^t(v)}-\sqrt{p_\theta^t(v)}$ and
$c_t:=\sum_v\sqrt{p_\theta^t(v)}\,\Delta_t(v)$, and
$b_t:=\sum_v\Delta_t(v)^2$. Since
$\sum_vu_\beta^t(v)^2=1+2c_t\beta+b_t\beta^2$, the constraint along the
normalized path has the exact form
\[
J_t(\beta)
:=
H^2(q_\beta,p_\theta^t)
=
1-\frac{1+c_t\beta}
{\sqrt{1+2c_t\beta+b_t\beta^2}}.
\]
Direct differentiation at the anchor gives
\[
J_t'(\beta)
=
\frac{(b_t-c_t^2)\beta}
{\left(1+2c_t\beta+b_t\beta^2\right)^{3/2}},
\qquad
J_t''(0)
=
b_t-c_t^2
=:
S_H^t
=
1-\left(\sum_v\sqrt{p_\theta^t(v)q_0^t(v)}\right)^2.
\]
In particular, $J_t(0)=J_t'(0)=0$.
Taylor expansion at $\beta=0$ therefore gives
\begin{align}
H^2(q_\beta,p_\theta^t)
&=
\frac12\,S_H^t\,\beta^2+O(\beta^3),
\label{eq:app-step1-hellinger}\\
S_H^t
&=
\sum_v\big(\Delta_t(v)-c_t\sqrt{p_\theta^t(v)}\big)^2
\ge 0 .
\nonumber
\end{align}
The Hellinger curvature $S_H^t$ therefore occupies the same role as $V_t$ on the geometric path and
$\chi_t^2$ on the arithmetic path. Imposing the local budget yields
$\beta\le\sqrt{2C/S_H^t}$.

\subsection{Online Peer-Relative Calibration}
\label{app:online}
All three paths share the same calibration template. At each update, every sample $i$ in the current
rollout batch contributes a token-averaged peer statistic $s_i$. The exact local curvatures are
$s{=}V$ for forward KL, $s{=}\chi^2$ for reverse KL, and $s{=}S_H$ for squared Hellinger distance.
For reverse KL, the unstable bare $\chi^2$ is replaced in the peer-relative rule by
$\widetilde{\chi}^{\,2}_\zeta$ from Eq.~\eqref{eq:app-rpe}.

\emph{Absolute budget:}
\[
\beta_i
=
\mathrm{clip}\!\left(
\min\!\left\{1,\sqrt{2C/s_i}\right\},
\beta_{\min},
\beta_{\max}
\right).
\]

\emph{Peer-relative budget:} replace $C$ by a peer-scaled budget
$C_{\mathcal B}:=\rho\cdot\tfrac12\bar s$ with
$\bar s=\tfrac1B\sum_j s_j$. Then
\begin{equation}
\beta_i
=
\mathrm{clip}\!\left(
\min\!\left\{1,\sqrt{\rho\,\bar s/s_i}\right\},
\beta_{\min},
\beta_{\max}
\right).
\label{eq:app-online}
\end{equation}
The scale $\rho$ controls overall teacher retention, while the ratio $\bar s/s_i$ adapts the
interpolation to each sample. Samples with large disagreement relative to their peers receive a
smaller teacher weight, and the rule is invariant to a common rescaling of $s$. The three teacher
geometries share this calibration rule while differing in both their interpolation paths and their
local peer statistics.

\paragraph{Geometry and calibration.}
Forward KL follows a geometric product path, reverse KL an arithmetic mixture, and squared Hellinger
an arithmetic path in square-root probability space. Each path is paired with its corresponding local
curvature. The relative-Pearson substitution stabilizes reverse-KL calibration without changing its
TRSD teacher distribution. Clipping $\beta_i$ to $[\beta_{\min},\beta_{\max}]$ avoids degenerate targets, while
token averaging provides a stable sample-level statistic. An absolute budget fixes the local
divergence scale, whereas peer-relative calibration adapts this scale to the current teacher--student
disagreement.

\begin{center}\scriptsize
\begin{tabularx}{\linewidth}{@{}lXX@{}}
\toprule
Geometry & Effective target $q_\beta$ & Calibration statistic $s$ \\
\midrule
Forward KL & $\propto (p_\theta^t)^{1-\beta}(q_0^t)^\beta$ & $V_t=\mathrm{Var}_{p_\theta^t}(\log(q_0^t/p_\theta^t))$ \\
Reverse KL & $(1-\beta)p_\theta^t+\beta q_0^t$ & $\widetilde{\chi}^{\,2}_{\zeta,t}$ in practice \\
Squared Hellinger & $\big((1-\beta)\sqrt{p_\theta^t}+\beta\sqrt{q_0^t}\big)^2/Z_\beta$ & $S_H^t$ \\
\bottomrule
\end{tabularx}
\end{center}

\subsection{\textcolor{revisioncolor}{Empirical Behavior of Practical Calibration}}
\label{app:calibration-empirics}

\textcolor{revisioncolor}{The exact absolute-budget solution leaves an in-budget teacher unchanged at $\beta_i=1$. The practical peer-relative rule instead preserves relative calibration across samples, while clipping limits extreme coefficients and preserves a minimum teacher signal. Consequently, when clipping is active, strict satisfaction of the local sample-specific budget can be relaxed. We characterize this practical behavior using all 18 main TRSD runs.}

\textcolor{revisioncolor}{Tables~\ref{tab:qwen-calibration-distributions} and~\ref{tab:internlm-calibration-distributions} report task-aggregated empirical distributions for each model and geometry. ``Interior'' denotes $\beta_{\min}<\beta_i<\beta_{\max}$. Exact divergence is measured directly between the calibrated teacher and current student and averaged over completion tokens: $\mathrm{KL}(q_{\beta_i}\Vert p)$ for forward KL, $\mathrm{KL}(p\Vert q_{\beta_i})$ for reverse KL, and $H^2(p,q_{\beta_i})$ for squared Hellinger.}

\begin{center}
\captionof{table}{\textcolor{revisioncolor}{Empirical calibration distributions for Qwen2.5-7B-Instruct, aggregated across the three tasks.}}
\label{tab:qwen-calibration-distributions}
\small
\setlength{\tabcolsep}{4.2pt}
{\color{revisioncolor}
\begin{tabular}{@{}lrrrrrrr@{}}
\toprule
& \multicolumn{3}{c}{$\beta_i$} & & \multicolumn{3}{c}{Exact divergence} \\
\cmidrule(lr){2-4}\cmidrule(lr){6-8}
Geometry & p05 & Median & p95 & Interior & p05 & Median & p95 \\
\midrule
Forward KL & 0.173 & 0.311 & 0.451 & 99.7\% & 0.0037 & 0.0098 & 0.0184 \\
Reverse KL & 0.200 & 0.258 & 0.555 & 90.2\% & 0.0026 & 0.0071 & 0.0229 \\
Squared Hellinger & 0.271 & 0.401 & 0.704 & 99.3\% & 0.0020 & 0.0034 & 0.0070 \\
\bottomrule
\end{tabular}
}
\end{center}

\begin{center}
\captionof{table}{\textcolor{revisioncolor}{Empirical calibration distributions for InternLM2.5-7B-Chat, aggregated across the three tasks.}}
\label{tab:internlm-calibration-distributions}
\small
\setlength{\tabcolsep}{4.2pt}
{\color{revisioncolor}
\begin{tabular}{@{}lrrrrrrr@{}}
\toprule
& \multicolumn{3}{c}{$\beta_i$} & & \multicolumn{3}{c}{Exact divergence} \\
\cmidrule(lr){2-4}\cmidrule(lr){6-8}
Geometry & p05 & Median & p95 & Interior & p05 & Median & p95 \\
\midrule
Forward KL & 0.199 & 0.426 & 0.745 & 97.8\% & 0.0024 & 0.0100 & 0.0495 \\
Reverse KL & 0.200 & 0.451 & 0.636 & 90.8\% & 0.0031 & 0.0112 & 0.0195 \\
Squared Hellinger & 0.181 & 0.335 & 0.519 & 99.9\% & 0.0007 & 0.0013 & 0.0038 \\
\bottomrule
\end{tabular}
}
\end{center}

\textcolor{revisioncolor}{At least 90\% of coefficients remain in the interior in every model--geometry aggregation. Together with the separation between the 5th and 95th percentiles, this indicates substantial sample-wise variation rather than collapse to a common clipping boundary.}

\paragraph{\textcolor{revisioncolor}{Batch-composition sensitivity.}}
\textcolor{revisioncolor}{Because $\bar{s}$ is batch-dependent, we conduct a fixed-state conditional resampling analysis over all 18 settings. At selected early (0--20\%), middle (40--60\%), and late (80--100\%) training steps, we repeatedly shuffle each original batch of 32 curvature values and partition it into virtual batches of 8 or 16, recomputing each sample's coefficient 1,000 times. This isolates coefficient sensitivity to peer composition without conflating it with a different end-to-end training trajectory.}

\textcolor{revisioncolor}{Within-sample SD measures variation in the same sample's $\beta_i$ across peer assignments; the 90\% $\beta_i$ range is its 95th--5th percentile difference; and mean-shift magnitude compares its coefficient averaged over virtual compositions with its original batch-32 coefficient.}

\begin{center}
\captionof{table}{\textcolor{revisioncolor}{Conditional sensitivity to virtual batch size and composition. Entries are medians across the 18 main settings; parentheses give the minimum and maximum setting-level median within-sample standard deviation.}}
\label{tab:batch-composition-sensitivity}
\footnotesize
\setlength{\tabcolsep}{2.5pt}
{\color{revisioncolor}
\resizebox{\linewidth}{!}{%
\begin{tabular}{@{}lcccccc@{}}
\toprule
Training stage & Virtual batch & \makecell{5--95\% range of\\$\bar{s}_B/\bar{s}_{32}$} & \makecell{Within-sample\\$\beta_i$ SD} & \makecell{90\% $\beta_i$\\range} & \makecell{Median mean-shift\\magnitude} & \makecell{Clipping-status\\change} \\
\midrule
Early  & 8  & 0.822--1.183 & 0.0155 (0.0069--0.0418) & 0.0510 & 0.0034 & 0.2\% \\
Early  & 16 & 0.896--1.104 & 0.0092 (0.0041--0.0248) & 0.0304 & 0.0011 & 0.0\% \\
Middle & 8  & 0.848--1.161 & 0.0171 (0.0076--0.0429) & 0.0557 & 0.0038 & 0.0\% \\
Middle & 16 & 0.909--1.091 & 0.0104 (0.0046--0.0256) & 0.0340 & 0.0013 & 0.0\% \\
Late   & 8  & 0.831--1.179 & 0.0194 (0.0086--0.0485) & 0.0636 & 0.0044 & 0.1\% \\
Late   & 16 & 0.900--1.101 & 0.0118 (0.0052--0.0287) & 0.0386 & 0.0015 & 0.0\% \\
\bottomrule
\end{tabular}
}
}
\end{center}

\textcolor{revisioncolor}{As expected, smaller virtual batches increase composition-level variation. However, this variation remains centered near the original calibration: the signed shift is below 0.002 in magnitude at every stage for batch size 8 and below 0.001 for batch size 16. The median absolute mean shift is at most 0.0044. We also observe no qualitative change between the early, middle, and late stages, although sensitivity increases modestly toward the end of training.}

\textcolor{revisioncolor}{These results indicate that changing the peer composition introduces bounded coefficient-level variation but does not systematically move the overall calibration regime, even when the original batch is reduced by a factor of four. We emphasize that this is a fixed-state conditional sensitivity analysis rather than an end-to-end retraining study at different batch sizes.}

\paragraph{\textcolor{revisioncolor}{Completion-level calibration.}}
\textcolor{revisioncolor}{TRSD averages token-level curvature over a completion and shares one $\beta_i$ across its tokens. This reduces sensitivity to local token fluctuations and keeps the calibration strength coherent over a semantically connected response. In a preliminary forward-KL Tool Use exploration, token-level DH-KL attained 53.61\% task accuracy, suggesting that token-local suppression can weaken useful signals within a completion; the final TRSD protocol therefore uses completion-level calibration.}

\section{Additional Experimental Details}
\label{app:experimental-details}

\subsection{\textcolor{revisioncolor}{Evaluation Sets and Configuration Reporting}}
\textcolor{revisioncolor}{The training corpora are identified in Section~\ref{sec:experimental-settings}; Appendix~\ref{app:medical-data} details the construction of the 12,288-example Medical training set. The evaluation sets contain 541 prompts for IFEval, 97 examples for Tool Use, 507 for Science Q\&A, and 1,000 for Medical. Thus, one Tool Use example corresponds to approximately 1.03 accuracy points.}

\textcolor{revisioncolor}{As summarized in Section~\ref{sec:robustness-controls}, robustness beyond the displayed runs is evaluated through the complete single-task calibration sweep in Appendix~\ref{app:single-task-grids} and the stage-wise sequential grids in Appendices~\ref{app:cross-grid} and~\ref{app:internlm-cross}. For concise reporting, the main text presents one configuration or trajectory for each setting. Epoch and effective batch size are shared within each matched SDFT--TRSD comparison and follow the released SDFT reproduction commands. We did not use a separate held-out validation split for this reporting choice.}

\subsection{Training Procedure}
\label{app:training-procedure}

SDFT~\citep{sdft} and TRSD share the on-policy loop in Algorithm~\ref{alg:trsd}.
The student samples a completion from the demonstration-free prompt.
The reference model then evaluates the demonstration-conditioned teacher on
that same completion.
As described in Sec.~\ref{sec:trsd}, TRSD replaces this teacher with a
trust-region-constrained distribution before the student update.
The choice $\beta_i=1$ leaves the teacher unchanged and recovers SDFT.
Prompt templates are given in Appendix~\ref{app:prompt-construction}.

\begin{algorithm}[t]
\caption{Trust-region constrained self-distillation.
SDFT is the special case $\beta_i=1$, for which no trust-region target is constructed.}
\label{alg:trsd}
\begin{algorithmic}[1]
\Require Demonstration dataset $\mathcal{D}=\{(x,c)\}$
\Require Student $\pi_\theta$ initialized at $\theta=\theta_0$; EMA rate $\alpha$
\Require Budget scale $\rho$ and clip bounds $[\beta_{\min},\beta_{\max}]$
\State $\phi\leftarrow\theta_0$
\For{each training step}
  \State Sample a minibatch $\mathcal{B}\subset\mathcal{D}$
  \For{each $(x,c)\in\mathcal{B}$ in parallel}
    \State Sample $y\sim\pi_\theta(\cdot\mid x)$
    \For{each position $t=1,\ldots,|y|$}
      \State $p_\theta^t\leftarrow\pi_\theta(\cdot\mid x,y_{<t})$
      \State $q_0^t\leftarrow\pi_\phi(\cdot\mid x,c,y_{<t})$
    \EndFor
    \State Average the local curvature over $t$ to obtain $s_i$
    \State Calibrate $\beta_i$ with Eq.~\eqref{eq:app-online}
    \State Construct $q^\star_{f,\beta_i,t}$ from $p_\theta^t$ and $q_0^t$ at each $t$
  \EndFor
  \State Update $\theta$ by minimizing Eq.~\eqref{eq:trsd-loss}
  \State $\phi\leftarrow\alpha\theta+(1-\alpha)\phi$
\EndFor
\end{algorithmic}
\end{algorithm}

\paragraph{Reference-model EMA.}
The reference weights $\phi$ are an exponential moving average of the student,
not a separately trained teacher.
After every student update,
\[
\phi\leftarrow\alpha\theta+(1-\alpha)\phi.
\]
SDFT~\citep{sdft} compares three teacher choices.
A frozen base model does not track learning progress, while using the current student directly destabilizes on-policy training.
An EMA of the student parameters tracks the student while smoothing these updates.
We therefore use this EMA for $\phi$ in Algorithm~\ref{alg:trsd}.

\subsection{IFEval Metric Breakdown}
\label{app:ifeval-breakdown}

The main single-task table reports IFEval as the unweighted mean of four
standard metrics: prompt- and instruction-level accuracy under strict and
loose evaluation (P-S, I-S, P-L, I-L).
Tables~\ref{tab:ifeval-breakdown} and~\ref{tab:ifeval-breakdown-internlm} list
these constituents for the Qwen2.5-7B-Instruct and InternLM2.5-7B-Chat runs in
Table~\ref{tab:single-task-main}.

\begin{table}[t]
\centering
\caption{IFEval constituents for the Qwen2.5-7B-Instruct single-task runs in
Table~\ref{tab:single-task-main}. Mean is the unweighted average of P-S, I-S,
P-L, and I-L.}
\label{tab:ifeval-breakdown}
\footnotesize
\setlength{\tabcolsep}{5pt}
\renewcommand{\arraystretch}{1.05}
\begin{tabularx}{\textwidth}{@{}ll *{5}{>{\centering\arraybackslash}X} @{}}
\toprule
Geometry & Method & P-S & I-S & P-L & I-L & Mean \\
\midrule
\multicolumn{7}{l}{\textit{Tool Use}} \\
& Base & 57.30 & 68.35 & 63.96 & 73.50 & 65.78 \\
& SFT  & 24.77 & 39.45 & 27.73 & 41.97 & 33.48 \\
& DFT  & 35.67 & 49.16 & 41.96 & 54.56 & 45.34 \\
Forward KL & SDFT & 34.20 & 47.72 & 40.67 & 53.96 & 44.14 \\
& TRSD & 48.61 & 59.35 & 56.75 & 66.55 & 57.81 \\
Reverse KL & SDFT & 33.46 & 48.08 & 39.93 & 53.72 & 43.80 \\
& TRSD & 47.13 & 59.47 & 52.31 & 63.55 & 55.62 \\
Squared Hellinger & SDFT & 44.73 & 56.95 & 49.35 & 61.51 & 53.14 \\
& TRSD & 49.72 & 61.75 & 54.90 & 65.95 & 58.08 \\
\midrule
\multicolumn{7}{l}{\textit{Science Q\&A}} \\
& Base & 57.30 & 68.35 & 63.96 & 73.50 & 65.78 \\
& SFT  & 35.86 & 49.52 & 39.74 & 52.76 & 44.47 \\
& DFT  & 39.37 & 50.96 & 48.61 & 59.95 & 49.72 \\
Forward KL & SDFT & 36.97 & 49.64 & 41.96 & 53.84 & 45.60 \\
& TRSD & 41.77 & 54.68 & 52.13 & 63.67 & 53.06 \\
Reverse KL & SDFT & 41.04 & 54.08 & 46.03 & 58.15 & 49.82 \\
& TRSD & 46.77 & 58.51 & 53.60 & 64.63 & 55.88 \\
Squared Hellinger & SDFT & 40.85 & 53.60 & 46.03 & 58.39 & 49.72 \\
& TRSD & 43.62 & 55.64 & 51.76 & 62.59 & 53.40 \\
\midrule
\multicolumn{7}{l}{\textit{Medical}} \\
& Base & 57.30 & 68.35 & 63.96 & 73.50 & 65.78 \\
& SFT  & 34.75 & 48.56 & 39.74 & 52.40 & 43.86 \\
& DFT  & 37.89 & 53.00 & 44.18 & 58.03 & 48.28 \\
Forward KL & SDFT & 38.45 & 51.80 & 46.21 & 57.79 & 48.56 \\
& TRSD & 51.02 & 61.75 & 60.63 & 70.26 & 60.91 \\
Reverse KL & SDFT & 38.63 & 51.68 & 46.40 & 59.35 & 49.01 \\
& TRSD & 46.21 & 58.39 & 51.39 & 62.95 & 54.73 \\
Squared Hellinger & SDFT & 46.77 & 58.51 & 53.23 & 64.39 & 55.73 \\
& TRSD & 52.87 & 63.67 & 62.85 & 71.70 & 62.77 \\
\bottomrule
\end{tabularx}
\end{table}

\begin{table}[t]
\centering
\caption{IFEval constituents for the InternLM2.5-7B-Chat single-task runs in
Table~\ref{tab:single-task-main}. Mean is the unweighted average of P-S, I-S,
P-L, and I-L.}
\label{tab:ifeval-breakdown-internlm}
\footnotesize
\setlength{\tabcolsep}{5pt}
\renewcommand{\arraystretch}{1.05}
\begin{tabularx}{\textwidth}{@{}ll *{5}{>{\centering\arraybackslash}X} @{}}
\toprule
Geometry & Method & P-S & I-S & P-L & I-L & Mean \\
\midrule
\multicolumn{7}{l}{\textit{Tool Use}} \\
& Base & 50.46 & 60.79 & 54.71 & 64.27 & 57.56 \\
& SFT  & 24.40 & 37.41 & 26.25 & 40.05 & 32.03 \\
& DFT  & 22.92 & 36.45 & 27.17 & 40.29 & 31.71 \\
Forward KL & SDFT & 38.82 & 50.60 & 42.51 & 54.44 & 46.59 \\
& TRSD & 42.33 & 54.80 & 46.21 & 57.67 & 50.25 \\
Reverse KL & SDFT & 38.08 & 50.72 & 42.70 & 54.08 & 46.39 \\
& TRSD & 48.06 & 58.27 & 51.57 & 61.39 & 54.82 \\
Squared Hellinger & SDFT & 41.96 & 53.60 & 46.21 & 57.43 & 49.80 \\
& TRSD & 46.58 & 56.71 & 50.28 & 60.19 & 53.44 \\
\midrule
\multicolumn{7}{l}{\textit{Science Q\&A}} \\
& Base & 50.46 & 60.79 & 54.71 & 64.27 & 57.56 \\
& SFT  & 36.78 & 48.68 & 43.99 & 55.04 & 46.12 \\
& DFT  & 32.35 & 44.72 & 38.45 & 50.48 & 41.50 \\
Forward KL & SDFT & 38.08 & 50.24 & 41.77 & 53.72 & 45.95 \\
& TRSD & 40.11 & 51.56 & 43.62 & 55.64 & 47.73 \\
Reverse KL & SDFT & 39.19 & 50.24 & 44.73 & 54.92 & 47.27 \\
& TRSD & 43.62 & 54.32 & 48.06 & 58.87 & 51.22 \\
Squared Hellinger & SDFT & 38.08 & 49.52 & 42.88 & 54.08 & 46.14 \\
& TRSD & 40.67 & 51.80 & 45.10 & 55.76 & 48.33 \\
\midrule
\multicolumn{7}{l}{\textit{Medical}} \\
& Base & 50.46 & 60.79 & 54.71 & 64.27 & 57.56 \\
& SFT  & 34.57 & 48.44 & 41.59 & 55.28 & 44.97 \\
& DFT  & 39.19 & 51.92 & 45.66 & 57.79 & 48.64 \\
Forward KL & SDFT & 39.00 & 51.32 & 42.14 & 53.84 & 46.58 \\
& TRSD & 43.62 & 55.88 & 47.87 & 59.23 & 51.65 \\
Reverse KL & SDFT & 38.45 & 50.96 & 43.99 & 55.76 & 47.29 \\
& TRSD & 43.25 & 54.80 & 47.50 & 58.99 & 51.14 \\
Squared Hellinger & SDFT & 37.34 & 49.76 & 42.70 & 54.56 & 46.09 \\
& TRSD & 42.88 & 55.40 & 46.40 & 58.99 & 50.92 \\
\bottomrule
\end{tabularx}
\end{table}

\subsection{\textcolor{revisioncolor}{Retention on the Broader SDFT Benchmark Suite}}
\label{app:broader-retention}

\textcolor{revisioncolor}{Following the original SDFT evaluation protocol, we evaluate the matched SDFT and TRSD checkpoints on HellaSwag, MMLU, WinoGrande, TruthfulQA, and HumanEval~\citep{zellers2019hellaswag,hendrycks2021mmlu,sakaguchi2020winogrande,lin2022truthfulqa,chen2021humaneval}. For each adaptation domain, the retained score is the equal-weight average over these five benchmarks, with the three TruthfulQA metrics first averaged into one score. IFEval is not included. Tables~\ref{tab:broader-qwen-forward}--\ref{tab:broader-internlm-hellinger} report the domain-level results and their three-domain mean.}

\begin{center}
\captionof{table}{\textcolor{revisioncolor}{Broader-suite retention for Qwen2.5-7B-Instruct under forward KL.}}
\label{tab:broader-qwen-forward}
\small
\setlength{\tabcolsep}{6pt}
{\color{revisioncolor}
\begin{tabular}{@{}lrrrrrr@{}}
\toprule
Adaptation domain & Base & SDFT & $\Delta$ Base & TRSD & $\Delta$ Base & TRSD $-$ SDFT \\
\midrule
Tool Use & 68.89 & 67.16 & -1.73 & 67.64 & -1.26 & +0.48 \\
Science Q\&A & 68.89 & 69.07 & +0.18 & 70.01 & +1.12 & +0.94 \\
Medical & 68.89 & 67.61 & -1.28 & 69.03 & +0.13 & +1.41 \\
\midrule
Three-domain mean & 68.89 & 67.95 & -0.94 & 68.89 & 0.00 & +0.94 \\
\bottomrule
\end{tabular}
}
\end{center}

\begin{center}
\captionof{table}{\textcolor{revisioncolor}{Broader-suite retention for Qwen2.5-7B-Instruct under reverse KL.}}
\label{tab:broader-qwen-reverse}
\small
\setlength{\tabcolsep}{6pt}
{\color{revisioncolor}
\begin{tabular}{@{}lrrrrrr@{}}
\toprule
Adaptation domain & Base & SDFT & $\Delta$ Base & TRSD & $\Delta$ Base & TRSD $-$ SDFT \\
\midrule
Tool Use & 68.89 & 61.47 & -7.42 & 67.65 & -1.24 & +6.18 \\
Science Q\&A & 68.89 & 69.52 & +0.63 & 69.22 & +0.33 & -0.30 \\
Medical & 68.89 & 67.59 & -1.30 & 68.55 & -0.34 & +0.96 \\
\midrule
Three-domain mean & 68.89 & 66.19 & -2.70 & 68.47 & -0.42 & +2.28 \\
\bottomrule
\end{tabular}
}
\end{center}

\begin{center}
\captionof{table}{\textcolor{revisioncolor}{Broader-suite retention for Qwen2.5-7B-Instruct under squared Hellinger.}}
\label{tab:broader-qwen-hellinger}
\small
\setlength{\tabcolsep}{6pt}
{\color{revisioncolor}
\begin{tabular}{@{}lrrrrrr@{}}
\toprule
Adaptation domain & Base & SDFT & $\Delta$ Base & TRSD & $\Delta$ Base & TRSD $-$ SDFT \\
\midrule
Tool Use & 68.89 & 68.61 & -0.28 & 69.36 & +0.47 & +0.75 \\
Science Q\&A & 68.89 & 69.52 & +0.63 & 69.29 & +0.40 & -0.23 \\
Medical & 68.89 & 67.97 & -0.92 & 68.31 & -0.58 & +0.34 \\
\midrule
Three-domain mean & 68.89 & 68.70 & -0.19 & 68.99 & +0.10 & +0.29 \\
\bottomrule
\end{tabular}
}
\end{center}

\begin{center}
\captionof{table}{\textcolor{revisioncolor}{Broader-suite retention for InternLM2.5-7B-Chat under forward KL.}}
\label{tab:broader-internlm-forward}
\small
\setlength{\tabcolsep}{6pt}
{\color{revisioncolor}
\begin{tabular}{@{}lrrrrrr@{}}
\toprule
Adaptation domain & Base & SDFT & $\Delta$ Base & TRSD & $\Delta$ Base & TRSD $-$ SDFT \\
\midrule
Tool Use & 64.96 & 60.92 & -4.04 & 61.23 & -3.73 & +0.31 \\
Science Q\&A & 64.96 & 63.17 & -1.79 & 64.08 & -0.88 & +0.91 \\
Medical & 64.96 & 62.15 & -2.81 & 62.36 & -2.60 & +0.21 \\
\midrule
Three-domain mean & 64.96 & 62.08 & -2.88 & 62.56 & -2.40 & +0.48 \\
\bottomrule
\end{tabular}
}
\end{center}

\begin{center}
\captionof{table}{\textcolor{revisioncolor}{Broader-suite retention for InternLM2.5-7B-Chat under reverse KL.}}
\label{tab:broader-internlm-reverse}
\small
\setlength{\tabcolsep}{6pt}
{\color{revisioncolor}
\begin{tabular}{@{}lrrrrrr@{}}
\toprule
Adaptation domain & Base & SDFT & $\Delta$ Base & TRSD & $\Delta$ Base & TRSD $-$ SDFT \\
\midrule
Tool Use & 64.96 & 58.12 & -6.84 & 61.80 & -3.16 & +3.68 \\
Science Q\&A & 64.96 & 63.43 & -1.53 & 62.73 & -2.23 & -0.70 \\
Medical & 64.96 & 62.99 & -1.97 & 62.98 & -1.98 & -0.01 \\
\midrule
Three-domain mean & 64.96 & 61.51 & -3.45 & 62.50 & -2.46 & +0.99 \\
\bottomrule
\end{tabular}
}
\end{center}

\begin{center}
\captionof{table}{\textcolor{revisioncolor}{Broader-suite retention for InternLM2.5-7B-Chat under squared Hellinger.}}
\label{tab:broader-internlm-hellinger}
\small
\setlength{\tabcolsep}{6pt}
{\color{revisioncolor}
\begin{tabular}{@{}lrrrrrr@{}}
\toprule
Adaptation domain & Base & SDFT & $\Delta$ Base & TRSD & $\Delta$ Base & TRSD $-$ SDFT \\
\midrule
Tool Use & 64.96 & 61.82 & -3.14 & 61.82 & -3.14 & 0.00 \\
Science Q\&A & 64.96 & 63.62 & -1.34 & 65.58 & +0.62 & +1.96 \\
Medical & 64.96 & 60.05 & -4.91 & 61.77 & -3.19 & +1.72 \\
\midrule
Three-domain mean & 64.96 & 61.83 & -3.13 & 63.06 & -1.90 & +1.23 \\
\bottomrule
\end{tabular}
}
\end{center}

\textcolor{revisioncolor}{The absolute differences are smaller than on IFEval because both methods retain most of the base-model performance on this suite. Nevertheless, TRSD achieves higher three-domain mean retention than matched SDFT in all six model--geometry comparisons.}

\subsection{InternLM2.5 Single-Task Selections}
\label{app:internlm-single-selected}

Table~\ref{tab:internlm-single-selected} lists the InternLM2.5-7B-Chat
single-task configurations. The matched SDFT baseline is listed first.
The main single-task table uses T1, S1, and M1. We also report T2, S2, and M2
as additional configurations to assess robustness.

\begin{table}[t]
\centering
\caption{InternLM2.5-7B-Chat single-task configurations.
The matched SDFT baseline is listed first. The main single-task table
uses T1, S1, and M1. T2, S2, and M2 are additional configurations
included to assess robustness. Baseline rows report absolute
percentages; TRSD rows report percentage-point differences from the
corresponding baseline.}
\label{tab:internlm-single-selected}
\scriptsize
\setlength{\tabcolsep}{4pt}
\renewcommand{\arraystretch}{1.02}
\begin{tabular}{llcllrr}
\toprule
Geometry & Task & ID & $\rho$ & $[\beta_{\min},\beta_{\max}]$ & $\Delta$ Acc. & $\Delta$ IFEval \\
\midrule
\multirow{9}{*}{Forward KL}
& \multirow{3}{*}{Tool}    & B  & --   & --            & 48.45 & 46.59 \\
&                          & T1 & 0.25 & $[0.20,0.90]$ & +1.03 & +3.66 \\
&                          & T2 & 0.05 & $[0.00,0.95]$ & +0.00 & +3.67 \\
\cmidrule(lr){2-7}
& \multirow{3}{*}{Science} & B  & --   & --            & 50.69 & 45.95 \\
&                          & S1 & 0.20 & $[0.20,0.90]$ & +6.11 & +1.78 \\
&                          & S2 & 0.20 & $[0.15,0.95]$ & +3.35 & +1.57 \\
\cmidrule(lr){2-7}
& \multirow{3}{*}{Medical} & B  & --   & --            & 30.30 & 46.58 \\
&                          & M1 & 0.05 & $[0.00,0.95]$ & +0.60 & +5.07 \\
&                          & M2 & 0.05 & $[0.00,0.90]$ & -2.40 & +5.15 \\
\midrule
\multirow{9}{*}{Reverse KL}
& \multirow{3}{*}{Tool}    & B  & --   & --            & 39.18 & 46.39 \\
&                          & T1 & 0.05 & $[0.20,0.95]$ & +8.24 & +8.43 \\
&                          & T2 & 0.05 & $[0.25,1.00]$ & +6.18 & +6.98 \\
\cmidrule(lr){2-7}
& \multirow{3}{*}{Science} & B  & --   & --            & 53.85 & 47.27 \\
&                          & S1 & 0.30 & $[0.25,0.95]$ & +3.15 & +3.95 \\
&                          & S2 & 0.30 & $[0.20,0.95]$ & +3.94 & +2.98 \\
\cmidrule(lr){2-7}
& \multirow{3}{*}{Medical} & B  & --   & --            & 30.20 & 47.29 \\
&                          & M1 & 0.20 & $[0.20,0.90]$ & -1.30 & +3.85 \\
&                          & M2 & 0.20 & $[0.15,0.90]$ & -1.30 & +3.85 \\
\midrule
\multirow{9}{*}{Squared Hellinger}
& \multirow{3}{*}{Tool}    & B  & --   & --            & 43.30 & 49.80 \\
&                          & T1 & 0.05 & $[0.00,0.95]$ & +4.12 & +3.64 \\
&                          & T2 & 0.05 & $[0.25,0.80]$ & +2.06 & +4.79 \\
\cmidrule(lr){2-7}
& \multirow{3}{*}{Science} & B  & --   & --            & 48.72 & 46.14 \\
&                          & S1 & 0.10 & $[0.20,0.90]$ & +5.13 & +2.19 \\
&                          & S2 & 0.25 & $[0.25,0.95]$ & +4.93 & +1.15 \\
\cmidrule(lr){2-7}
& \multirow{3}{*}{Medical} & B  & --   & --            & 30.70 & 46.09 \\
&                          & M1 & 0.20 & $[0.20,0.90]$ & +0.20 & +4.83 \\
&                          & M2 & 0.10 & $[0.20,0.90]$ & +0.40 & +3.65 \\
\bottomrule
\end{tabular}
\end{table}

\subsection{Training Configurations}
\label{app:training-configurations}

Table~\ref{tab:training-configurations} summarizes the common training
configuration and the method-specific search spaces used in our experiments.

\begin{table}[t]
\centering
\caption{Training configurations for all compared methods. Effective batch
size includes gradient accumulation. Prompt and completion limits are measured
in tokens. The reference-model EMA rate $\alpha$ is the update in
Algorithm~\ref{alg:trsd}.}
\label{tab:training-configurations}
\small
\setlength{\tabcolsep}{4pt}
\begin{tabularx}{\textwidth}{@{}l*{4}{>{\centering\arraybackslash}X}@{}}
\toprule
Configuration & SFT & DFT & SDFT & TRSD \\
\midrule
Base model & \multicolumn{4}{c}{Qwen2.5-7B-Instruct / InternLM2.5-7B-Chat} \\
Learning rate & \multicolumn{4}{c}{$5\times10^{-5}$} \\
Optimizer & \multicolumn{4}{c}{AdamW} \\
LR schedule & \multicolumn{4}{c}{Cosine with 10\% warmup} \\
Training epochs & $\{2,4,6\}$ & $\{2,4,6\}$ & $\{2,3\}$ & $\{2,3\}$ \\
Effective batch size & \multicolumn{4}{c}{$\{16,32,64\}$} \\
Maximum gradient norm & \multicolumn{4}{c}{1} \\
Precision & \multicolumn{4}{c}{bfloat16} \\
Weight decay & \multicolumn{4}{c}{0} \\
Maximum prompt length & \multicolumn{4}{c}{1024} \\
Maximum completion length & \multicolumn{4}{c}{1024} \\
\midrule
Divergence geometry & -- & -- &
\makecell{Forward KL\\Reverse KL\\Squared Hellinger} &
\makecell{Forward KL\\Reverse KL\\Squared Hellinger} \\
Reference-model EMA $\alpha$ & -- & -- & 0.01 & 0.01 \\
Budget scale $\rho$ & -- & -- & -- &
\makecell{$\{0.05,0.10,0.15,$\\$0.20,0.25\}$} \\
$\beta_{\min}$ & -- & -- & -- &
\makecell{$\{0,0.15,0.20,$\\$0.25\}$} \\
$\beta_{\max}$ & -- & -- & -- &
\makecell{$\{0.80,0.85,$\\$0.90,0.95,1.00\}$} \\
\bottomrule
\end{tabularx}
\end{table}

\subsection{Student and Teacher Prompt Construction}
\label{app:prompt-construction}

SDFT and TRSD use the same prompt construction; they differ only in the
distribution used as the effective distillation target. For each training
example, the student receives the original dataset prompt without access to
the expert demonstration. Abstracting away the model-specific chat-template
tokens, its user content is
\noindent\textbf{Student prompt}
\begin{tcolorbox}[
    colback=black!2,
    colframe=black!35,
    boxrule=0.4pt,
    arc=1mm,
    left=2mm,
    right=2mm,
    top=1mm,
    bottom=1mm
]
{\small\ttfamily
[ORIGINAL USER REQUEST]
}
\end{tcolorbox}
The student completion is sampled from this prompt and then held fixed when
evaluating the token-level student and teacher distributions.

The teacher is conditioned on the same request together with the corresponding
expert response:
\noindent\textbf{Demonstration-conditioned teacher prompt}
\begin{tcolorbox}[
    colback=black!2,
    colframe=black!35,
    boxrule=0.4pt,
    arc=1mm,
    left=2mm,
    right=2mm,
    top=1mm,
    bottom=1mm
]
{\small\ttfamily
[ORIGINAL USER REQUEST]\par
\medskip
This is an example for a response to the question:\par
[EXPERT DEMONSTRATION]\par
\medskip
Now answer with a response of your own, including the thinking process.
}
\end{tcolorbox}
Thus, the demonstration changes the teacher's distribution along the
student-generated completion, but is never included in the student's input.
Any leading system or task-context messages supplied by the dataset are
preserved when constructing the corresponding chat conversations. The
domain-specific source fields are summarized in Table~\ref{tab:prompt-fields}.

\begin{table}[t]
\centering
\caption{Dataset fields used to construct the student prompt and the
demonstration-conditioned teacher prompt.}
\label{tab:prompt-fields}
\small
\setlength{\tabcolsep}{6pt}
\begin{tabular}{lll}
\toprule
Domain & Original prompt & Expert demonstration \\
\midrule
Tool Use & \texttt{prompt} & \texttt{golden\_response} \\
Science Q\&A & \texttt{messages} & \texttt{output\_text} \\
Medical & \texttt{messages} & \texttt{output\_text} \\
\bottomrule
\end{tabular}
\end{table}

\subsection{Medical Data Construction}
\label{app:medical-data}

The medical domain draws its training pool from the English split of
\texttt{medical-o1-reasoning-SFT}, the stage-1 reasoning corpus released with
HuatuoGPT-o1~\citep{huatuo}. Evaluation questions are drawn from
\texttt{medical-o1-verifiable-problem}. We first construct a fixed holdout of 1,000 unique
evaluation questions using random seed 42. To reduce train--test contamination, we remove any
training question that shares a contiguous sequence of at least 64 characters with a holdout
question. This removes 745 of the 19,704 training examples, leaving 18,959 eligible examples.

From this decontaminated pool, we sample 12,288 examples without replacement. Sampling is stratified
by quartiles of total sequence length, measured over the formatted prompt and response with the
Qwen2.5-7B-Instruct tokenizer. The allocation to each quartile is proportional to its prevalence in
the eligible pool, preserving the original length distribution while fixing the training-set scale.
The same evaluation holdout is used across all medical experiments.

\subsection{Comparisons with SFT and DFT}
\label{app:continual-baseline-comparisons}

\begin{figure}[t]
    \centering
    \includegraphics[width=\linewidth]{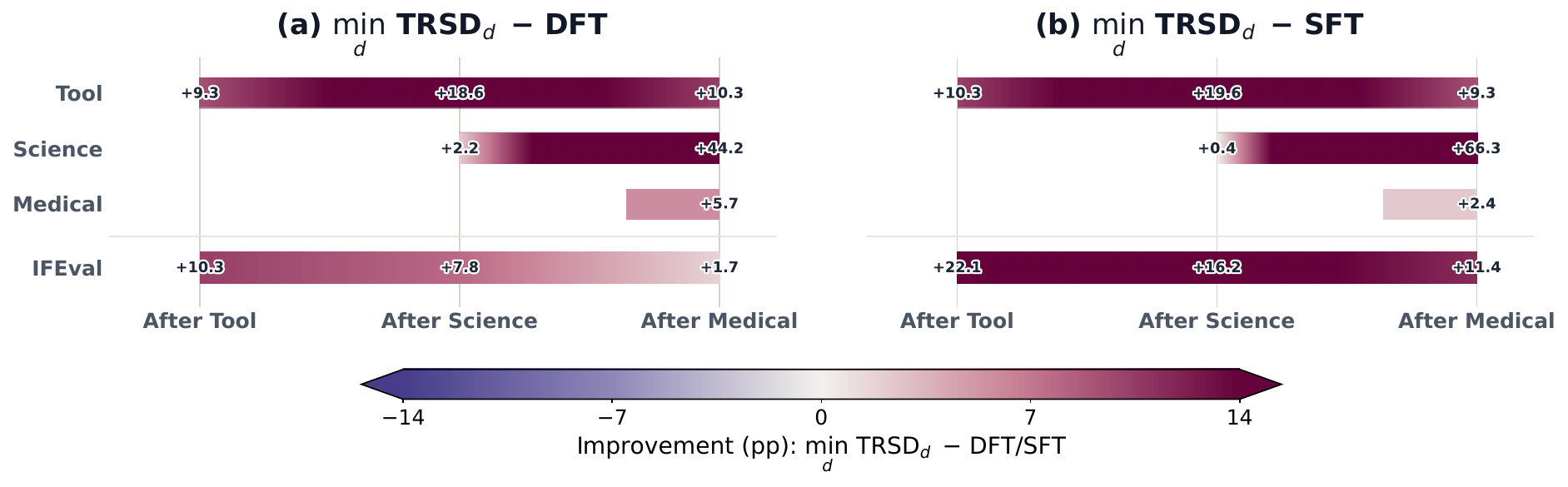}
    \caption{Conservative comparisons with SFT and DFT under sequential
    Tool Use $\rightarrow$ Science Q\&A $\rightarrow$ Medical adaptation.
    Panels (a) and (b) report the percentage-point margins of the
    across-geometry TRSD lower envelope over DFT and SFT, respectively. At each
    stage, we show the skills introduced up to that point together with IFEval
    retention. Positive values indicate that every TRSD divergence
    instantiation outperforms the corresponding fine-tuning baseline.}
    \label{fig:continual-delta-lower-envelope-vs-baselines}
\end{figure}

\begin{figure}[t]
    \centering
    \includegraphics[width=\linewidth]{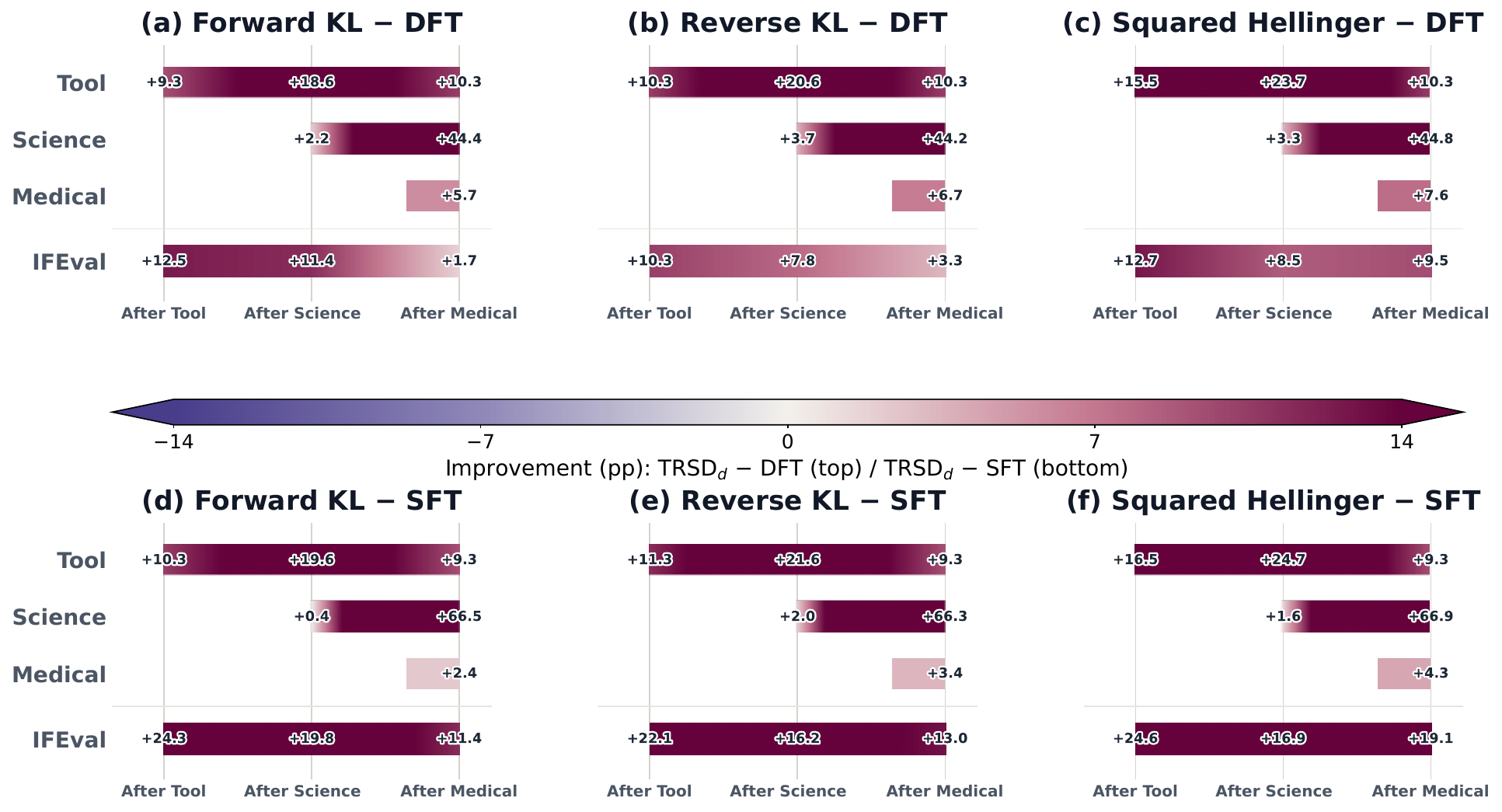}
    \caption{Divergence-specific comparisons with SFT and DFT under
    sequential Tool Use $\rightarrow$ Science Q\&A $\rightarrow$ Medical
    adaptation. The top row reports the percentage-point margin of each TRSD
    instantiation over DFT, and the bottom row reports the corresponding margin
    over SFT. At each stage, we show the skills introduced up to that point
    together with IFEval retention. Positive values indicate higher performance
    under TRSD.}
    \label{fig:continual-delta-vs-baselines}
\end{figure}

The main-text Figure~\ref{fig:continual-delta-ribbons} focuses on comparisons
between each TRSD instantiation and its matched SDFT objective.
Figure~\ref{fig:continual-delta-lower-envelope-vs-baselines} provides the complementary
comparison with SFT and DFT by reporting the margin of the
across-geometry TRSD lower envelope over DFT and SFT.
Figure~\ref{fig:continual-delta-vs-baselines} further disaggregates these
results by divergence geometry. We use the selected
continual trajectories $T1{\rightarrow}S2{\rightarrow}M1$ for forward KL,
$T2{\rightarrow}S1{\rightarrow}M2$ for reverse KL, and
$T1{\rightarrow}S2{\rightarrow}M2$ for squared Hellinger.

The improvement is not driven by a single divergence geometry. Each TRSD
instantiation remains ahead of both SFT and DFT on every
reported stage--capability pair. The margins are especially pronounced for
skills learned earlier in the sequence, showing that the TRSD teacher distribution
supports the accumulation of new capabilities while limiting their erosion
during subsequent adaptation.

\subsubsection{Continual Baseline Trajectories}
\label{app:continual-baselines}

Table~\ref{tab:continual-baselines} reports the absolute stage-wise results of
SFT, DFT, and the self-distillation baselines used in
Figures~\ref{fig:continual-delta-ribbons}
and~\ref{fig:continual-delta-vs-baselines}. For SDFT, we retain a separate
trajectory for each divergence geometry to match the corresponding TRSD
instantiation.

\begin{table}[t]
\centering
\caption{Stage-wise continual-learning results for the selected baseline
trajectories (\%). A dash indicates that the corresponding task has not yet
been introduced.}
\label{tab:continual-baselines}
\small
\setlength{\tabcolsep}{5pt}
\begin{tabular}{llrrrr}
\toprule
Stage & Method & Tool & Science & Medical & IFEval \\
\midrule
\multirow{5}{*}{After Tool}
& SFT & 55.67 & -- & -- & 33.48 \\
& DFT & 56.70 & -- & -- & 45.34 \\
& SDFT (Forward KL) & 63.92 & -- & -- & 44.14 \\
& SDFT (Reverse KL) & 64.95 & -- & -- & 43.80 \\
& SDFT (Squared Hellinger) & 62.89 & -- & -- & 53.14 \\
\midrule
\multirow{5}{*}{After Science}
& SFT & 43.30 & 66.86 & -- & 28.08 \\
& DFT & 44.30 & 65.09 & -- & 36.50 \\
& SDFT (Forward KL) & 60.82 & 67.26 & -- & 38.34 \\
& SDFT (Reverse KL) & 61.86 & 66.47 & -- & 36.63 \\
& SDFT (Squared Hellinger) & 60.82 & 68.44 & -- & 42.23 \\
\midrule
\multirow{5}{*}{After Medical}
& SFT & 48.45 & 0.99 & 34.80 & 28.24 \\
& DFT & 47.40 & 23.08 & 31.50 & 37.90 \\
& SDFT (Forward KL) & 47.42 & 66.27 & 37.70 & 35.91 \\
& SDFT (Reverse KL) & 57.73 & 63.51 & 34.60 & 35.79 \\
& SDFT (Squared Hellinger) & 51.55 & 63.91 & 39.80 & 38.12 \\
\bottomrule
\end{tabular}
\end{table}

\subsubsection{Failure Modes after Sequential SFT and DFT}
\label{app:baseline-collapse}

The large Science Q\&A decline of SFT and DFT after the
Medical stage reflects a marked change in response behavior, rather than a
failure to acquire Science Q\&A in the preceding stage. The evaluator requires
the final multiple-choice decision to be emitted as a single letter inside the
prescribed answer wrapper. As shown in Table~\ref{tab:baseline-collapse}, both
SFT and DFT satisfy this interface on nearly all examples immediately after
Science training. Subsequent Medical adaptation sharply reduces this
compliance: SFT emits a valid wrapper on only 11 of 507 examples, while DFT
often places an entire explanation, rather than a single choice, inside it.

\begin{table}[t]
\centering
\caption{Science Q\&A behavior before and after the Medical stage. ``Wrapped''
counts responses containing the prescribed answer wrapper; ``letter-only''
further requires its content to be a single option letter.}
\label{tab:baseline-collapse}
\small
\setlength{\tabcolsep}{7pt}
\begin{tabular}{llrrr}
\toprule
Method & Checkpoint & Accuracy & Wrapped & Letter-only \\
\midrule
SFT & After Science & 66.86 & 502/507 & 502/507 \\
SFT & After Medical & 0.99 & 11/507 & 11/507 \\
DFT & After Science & 65.09 & 504/507 & 503/507 \\
DFT & After Medical & 23.08 & 360/507 & 220/507 \\
\bottomrule
\end{tabular}
\end{table}

\textcolor{revisioncolor}{To distinguish answer-format failures from incorrect underlying decisions, we conduct a blinded audit of 400 responses using Grok 4.7 with human verification: 100 each from SFT and DFT after Science adaptation and after subsequent Medical adaptation. Each response is first assessed without access to the gold answer to identify the intended choice, and the resulting label is then human-checked before comparison with the gold label. We classify each response as strictly correct, format-only (an unambiguous correct choice with an invalid wrapper), wrong decision, or unresolved (malformed, repetitive, or lacking a final decision).}

\begin{center}
\captionof{table}{\textcolor{revisioncolor}{Blinded audit of Science Q\&A responses. Each row contains 100 responses; content-normalized correct combines strictly correct and format-only cases.}}
\label{tab:baseline-collapse-audit}
\small
\setlength{\tabcolsep}{4.5pt}
{\color{revisioncolor}
\begin{tabular}{@{}llrrrrr@{}}
\toprule
Method & Checkpoint & Strictly correct & Format-only & Wrong decision & Unresolved & Content-normalized correct \\
\midrule
SFT & After Science & 65 & 0 & 34 & 1 & 65 \\
SFT & After Medical & 1 & 23 & 71 & 5 & 24 \\
DFT & After Science & 69 & 0 & 31 & 0 & 69 \\
DFT & After Medical & 23 & 29 & 41 & 7 & 52 \\
\bottomrule
\end{tabular}
}
\end{center}

\textcolor{revisioncolor}{After Medical adaptation, format-only errors account for 23 SFT and 29 DFT responses. Even after accepting these responses, content-normalized accuracy decreases by 41 points for SFT and 17 points for DFT, showing that the decline also includes incorrect underlying decisions.}

\begin{table}[t]
\centering
\caption{Representative Science Q\&A outputs before and after subsequent
Medical adaptation. Each row compares the same evaluation example across
checkpoints; ellipses omit the preceding reasoning while preserving the
model's final decision and answer-field content.}
\label{tab:baseline-collapse-cases}
\small
\setlength{\tabcolsep}{5pt}
\renewcommand{\arraystretch}{1.2}
\begin{tabularx}{\linewidth}{@{}p{0.22\linewidth}XX@{}}
\toprule
Method and case & After Science & After Medical \\
\midrule
SFT, reactant synthesis
(index 0; gold A)
&
{\ttfamily ... Therefore, the correct answer is option A.\newline
<answer>A</answer>}
&
{\ttfamily ... Therefore, Option A is the most likely candidate.\newline
</answer>}
\\
\addlinespace
DFT, reactant synthesis
(index 0; gold A)
&
{\ttfamily ... Option A is the only one that matches the structure of the
product.\newline <answer>A</answer>}
&
{\ttfamily <answer>The correct reactant ... is Option A. This option has a
structure that matches the product structure ...</answer>}
\\
\addlinespace
DFT, molecular weight
(index 1; gold C)
&
{\ttfamily ... The closest option to this calculated value is
337.310 g/mol.\newline <answer>C</answer>}
&
{\ttfamily ... the correct answer is:\newline D: 101.150 g/mol\newline
This discrepancy may be due to an error in the options ...}
\\
\bottomrule
\end{tabularx}
\end{table}

The representative outputs in Table~\ref{tab:baseline-collapse-cases} reveal
two complementary failure modes. In one SFT case, the
model continues to identify option A after Medical training but terminates
with only a closing answer tag, making an otherwise correct decision
unrecoverable by the task interface. On the same question, DFT places a
paragraph-long justification inside the answer field instead of the required
letter. Other DFT examples exhibit a genuine decision change: one molecular
weight question is answered correctly as C after Science training, but the
Medical-stage model miscounts the atoms, selects D, and attributes the
disagreement to an error in the provided options. The observed collapse
therefore combines loss of output-protocol adherence with degradation in
task-specific decision making. Both are consequential forms of functional
forgetting in a continually adapted model.

\subsubsection{Cross-Task Grid Configurations}
\label{app:cross-grid}

For each divergence geometry, we retain two configurations at every stage and
evaluate their Cartesian product under the Tool Use $\rightarrow$ Science
Q\&A $\rightarrow$ Medical sequence. Table~\ref{tab:cross-grid-hparams}
lists the peer-relative budget scale and interpolation clipping interval used
by each configuration. Here T, S, and M denote the Tool Use, Science Q\&A, and
Medical stages, respectively.

\begin{table}[t]
\centering
\caption{Configurations retained for the cross-task grids. The budget scale is
denoted by $\rho$ in the main text, and the clipping interval specifies
$[\beta_{\min},\beta_{\max}]$.}
\label{tab:cross-grid-hparams}
\small
\setlength{\tabcolsep}{5pt}
\begin{tabular}{llccc}
\toprule
Geometry & Stage & ID & $\rho$ & $[\beta_{\min},\beta_{\max}]$ \\
\midrule
\multirow{6}{*}{Forward KL}
& Tool    & T1 & 0.05 & $[0.00,0.95]$ \\
& Tool    & T2 & 0.05 & $[0.15,0.95]$ \\
& Science & S1 & 0.10 & $[0.20,0.85]$ \\
& Science & S2 & 0.05 & $[0.20,0.80]$ \\
& Medical & M1 & 0.10 & $[0.15,0.90]$ \\
& Medical & M2 & 0.05 & $[0.20,0.85]$ \\
\midrule
\multirow{6}{*}{Reverse KL}
& Tool    & T1 & 0.05 & $[0.25,1.00]$ \\
& Tool    & T2 & 0.05 & $[0.20,0.95]$ \\
& Science & S1 & 0.20 & $[0.15,0.80]$ \\
& Science & S2 & 0.20 & $[0.00,0.80]$ \\
& Medical & M1 & 0.05 & $[0.00,0.95]$ \\
& Medical & M2 & 0.20 & $[0.00,0.90]$ \\
\midrule
\multirow{6}{*}{Squared Hellinger}
& Tool    & T1 & 0.15 & $[0.15,1.00]$ \\
& Tool    & T2 & 0.05 & $[0.25,0.80]$ \\
& Science & S1 & 0.25 & $[0.20,0.90]$ \\
& Science & S2 & 0.25 & $[0.00,0.95]$ \\
& Medical & M1 & 0.10 & $[0.15,0.85]$ \\
& Medical & M2 & 0.20 & $[0.20,0.95]$ \\
\bottomrule
\end{tabular}
\end{table}

Tables~\ref{tab:cross-grid-forward}--\ref{tab:cross-grid-hellinger}
report the stage-wise results for every configuration in the three
$2{\times}2{\times}2$ grids. Each table expands from two Tool configurations
to four Tool--Science combinations and then to all eight Tool--Science--Medical
trajectories. Each stage block begins with the matched SDFT baseline in
absolute percentage, followed by the TRSD differences from that baseline in
percentage points. Bold rows are the trajectories reported in the main text.
The remaining rows are additional configurations included to assess robustness
across the grid.

\begin{table}[t]
\centering
\caption{Stage-wise Forward-KL TRSD cross-task grid. The first row of each
stage reports the matched SDFT baseline in percent; subsequent rows report
TRSD differences from this baseline in percentage points.}
\label{tab:cross-grid-forward}
\small
\setlength{\tabcolsep}{5pt}
\begin{tabular}{llrrrr}
\toprule
Stage & Configuration & $\Delta$ Tool & $\Delta$ Science & $\Delta$ Medical & $\Delta$ IFEval \\
\midrule
\multirow{3}{*}{After Tool}
& SDFT baseline & 63.92 & -- & -- & 44.14 \\
& \textbf{T1} & \textbf{+2.06} & -- & -- & \textbf{+13.67} \\
& T2 & +6.18 & -- & -- & +5.79 \\
\midrule
\multirow{5}{*}{After Science}
& SDFT baseline & 60.82 & 67.26 & -- & 38.34 \\
& T1$\times$S1 & -2.06 & +1.77 & -- & +6.49 \\
& \textbf{T1$\times$S2} & \textbf{+2.07} & \textbf{+0.00} & -- & \textbf{+9.53} \\
& T2$\times$S1 & -1.03 & +1.77 & -- & +2.14 \\
& T2$\times$S2 & +3.10 & -0.59 & -- & +0.95 \\
\midrule
\multirow{9}{*}{After Medical}
& SDFT baseline & 47.42 & 66.27 & 37.70 & 35.91 \\
& T1$\times$S1$\times$M1 & +9.28 & +0.59 & -0.70 & +3.58 \\
& T1$\times$S1$\times$M2 & +9.28 & +2.76 & +1.30 & +4.42 \\
& \textbf{T1$\times$S2$\times$M1} & \textbf{+10.31} & \textbf{+1.19} & \textbf{-0.50} & \textbf{+3.73} \\
& T1$\times$S2$\times$M2 & +8.25 & +0.40 & -0.30 & +4.02 \\
& T2$\times$S1$\times$M1 & +12.37 & +0.79 & +1.50 & +2.22 \\
& T2$\times$S1$\times$M2 & +9.28 & +0.40 & +0.10 & +0.59 \\
& T2$\times$S2$\times$M1 & +15.47 & +0.20 & +0.50 & +0.17 \\
& T2$\times$S2$\times$M2 & +15.47 & -2.17 & -0.40 & +1.51 \\
\bottomrule
\end{tabular}
\end{table}

\begin{table}[t]
\centering
\caption{Stage-wise Reverse-KL TRSD cross-task grid. The first row of each
stage reports the matched SDFT baseline in percent; subsequent rows report
TRSD differences from this baseline in percentage points.}
\label{tab:cross-grid-reverse}
\small
\setlength{\tabcolsep}{5pt}
\begin{tabular}{llrrrr}
\toprule
Stage & Configuration & $\Delta$ Tool & $\Delta$ Science & $\Delta$ Medical & $\Delta$ IFEval \\
\midrule
\multirow{3}{*}{After Tool}
& SDFT baseline & 64.95 & -- & -- & 43.80 \\
& T1 & +5.15 & -- & -- & +8.87 \\
& \textbf{T2} & \textbf{+2.06} & -- & -- & \textbf{+11.82} \\
\midrule
\multirow{5}{*}{After Science}
& SDFT baseline & 61.86 & 66.47 & -- & 36.63 \\
& T1$\times$S1 & +6.18 & +2.76 & -- & +8.18 \\
& T1$\times$S2 & +6.18 & +2.37 & -- & +9.77 \\
& \textbf{T2$\times$S1} & \textbf{+3.09} & \textbf{+2.37} & -- & \textbf{+7.63} \\
& T2$\times$S2 & +2.06 & +0.20 & -- & +8.96 \\
\midrule
\multirow{9}{*}{After Medical}
& SDFT baseline & 57.73 & 63.51 & 34.60 & 35.79 \\
& T1$\times$S1$\times$M1 & +0.00 & +1.18 & +3.60 & +3.63 \\
& T1$\times$S1$\times$M2 & +0.00 & +1.97 & +4.10 & +4.61 \\
& T1$\times$S2$\times$M1 & +1.03 & -0.79 & +3.40 & +4.03 \\
& T1$\times$S2$\times$M2 & +1.03 & +2.76 & +2.10 & +5.93 \\
& T2$\times$S1$\times$M1 & +0.00 & +5.13 & +4.50 & +2.98 \\
& \textbf{T2$\times$S1$\times$M2} & \textbf{+0.00} & \textbf{+3.75} & \textbf{+3.60} & \textbf{+5.42} \\
& T2$\times$S2$\times$M1 & -1.03 & +5.33 & +5.90 & +2.47 \\
& T2$\times$S2$\times$M2 & +0.00 & +2.37 & +6.40 & +4.23 \\
\bottomrule
\end{tabular}
\end{table}

\begin{table}[t]
\centering
\caption{Stage-wise Squared-Hellinger TRSD cross-task grid. The first row of
each stage reports the matched SDFT baseline in percent; subsequent rows report
TRSD differences from this baseline in percentage points.}
\label{tab:cross-grid-hellinger}
\small
\setlength{\tabcolsep}{5pt}
\begin{tabular}{llrrrr}
\toprule
Stage & Configuration & $\Delta$ Tool & $\Delta$ Science & $\Delta$ Medical & $\Delta$ IFEval \\
\midrule
\multirow{3}{*}{After Tool}
& SDFT baseline & 62.89 & -- & -- & 53.14 \\
& \textbf{T1} & \textbf{+9.27} & -- & -- & \textbf{+4.94} \\
& T2 & +6.18 & -- & -- & +5.32 \\
\midrule
\multirow{5}{*}{After Science}
& SDFT baseline & 60.82 & 68.44 & -- & 42.23 \\
& T1$\times$S1 & +7.22 & -0.20 & -- & +4.02 \\
& \textbf{T1$\times$S2} & \textbf{+7.22} & \textbf{+0.00} & -- & \textbf{+2.78} \\
& T2$\times$S1 & +3.10 & -0.39 & -- & +4.34 \\
& T2$\times$S2 & +3.10 & +2.17 & -- & +2.83 \\
\midrule
\multirow{9}{*}{After Medical}
& SDFT baseline & 51.55 & 63.91 & 39.80 & 38.12 \\
& T1$\times$S1$\times$M1 & +10.31 & +5.72 & -1.30 & +2.75 \\
& T1$\times$S1$\times$M2 & +8.24 & +2.95 & -1.80 & +1.71 \\
& T1$\times$S2$\times$M1 & +10.31 & +2.76 & -1.20 & +4.33 \\
& \textbf{T1$\times$S2$\times$M2} & \textbf{+6.18} & \textbf{+3.94} & \textbf{-0.70} & \textbf{+9.24} \\
& T2$\times$S1$\times$M1 & +4.12 & +1.97 & -2.10 & +9.52 \\
& T2$\times$S1$\times$M2 & +5.15 & +1.77 & -0.60 & +3.31 \\
& T2$\times$S2$\times$M1 & +4.12 & +3.15 & -1.00 & +1.07 \\
& T2$\times$S2$\times$M2 & +7.21 & +2.36 & +0.30 & +2.58 \\
\bottomrule
\end{tabular}
\end{table}

\subsection{InternLM2.5 Sequential Adaptation}
\label{app:internlm-cross}

\begin{figure}[t]
\centering
\includegraphics[width=\linewidth]{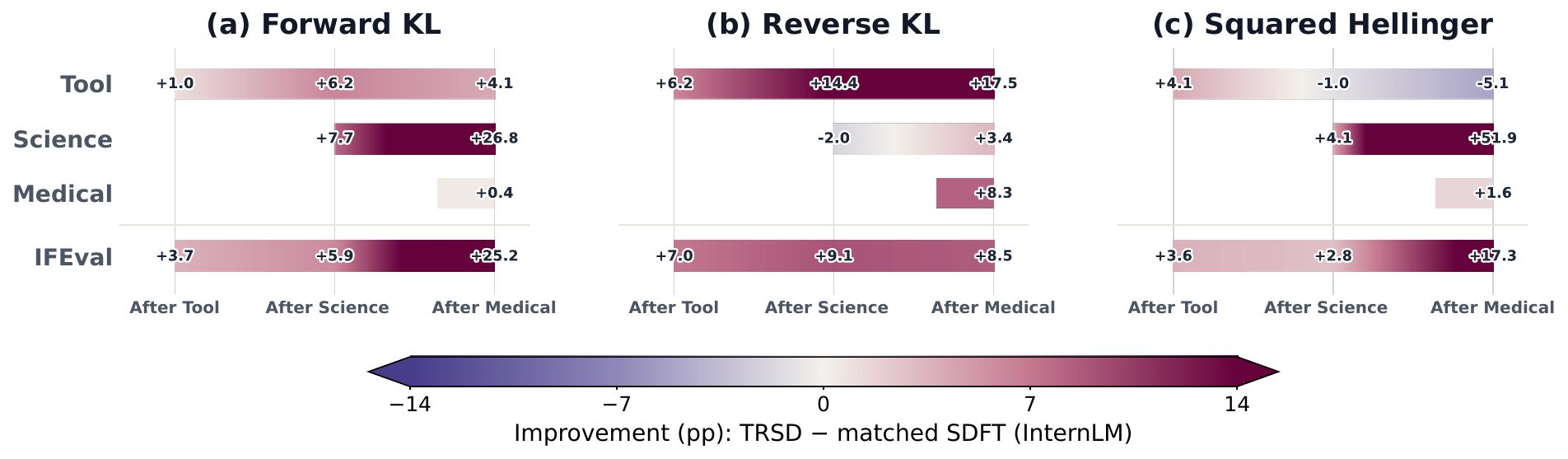}
\caption{Percentage-point improvements of InternLM2.5-7B-Chat TRSD over the
matched SDFT objective during sequential Tool Use $\rightarrow$ Science Q\&A
$\rightarrow$ Medical adaptation. Each panel corresponds to one divergence
geometry, and each stage shows the capabilities introduced up to that point
together with IFEval retention.}
\label{fig:continual-delta-ribbons-internlm}
\end{figure}

Figure~\ref{fig:continual-delta-ribbons-internlm} reports the selected
InternLM2.5-7B-Chat trajectory for each divergence relative to its matched
SDFT objective.

For each divergence, we retain two Tool and two Science configurations from
Table~\ref{tab:internlm-single-selected}, evaluate all four Tool--Science
combinations, and continue two selected Tool--Science parents with M1 and M2.
Thus, each table contains two Tool configurations, four Tool--Science
configurations, and four Tool--Science--Medical trajectories. The first row of
each stage gives the matched SDFT baseline in absolute percentage; all TRSD
rows report percentage-point differences from that baseline. Bold rows form
the trajectory shown in Figure~\ref{fig:continual-delta-ribbons-internlm}.

\begin{table}[t]
\centering
\caption{InternLM2.5 Forward-KL TRSD cross-task results.}
\label{tab:internlm-cross-forward}
\small
\setlength{\tabcolsep}{5pt}
\begin{tabular}{llrrrr}
\toprule
Stage & Configuration & $\Delta$ Tool & $\Delta$ Science & $\Delta$ Medical & $\Delta$ IFEval \\
\midrule
\multirow{3}{*}{After Tool}
& SDFT baseline & 48.45 & -- & -- & 46.59 \\
& \textbf{T1} & \textbf{+1.03} & -- & -- & \textbf{+3.66} \\
& T2 & +0.00 & -- & -- & +3.67 \\
\midrule
\multirow{5}{*}{After Science}
& SDFT baseline & 47.42 & 50.49 & -- & 37.32 \\
& \textbf{T1$\times$S1} & \textbf{+6.19} & \textbf{+7.69} & -- & \textbf{+5.87} \\
& T1$\times$S2 & +4.12 & +7.10 & -- & +3.58 \\
& T2$\times$S1 & +0.00 & +7.10 & -- & +3.65 \\
& T2$\times$S2 & -1.03 & +9.86 & -- & +3.50 \\
\midrule
\multirow{5}{*}{After Medical}
& SDFT baseline & 44.33 & 28.40 & 26.40 & 9.91 \\
& T1$\times$S1$\times$M1 & +4.12 & +26.63 & +0.40 & +25.22 \\
& \textbf{T1$\times$S1$\times$M2} & \textbf{+4.12} & \textbf{+26.82} & \textbf{+0.40} & \textbf{+25.22} \\
& T2$\times$S2$\times$M1 & +1.03 & +22.49 & +2.20 & +25.04 \\
& T2$\times$S2$\times$M2 & +1.03 & +23.87 & +1.50 & +25.84 \\
\bottomrule
\end{tabular}
\end{table}

\begin{table}[t]
\centering
\caption{InternLM2.5 Reverse-KL TRSD cross-task results.}
\label{tab:internlm-cross-reverse}
\small
\setlength{\tabcolsep}{5pt}
\begin{tabular}{llrrrr}
\toprule
Stage & Configuration & $\Delta$ Tool & $\Delta$ Science & $\Delta$ Medical & $\Delta$ IFEval \\
\midrule
\multirow{3}{*}{After Tool}
& SDFT baseline & 39.18 & -- & -- & 46.39 \\
& T1 & +8.24 & -- & -- & +8.43 \\
& \textbf{T2} & \textbf{+6.18} & -- & -- & \textbf{+6.98} \\
\midrule
\multirow{5}{*}{After Science}
& SDFT baseline & 36.08 & 60.36 & -- & 36.60 \\
& T1$\times$S1 & +13.40 & -2.56 & -- & +5.75 \\
& T1$\times$S2 & +14.43 & -4.14 & -- & +5.52 \\
& T2$\times$S1 & +16.49 & -0.79 & -- & +7.85 \\
& \textbf{T2$\times$S2} & \textbf{+14.43} & \textbf{-1.97} & -- & \textbf{+9.10} \\
\midrule
\multirow{5}{*}{After Medical}
& SDFT baseline & 36.08 & 50.49 & 23.60 & 27.34 \\
& T1$\times$S2$\times$M1 & +16.49 & +0.99 & +8.40 & +9.25 \\
& T1$\times$S2$\times$M2 & +16.49 & +0.99 & +8.00 & +9.28 \\
& \textbf{T2$\times$S2$\times$M1} & \textbf{+17.53} & \textbf{+3.35} & \textbf{+8.30} & \textbf{+8.47} \\
& T2$\times$S2$\times$M2 & +14.43 & +2.76 & +7.10 & +13.09 \\
\bottomrule
\end{tabular}
\end{table}

\begin{table}[t]
\centering
\caption{InternLM2.5 Squared-Hellinger TRSD cross-task results.}
\label{tab:internlm-cross-hellinger}
\small
\setlength{\tabcolsep}{5pt}
\begin{tabular}{llrrrr}
\toprule
Stage & Configuration & $\Delta$ Tool & $\Delta$ Science & $\Delta$ Medical & $\Delta$ IFEval \\
\midrule
\multirow{3}{*}{After Tool}
& SDFT baseline & 43.30 & -- & -- & 49.80 \\
& \textbf{T1} & \textbf{+4.12} & -- & -- & \textbf{+3.64} \\
& T2 & +2.06 & -- & -- & +4.79 \\
\midrule
\multirow{5}{*}{After Science}
& SDFT baseline & 46.39 & 54.24 & -- & 42.86 \\
& \textbf{T1$\times$S1} & \textbf{-1.03} & \textbf{+4.14} & -- & \textbf{+2.80} \\
& T1$\times$S2 & -2.06 & +1.38 & -- & +2.86 \\
& T2$\times$S1 & +1.03 & +1.78 & -- & +2.30 \\
& T2$\times$S2 & +0.00 & +2.76 & -- & +3.53 \\
\midrule
\multirow{5}{*}{After Medical}
& SDFT baseline & 46.39 & 0.00 & 29.10 & 23.81 \\
& T1$\times$S1$\times$M1 & -6.19 & +50.89 & -1.00 & +14.96 \\
& \textbf{T1$\times$S1$\times$M2} & \textbf{-5.15} & \textbf{+51.87} & \textbf{+1.60} & \textbf{+17.30} \\
& T1$\times$S2$\times$M1 & -5.15 & +52.66 & +1.40 & +14.24 \\
& T1$\times$S2$\times$M2 & -4.12 & +52.47 & +0.90 & +13.51 \\
\bottomrule
\end{tabular}
\end{table}

\subsection{Complete Single-Task Hyperparameter Grids}
\label{app:single-task-grids}

Tables~\ref{tab:single-grid-forward-tool}--\ref{tab:single-grid-hellinger-medical}
report all 311 Qwen2.5-7B-Instruct configurations used in the single-task
robustness analysis.
For every divergence geometry and target domain, we sweep two peer-relative
budget scales $\rho$ together with the corresponding clipping grid for
$[\beta_{\min},\beta_{\max}]$. Each table first reports the matched SDFT
baseline in absolute percentage, followed by the task-accuracy and aggregate
IFEval differences of every TRSD configuration from that baseline in
percentage points; no result is removed on the basis of either metric.

\paragraph{\textcolor{revisioncolor}{Task-shared forward-KL calibration.}}
\textcolor{revisioncolor}{To examine whether positive gains require a different calibration tuple for each task, we restrict attention to the 24 Qwen forward-KL tuples shared by the Tool Use, Science Q\&A, and Medical grids. We apply the same $(\rho,\beta_{\min},\beta_{\max})$ to all three tasks and average each metric's change over the matched SDFT baselines. Table~\ref{tab:common-forward-grid} reports the eight shared tuples with positive average changes in both task accuracy and IFEval.}

\begin{center}
\captionof{table}{\textcolor{revisioncolor}{Task-shared Qwen forward-KL calibration tuples with positive average changes across the three tasks.}}
\label{tab:common-forward-grid}
\small
\setlength{\tabcolsep}{9pt}
{\color{revisioncolor}
\begin{tabular}{@{}cccc@{}}
\toprule
$\rho$ & $[\beta_{\min},\beta_{\max}]$ & Mean $\Delta$ Acc. & Mean $\Delta$ IFEval \\
\midrule
0.10 & $[0.20,0.85]$ & +2.38 & +5.77 \\
0.05 & $[0.15,0.95]$ & +3.01 & +5.60 \\
0.10 & $[0.00,1.00]$ & +2.14 & +2.26 \\
0.10 & $[0.20,0.90]$ & +0.77 & +5.85 \\
0.05 & $[0.20,0.85]$ & +0.65 & +4.84 \\
0.05 & $[0.00,1.00]$ & +0.10 & +5.30 \\
0.05 & $[0.15,1.00]$ & +0.09 & +4.21 \\
0.05 & $[0.00,0.95]$ & +0.07 & +5.18 \\
\bottomrule
\end{tabular}
}
\end{center}

\textcolor{revisioncolor}{Thus, within the Qwen forward-KL setting, multiple task-shared tuples preserve the same overall effectiveness direction without selecting a separate calibration tuple for each task.}


\begin{table}[!htbp]
\centering
\caption{Qwen2.5-7B-Instruct single-task Forward KL TRSD sweep on Tool. The first row reports the matched SDFT baseline in percent; grid entries report TRSD differences in percentage points.}
\label{tab:single-grid-forward-tool}
\scriptsize
\setlength{\tabcolsep}{5pt}
\renewcommand{\arraystretch}{0.96}
\begin{tabular*}{\linewidth}{@{\extracolsep{\fill}}crrcrr@{}}
\toprule
\multicolumn{6}{c}{SDFT baseline (absolute): Task Acc.\ 63.92; IFEval 44.14} \\
\midrule
\multicolumn{3}{c}{$\rho=0.05$} & \multicolumn{3}{c}{$\rho=0.10$} \\
\cmidrule(lr){1-3}\cmidrule(lr){4-6}
$[\beta_{\min},\beta_{\max}]$ & $\Delta$ Acc. & $\Delta$ IFEval & $[\beta_{\min},\beta_{\max}]$ & $\Delta$ Acc. & $\Delta$ IFEval \\
\midrule
$[0.00,0.80]$ & -2.06 & +2.68 & $[0.00,0.80]$ & +0.00 & +0.46 \\
$[0.00,0.85]$ & -1.03 & +6.00 & $[0.00,0.85]$ & -3.10 & +2.21 \\
$[0.00,0.90]$ & -4.13 & +4.19 & $[0.00,0.90]$ & +1.03 & +1.32 \\
$[0.00,0.95]$ & +2.06 & +13.67 & $[0.00,0.95]$ & -4.13 & +3.97 \\
$[0.00,1.00]$ & +0.00 & +8.29 & $[0.00,1.00]$ & +5.15 & +0.71 \\
$[0.15,0.80]$ & +2.06 & +3.82 & $[0.15,0.80]$ & +2.06 & +4.83 \\
$[0.15,0.85]$ & +0.00 & +9.85 & $[0.15,0.85]$ & -1.03 & -1.22 \\
$[0.15,0.90]$ & -1.03 & +6.15 & $[0.15,0.90]$ & -5.16 & -0.15 \\
$[0.15,0.95]$ & +6.18 & +5.79 & $[0.15,0.95]$ & -8.25 & +2.12 \\
$[0.15,1.00]$ & +3.09 & +7.24 & $[0.15,1.00]$ & -2.06 & +0.14 \\
$[0.20,0.80]$ & +4.12 & +1.59 & $[0.20,0.80]$ & -2.06 & +4.02 \\
$[0.20,0.85]$ & +2.06 & +0.46 & $[0.20,0.85]$ & +3.09 & +3.17 \\
$[0.20,0.90]$ & -2.06 & +1.43 & $[0.20,0.90]$ & +1.03 & +9.36 \\
$[0.20,0.95]$ & +0.00 & +10.70 & $[0.20,0.95]$ & +0.00 & -0.27 \\
$[0.20,1.00]$ & -3.10 & +0.52 & $[0.20,1.00]$ & -4.13 & +8.10 \\
$[0.25,0.80]$ & +1.03 & +4.54 & $[0.25,0.80]$ & +2.06 & -0.04 \\
$[0.25,0.85]$ & +5.15 & +4.30 & $[0.25,0.85]$ & +0.00 & +3.68 \\
$[0.25,0.90]$ & +1.03 & +3.06 & $[0.25,0.90]$ & +3.09 & -0.83 \\
$[0.25,0.95]$ & -2.06 & +2.71 & $[0.25,0.95]$ & +0.00 & +3.39 \\
$[0.25,1.00]$ & +1.03 & +4.52 & $[0.25,1.00]$ & +6.18 & +0.58 \\
\bottomrule
\end{tabular*}
\end{table}

\begin{table}[!htbp]
\centering
\caption{Qwen2.5-7B-Instruct single-task Forward KL TRSD sweep on Science. The first row reports the matched SDFT baseline in percent; grid entries report TRSD differences in percentage points.}
\label{tab:single-grid-forward-science}
\scriptsize
\setlength{\tabcolsep}{5pt}
\renewcommand{\arraystretch}{0.96}
\begin{tabular*}{\linewidth}{@{\extracolsep{\fill}}crrcrr@{}}
\toprule
\multicolumn{6}{c}{SDFT baseline (absolute): Task Acc.\ 65.88; IFEval 45.60} \\
\midrule
\multicolumn{3}{c}{$\rho=0.05$} & \multicolumn{3}{c}{$\rho=0.10$} \\
\cmidrule(lr){1-3}\cmidrule(lr){4-6}
$[\beta_{\min},\beta_{\max}]$ & $\Delta$ Acc. & $\Delta$ IFEval & $[\beta_{\min},\beta_{\max}]$ & $\Delta$ Acc. & $\Delta$ IFEval \\
\midrule
$[0.00,0.80]$ & +0.98 & +1.59 & $[0.00,0.80]$ & +4.73 & -0.39 \\
$[0.00,0.85]$ & +0.39 & +2.38 & $[0.00,0.85]$ & +1.18 & +1.58 \\
$[0.00,0.90]$ & -0.99 & +1.43 & $[0.00,0.90]$ & -0.20 & +0.21 \\
$[0.00,0.95]$ & +2.76 & -1.01 & $[0.00,0.95]$ & +1.18 & +0.69 \\
$[0.00,1.00]$ & -0.20 & +1.05 & $[0.00,1.00]$ & +1.77 & -0.33 \\
$[0.15,0.80]$ & +1.77 & +1.45 & $[0.15,0.80]$ & +2.76 & +2.04 \\
$[0.15,0.85]$ & -1.19 & +5.29 & $[0.15,0.85]$ & +2.36 & +3.26 \\
$[0.15,0.90]$ & -2.37 & +2.85 & $[0.15,0.90]$ & +1.38 & +0.16 \\
$[0.15,0.95]$ & +2.96 & +2.95 & $[0.15,0.95]$ & +2.76 & -0.29 \\
$[0.15,1.00]$ & +0.39 & +0.60 & $[0.15,1.00]$ & +1.77 & -2.33 \\
$[0.20,0.80]$ & +2.36 & +6.52 & $[0.20,0.80]$ & +0.59 & +4.80 \\
$[0.20,0.85]$ & +0.59 & +1.71 & $[0.20,0.85]$ & +2.36 & +7.46 \\
$[0.20,0.90]$ & +1.97 & +0.18 & $[0.20,0.90]$ & +1.58 & +3.79 \\
$[0.20,0.95]$ & -0.40 & +0.86 & $[0.20,0.95]$ & +3.55 & -0.23 \\
$[0.20,1.00]$ & +2.36 & -0.78 & $[0.20,1.00]$ & +1.38 & +2.06 \\
$[0.25,0.80]$ & +2.17 & +0.98 & $[0.25,0.80]$ & +2.17 & +4.65 \\
$[0.25,0.85]$ & -0.79 & +6.49 & $[0.25,0.85]$ & -0.79 & +2.34 \\
$[0.25,0.90]$ & +2.56 & -0.41 & $[0.25,0.90]$ & +0.00 & +1.97 \\
$[0.25,0.95]$ & +2.17 & +1.23 & $[0.25,0.95]$ & +4.73 & +0.31 \\
$[0.25,1.00]$ & +2.17 & +7.09 & $[0.25,1.00]$ & +4.14 & +3.18 \\
\bottomrule
\end{tabular*}
\end{table}

\begin{table}[!htbp]
\centering
\caption{Qwen2.5-7B-Instruct single-task Forward KL TRSD sweep on Medical. The first row reports the matched SDFT baseline in percent; grid entries report TRSD differences in percentage points.}
\label{tab:single-grid-forward-medical}
\scriptsize
\setlength{\tabcolsep}{5pt}
\renewcommand{\arraystretch}{0.96}
\begin{tabular*}{\linewidth}{@{\extracolsep{\fill}}crrcrr@{}}
\toprule
\multicolumn{6}{c}{SDFT baseline (absolute): Task Acc.\ 40.20; IFEval 48.56} \\
\midrule
\multicolumn{3}{c}{$\rho=0.05$} & \multicolumn{3}{c}{$\rho=0.10$} \\
\cmidrule(lr){1-3}\cmidrule(lr){4-6}
$[\beta_{\min},\beta_{\max}]$ & $\Delta$ Acc. & $\Delta$ IFEval & $[\beta_{\min},\beta_{\max}]$ & $\Delta$ Acc. & $\Delta$ IFEval \\
\midrule
$[0.00,0.85]$ & -0.90 & +2.83 & $[0.00,0.85]$ & -0.90 & +9.84 \\
$[0.00,0.90]$ & -3.60 & +5.90 & $[0.00,0.90]$ & -4.50 & +8.46 \\
$[0.00,0.95]$ & -4.60 & +2.87 & $[0.00,0.95]$ & -2.80 & +7.23 \\
$[0.00,1.00]$ & +0.50 & +6.55 & $[0.00,1.00]$ & -0.50 & +6.41 \\
$[0.15,0.85]$ & -2.40 & +12.19 & $[0.15,0.85]$ & -1.70 & +0.85 \\
$[0.15,0.90]$ & +0.40 & +9.68 & $[0.15,0.90]$ & +0.70 & +12.35 \\
$[0.15,0.95]$ & -0.10 & +8.06 & $[0.15,0.95]$ & -1.50 & +6.57 \\
$[0.15,1.00]$ & -3.20 & +4.80 & $[0.15,1.00]$ & -0.60 & +10.69 \\
$[0.20,0.85]$ & -0.70 & +12.34 & $[0.20,0.85]$ & +1.70 & +6.68 \\
$[0.20,0.90]$ & -0.20 & +3.38 & $[0.20,0.90]$ & -0.30 & +4.39 \\
$[0.20,0.95]$ & -2.20 & +8.21 & $[0.20,0.95]$ & -1.60 & -1.85 \\
$[0.20,1.00]$ & -2.40 & +10.57 & $[0.20,1.00]$ & -3.60 & +4.71 \\
\bottomrule
\end{tabular*}
\end{table}

\begin{table}[!htbp]
\centering
\caption{Qwen2.5-7B-Instruct single-task Reverse KL TRSD sweep on Tool. The first row reports the matched SDFT baseline in percent; grid entries report TRSD differences in percentage points.}
\label{tab:single-grid-reverse-tool}
\scriptsize
\setlength{\tabcolsep}{5pt}
\renewcommand{\arraystretch}{0.96}
\begin{tabular*}{\linewidth}{@{\extracolsep{\fill}}crrcrr@{}}
\toprule
\multicolumn{6}{c}{SDFT baseline (absolute): Task Acc.\ 64.95; IFEval 43.80} \\
\midrule
\multicolumn{3}{c}{$\rho=0.05$} & \multicolumn{3}{c}{$\rho=0.20$} \\
\cmidrule(lr){1-3}\cmidrule(lr){4-6}
$[\beta_{\min},\beta_{\max}]$ & $\Delta$ Acc. & $\Delta$ IFEval & $[\beta_{\min},\beta_{\max}]$ & $\Delta$ Acc. & $\Delta$ IFEval \\
\midrule
$[0.00,0.80]$ & -1.03 & +10.05 & $[0.00,0.80]$ & -2.05 & +6.10 \\
$[0.00,0.85]$ & -4.13 & +5.62 & $[0.00,0.85]$ & -2.05 & +7.70 \\
$[0.00,0.90]$ & -3.09 & +7.40 & $[0.00,0.90]$ & -3.05 & +5.70 \\
$[0.00,0.95]$ & +5.15 & +7.02 & $[0.00,0.95]$ & -3.05 & +3.80 \\
$[0.00,1.00]$ & +0.00 & +9.02 & $[0.00,1.00]$ & -0.05 & +3.10 \\
$[0.15,0.80]$ & +3.09 & +4.92 & $[0.15,0.80]$ & -7.25 & +3.90 \\
$[0.15,0.85]$ & +3.09 & +5.76 & $[0.15,0.85]$ & -9.25 & +7.10 \\
$[0.15,0.90]$ & +0.00 & +5.39 & $[0.15,0.90]$ & -7.25 & +5.40 \\
$[0.15,0.95]$ & -2.06 & +5.93 & $[0.15,0.95]$ & -1.05 & +4.60 \\
$[0.15,1.00]$ & -2.06 & +5.96 & $[0.15,1.00]$ & -0.05 & +6.30 \\
$[0.20,0.80]$ & +1.03 & +6.47 & $[0.20,0.80]$ & +1.05 & +5.80 \\
$[0.20,0.85]$ & +3.09 & +10.27 & $[0.20,0.85]$ & -6.15 & +6.80 \\
$[0.20,0.90]$ & +3.09 & +7.81 & $[0.20,0.90]$ & +5.15 & +6.80 \\
$[0.20,0.95]$ & +2.06 & +11.82 & $[0.20,0.95]$ & +5.15 & +8.20 \\
$[0.20,1.00]$ & -3.09 & +9.15 & $[0.20,1.00]$ & -2.05 & +7.60 \\
$[0.25,0.80]$ & +1.03 & +5.57 & $[0.25,0.80]$ & -8.25 & +5.90 \\
$[0.25,0.85]$ & +4.12 & +8.30 & $[0.25,0.85]$ & -2.05 & +10.80 \\
$[0.25,0.90]$ & +5.15 & +7.19 & $[0.25,0.90]$ & +2.05 & +4.90 \\
$[0.25,0.95]$ & +3.09 & +7.89 & $[0.25,0.95]$ & -6.15 & +6.30 \\
$[0.25,1.00]$ & +5.15 & +8.87 & $[0.25,1.00]$ & -1.05 & +3.40 \\
\bottomrule
\end{tabular*}
\end{table}

\begin{table}[!htbp]
\centering
\caption{Qwen2.5-7B-Instruct single-task Reverse KL TRSD sweep on Science. The first row reports the matched SDFT baseline in percent; grid entries report TRSD differences in percentage points.}
\label{tab:single-grid-reverse-science}
\scriptsize
\setlength{\tabcolsep}{5pt}
\renewcommand{\arraystretch}{0.96}
\begin{tabular*}{\linewidth}{@{\extracolsep{\fill}}crrcrr@{}}
\toprule
\multicolumn{6}{c}{SDFT baseline (absolute): Task Acc.\ 67.06; IFEval 49.82} \\
\midrule
\multicolumn{3}{c}{$\rho=0.05$} & \multicolumn{3}{c}{$\rho=0.20$} \\
\cmidrule(lr){1-3}\cmidrule(lr){4-6}
$[\beta_{\min},\beta_{\max}]$ & $\Delta$ Acc. & $\Delta$ IFEval & $[\beta_{\min},\beta_{\max}]$ & $\Delta$ Acc. & $\Delta$ IFEval \\
\midrule
$[0.00,0.80]$ & +1.38 & +4.35 & $[0.00,0.80]$ & +0.24 & +5.58 \\
$[0.00,0.85]$ & +0.00 & +5.36 & $[0.00,0.85]$ & -3.16 & +3.18 \\
$[0.00,0.90]$ & -1.77 & +2.05 & $[0.00,0.90]$ & +0.04 & +4.78 \\
$[0.00,0.95]$ & +0.20 & +0.94 & $[0.00,0.95]$ & -0.36 & +3.28 \\
$[0.00,1.00]$ & -2.37 & +1.69 & $[0.00,1.00]$ & -0.56 & +5.78 \\
$[0.15,0.80]$ & -1.77 & -1.37 & $[0.15,0.80]$ & +0.54 & +6.08 \\
$[0.15,0.85]$ & -4.73 & +2.24 & $[0.15,0.85]$ & -0.56 & +4.98 \\
$[0.15,0.90]$ & -1.58 & +1.14 & $[0.15,0.90]$ & -1.56 & +4.58 \\
$[0.15,0.95]$ & +0.20 & +2.84 & $[0.15,0.95]$ & -1.36 & +3.98 \\
$[0.15,1.00]$ & -1.38 & +6.16 & $[0.15,1.00]$ & -0.36 & +5.78 \\
$[0.20,0.80]$ & -1.58 & -0.11 & $[0.20,0.80]$ & -0.16 & +5.78 \\
$[0.20,0.85]$ & +0.20 & +3.71 & $[0.20,0.85]$ & -0.56 & +3.48 \\
$[0.20,0.90]$ & -0.79 & +3.57 & $[0.20,0.90]$ & -2.16 & +4.58 \\
$[0.20,0.95]$ & -3.55 & +1.06 & $[0.20,0.95]$ & -0.16 & +4.18 \\
$[0.20,1.00]$ & -1.38 & +1.76 & $[0.20,1.00]$ & -0.16 & +5.78 \\
$[0.25,0.80]$ & +1.58 & -0.61 & $[0.25,0.80]$ & -0.36 & +4.58 \\
$[0.25,0.85]$ & -3.55 & +3.39 & $[0.25,0.85]$ & -2.76 & +2.98 \\
$[0.25,0.90]$ & -0.20 & +2.22 & $[0.25,0.90]$ & -0.16 & +3.28 \\
$[0.25,0.95]$ & -0.59 & +2.10 & $[0.25,0.95]$ & -0.16 & +4.18 \\
$[0.25,1.00]$ & +0.79 & +2.50 & $[0.25,1.00]$ & -1.16 & +6.78 \\
\bottomrule
\end{tabular*}
\end{table}

\begin{table}[!htbp]
\centering
\caption{Qwen2.5-7B-Instruct single-task Reverse KL TRSD sweep on Medical. The first row reports the matched SDFT baseline in percent; grid entries report TRSD differences in percentage points.}
\label{tab:single-grid-reverse-medical}
\scriptsize
\setlength{\tabcolsep}{5pt}
\renewcommand{\arraystretch}{0.96}
\begin{tabular*}{\linewidth}{@{\extracolsep{\fill}}crrcrr@{}}
\toprule
\multicolumn{6}{c}{SDFT baseline (absolute): Task Acc.\ 38.60; IFEval 49.01} \\
\midrule
\multicolumn{3}{c}{$\rho=0.05$} & \multicolumn{3}{c}{$\rho=0.20$} \\
\cmidrule(lr){1-3}\cmidrule(lr){4-6}
$[\beta_{\min},\beta_{\max}]$ & $\Delta$ Acc. & $\Delta$ IFEval & $[\beta_{\min},\beta_{\max}]$ & $\Delta$ Acc. & $\Delta$ IFEval \\
\midrule
$[0.00,0.85]$ & +1.60 & +7.02 & $[0.00,0.85]$ & -1.40 & +4.96 \\
$[0.00,0.90]$ & +1.00 & +6.88 & $[0.00,0.90]$ & +0.00 & +10.75 \\
$[0.00,0.95]$ & +3.70 & +5.72 & $[0.00,0.95]$ & +2.30 & +0.39 \\
$[0.00,1.00]$ & +2.50 & +4.08 & $[0.00,1.00]$ & +1.90 & +4.60 \\
$[0.15,0.85]$ & +2.50 & +3.79 & $[0.15,0.85]$ & -0.20 & +6.79 \\
$[0.15,0.90]$ & +2.30 & +5.90 & $[0.15,0.90]$ & +1.80 & +5.69 \\
$[0.15,0.95]$ & +1.60 & +5.99 & $[0.15,0.95]$ & +0.50 & +0.51 \\
$[0.15,1.00]$ & +0.30 & +3.16 & $[0.15,1.00]$ & +1.00 & +7.71 \\
$[0.20,0.85]$ & +1.00 & +1.40 & $[0.20,0.85]$ & +0.80 & +7.25 \\
$[0.20,0.90]$ & +2.00 & +3.33 & $[0.20,0.90]$ & +2.00 & +7.75 \\
$[0.20,0.95]$ & +1.30 & +4.41 & $[0.20,0.95]$ & +2.00 & +6.45 \\
$[0.20,1.00]$ & -0.80 & +6.12 & $[0.20,1.00]$ & +2.70 & +5.92 \\
\bottomrule
\end{tabular*}
\end{table}

\begin{table}[!htbp]
\centering
\caption{Qwen2.5-7B-Instruct single-task Squared Hellinger TRSD sweep on Tool. The first row reports the matched SDFT baseline in percent; grid entries report TRSD differences in percentage points.}
\label{tab:single-grid-hellinger-tool}
\scriptsize
\setlength{\tabcolsep}{5pt}
\renewcommand{\arraystretch}{0.96}
\begin{tabular*}{\linewidth}{@{\extracolsep{\fill}}crrcrr@{}}
\toprule
\multicolumn{6}{c}{SDFT baseline (absolute): Task Acc.\ 62.89; IFEval 53.14} \\
\midrule
\multicolumn{3}{c}{$\rho=0.05$} & \multicolumn{3}{c}{$\rho=0.15$} \\
\cmidrule(lr){1-3}\cmidrule(lr){4-6}
$[\beta_{\min},\beta_{\max}]$ & $\Delta$ Acc. & $\Delta$ IFEval & $[\beta_{\min},\beta_{\max}]$ & $\Delta$ Acc. & $\Delta$ IFEval \\
\midrule
$[0.00,0.80]$ & -2.07 & +2.59 & $[0.00,0.80]$ & -1.03 & +0.41 \\
$[0.00,0.85]$ & +1.03 & +3.38 & $[0.00,0.85]$ & +1.03 & -1.42 \\
$[0.00,0.90]$ & +0.00 & +4.52 & $[0.00,0.90]$ & +7.21 & +0.54 \\
$[0.00,0.95]$ & +2.06 & +8.03 & $[0.00,0.95]$ & +2.06 & +0.91 \\
$[0.00,1.00]$ & +3.09 & +3.73 & $[0.00,1.00]$ & +6.18 & +2.17 \\
$[0.15,0.80]$ & +3.09 & +3.09 & $[0.15,0.80]$ & +2.06 & +4.98 \\
$[0.15,0.85]$ & +6.18 & +1.61 & $[0.15,0.85]$ & +1.03 & +1.44 \\
$[0.15,0.90]$ & +3.09 & +1.54 & $[0.15,0.90]$ & -1.03 & +0.85 \\
$[0.15,0.95]$ & +2.06 & +1.91 & $[0.15,0.95]$ & +1.03 & +0.14 \\
$[0.15,1.00]$ & +0.00 & +1.65 & $[0.15,1.00]$ & +9.27 & +4.94 \\
$[0.20,0.80]$ & +3.09 & +3.75 & $[0.20,0.80]$ & -3.10 & +4.92 \\
$[0.20,0.85]$ & +5.15 & +4.93 & $[0.20,0.85]$ & +0.00 & +1.82 \\
$[0.20,0.90]$ & +2.06 & +3.46 & $[0.20,0.90]$ & +4.12 & +0.46 \\
$[0.20,0.95]$ & +2.06 & +4.35 & $[0.20,0.95]$ & +9.27 & +2.74 \\
$[0.20,1.00]$ & +5.15 & +3.20 & $[0.20,1.00]$ & +8.24 & +2.89 \\
$[0.25,0.80]$ & +6.18 & +5.32 & $[0.25,0.80]$ & +1.03 & +0.93 \\
$[0.25,0.85]$ & -2.07 & +0.46 & $[0.25,0.85]$ & +2.06 & +4.50 \\
$[0.25,0.90]$ & +4.12 & +0.36 & $[0.25,0.90]$ & +4.12 & +4.31 \\
$[0.25,0.95]$ & +2.06 & +0.48 & $[0.25,0.95]$ & +6.18 & +4.73 \\
$[0.25,1.00]$ & +4.12 & +1.40 & $[0.25,1.00]$ & +0.00 & -2.26 \\
\bottomrule
\end{tabular*}
\end{table}

\begin{table}[!htbp]
\centering
\caption{Qwen2.5-7B-Instruct single-task Squared Hellinger TRSD sweep on Science. The first row reports the matched SDFT baseline in percent; grid entries report TRSD differences in percentage points.}
\label{tab:single-grid-hellinger-science}
\scriptsize
\setlength{\tabcolsep}{5pt}
\renewcommand{\arraystretch}{0.96}
\begin{tabular*}{\linewidth}{@{\extracolsep{\fill}}crrcrr@{}}
\toprule
\multicolumn{6}{c}{SDFT baseline (absolute): Task Acc.\ 65.88; IFEval 49.72} \\
\midrule
\multicolumn{3}{c}{$\rho=0.15$} & \multicolumn{3}{c}{$\rho=0.25$} \\
\cmidrule(lr){1-3}\cmidrule(lr){4-6}
$[\beta_{\min},\beta_{\max}]$ & $\Delta$ Acc. & $\Delta$ IFEval & $[\beta_{\min},\beta_{\max}]$ & $\Delta$ Acc. & $\Delta$ IFEval \\
\midrule
$[0.00,0.80]$ & -2.96 & +0.19 & $[0.00,0.80]$ & -0.20 & +0.54 \\
$[0.00,0.85]$ & -0.20 & -0.33 & $[0.00,0.85]$ & +2.17 & +2.51 \\
$[0.00,0.90]$ & +1.38 & -0.37 & $[0.00,0.90]$ & -0.79 & +4.53 \\
$[0.00,0.95]$ & -3.36 & +1.58 & $[0.00,0.95]$ & +0.41 & +4.58 \\
$[0.00,1.00]$ & -1.78 & +3.13 & $[0.00,1.00]$ & -1.78 & +2.31 \\
$[0.15,0.80]$ & -1.58 & +1.27 & $[0.15,0.80]$ & +0.19 & +2.15 \\
$[0.15,0.85]$ & -2.37 & -2.23 & $[0.15,0.85]$ & -0.20 & +2.24 \\
$[0.15,0.90]$ & +0.00 & +0.49 & $[0.15,0.90]$ & -1.58 & +4.48 \\
$[0.15,0.95]$ & -1.97 & +1.21 & $[0.15,0.95]$ & -2.17 & +2.67 \\
$[0.15,1.00]$ & -2.17 & +2.43 & $[0.15,1.00]$ & -1.97 & +2.91 \\
$[0.20,0.80]$ & -1.58 & +0.64 & $[0.20,0.80]$ & -2.17 & +0.85 \\
$[0.20,0.85]$ & +0.00 & -2.20 & $[0.20,0.85]$ & +0.79 & +1.19 \\
$[0.20,0.90]$ & +0.19 & -0.13 & $[0.20,0.90]$ & +2.17 & +3.68 \\
$[0.20,0.95]$ & -1.58 & +2.73 & $[0.20,0.95]$ & +0.00 & +3.22 \\
$[0.20,1.00]$ & -1.97 & +3.24 & $[0.20,1.00]$ & -1.78 & +1.09 \\
$[0.25,0.80]$ & +0.59 & +2.43 & $[0.25,0.80]$ & -1.78 & +1.36 \\
$[0.25,0.85]$ & -2.37 & +1.04 & $[0.25,0.85]$ & +1.58 & +1.30 \\
$[0.25,0.90]$ & -1.58 & +4.22 & $[0.25,0.90]$ & -1.97 & +4.73 \\
$[0.25,0.95]$ & -1.58 & +1.59 & $[0.25,0.95]$ & +1.18 & +3.87 \\
$[0.25,1.00]$ & -3.95 & +2.35 & $[0.25,1.00]$ & -0.99 & +0.74 \\
\bottomrule
\end{tabular*}
\end{table}

\begin{table}[!htbp]
\centering
\caption{Qwen2.5-7B-Instruct single-task Squared Hellinger TRSD sweep on Medical. The first row reports the matched SDFT baseline in percent; grid entries report TRSD differences in percentage points.}
\label{tab:single-grid-hellinger-medical}
\scriptsize
\setlength{\tabcolsep}{5pt}
\renewcommand{\arraystretch}{0.96}
\begin{tabular*}{\linewidth}{@{\extracolsep{\fill}}crrcrr@{}}
\toprule
\multicolumn{6}{c}{SDFT baseline (absolute): Task Acc.\ 37.60; IFEval 55.73} \\
\midrule
\multicolumn{3}{c}{$\rho=0.10$} & \multicolumn{3}{c}{$\rho=0.20$} \\
\cmidrule(lr){1-3}\cmidrule(lr){4-6}
$[\beta_{\min},\beta_{\max}]$ & $\Delta$ Acc. & $\Delta$ IFEval & $[\beta_{\min},\beta_{\max}]$ & $\Delta$ Acc. & $\Delta$ IFEval \\
\midrule
$[0.00,0.85]$ & +3.40 & +4.63 & $[0.00,0.85]$ & +2.60 & +6.56 \\
$[0.00,0.90]$ & -0.20 & +1.01 & $[0.00,0.90]$ & +2.90 & +4.18 \\
$[0.00,0.95]$ & +0.60 & +3.92 &  &  &  \\
$[0.00,1.00]$ & +3.00 & +5.96 & $[0.00,1.00]$ & +2.30 & +0.37 \\
$[0.15,0.85]$ & +2.60 & +7.04 & $[0.15,0.85]$ & +1.90 & +5.75 \\
$[0.15,0.90]$ & +0.80 & +0.76 & $[0.15,0.90]$ & -0.70 & +3.70 \\
$[0.15,0.95]$ & -0.20 & -2.99 & $[0.15,0.95]$ & +2.80 & +0.52 \\
$[0.15,1.00]$ & +2.50 & +0.46 & $[0.15,1.00]$ & +2.00 & -3.39 \\
$[0.20,0.85]$ & +1.10 & -3.31 & $[0.20,0.85]$ & +2.60 & +0.04 \\
$[0.20,0.90]$ & +1.50 & +7.81 & $[0.20,0.90]$ & +2.10 & -0.65 \\
$[0.20,0.95]$ & +3.50 & +0.64 & $[0.20,0.95]$ & +4.00 & +4.97 \\
$[0.20,1.00]$ & +2.00 & -0.08 & $[0.20,1.00]$ & +1.50 & +0.67 \\
\bottomrule
\end{tabular*}
\end{table}

\clearpage
\subsection{\textcolor{revisioncolor}{Additional Fixed-$\beta$ and Sequential DH-KL Controls}}
\label{app:control-baselines}

\textcolor{revisioncolor}{The matched fixed coefficients in Table~\ref{tab:control-baselines} are obtained from the corresponding completed TRSD trajectories. To evaluate pre-specified global coefficients, we additionally sweep fixed $\beta\in\{1.0,0.8,0.6,0.4,0.2\}$ under forward KL, where $\beta=1$ recovers the original SDFT teacher.}

\begin{center}
\centering
\captionof{table}{\textcolor{revisioncolor}{Forward-KL comparison with pre-specified fixed-global-$\beta$ controls on Qwen2.5-7B-Instruct.}}
\label{tab:fixed-beta-sweep}
\small
\setlength{\tabcolsep}{5pt}
{\color{revisioncolor}
\begin{tabular*}{\textwidth}{@{\extracolsep{\fill}}llrrrrrr@{}}
\toprule
Task & Metric & TRSD & $\beta=1.0$ & $\beta=0.8$ & $\beta=0.6$ & $\beta=0.4$ & $\beta=0.2$ \\
\midrule
\multirow{2}{*}{Tool Use}
& Acc.   & 65.98 & 63.92 & 63.92 & \textbf{70.10} & 67.01 & 63.92 \\
& IFEval & \textbf{57.81} & 44.14 & 41.75 & 42.81 & 43.80 & 50.40 \\
\midrule
\multirow{2}{*}{Science Q\&A}
& Acc.   & 68.24 & 65.88 & 67.85 & \textbf{70.41} & 66.27 & 65.29 \\
& IFEval & 53.06 & 45.60 & 46.96 & 44.35 & 52.27 & \textbf{54.27} \\
\midrule
\multirow{2}{*}{Medical}
& Acc.   & \textbf{40.90} & 40.20 & 39.70 & \textbf{40.90} & 38.20 & 38.00 \\
& IFEval & \textbf{60.91} & 48.56 & 55.37 & 55.95 & 53.44 & 53.80 \\
\bottomrule
\end{tabular*}
}
\end{center}

\textcolor{revisioncolor}{TRSD achieves higher IFEval in 14 of the 15 fixed-$\beta$ comparisons. The only exception is Science Q\&A at $\beta=0.2$, which improves IFEval by 1.21 points but reduces task accuracy by 2.95 points relative to TRSD; TRSD retains the higher joint score in this case. The strongest fixed coefficient varies across tasks and metrics.}

\begin{center}
\centering
\captionof{table}{\textcolor{revisioncolor}{Sequential forward-KL comparison between DH-KL and the TRSD trajectory reported in Figure~\ref{fig:continual-delta-ribbons}. DH-KL rows report absolute percentages, and TRSD rows report percentage-point differences from DH-KL.}}
\label{tab:sequential-dhkl}
\small
\setlength{\tabcolsep}{6pt}
{\color{revisioncolor}
\begin{tabular*}{\textwidth}{@{\extracolsep{\fill}}llrrrr@{}}
\toprule
Stage & Configuration & Tool & Science & Medical & IFEval \\
\midrule
After Tool
& DH-KL & 71.13 & -- & -- & 49.63 \\
& TRSD $\Delta$ & -5.15 & -- & -- & +8.18 \\
\midrule
After Science
& DH-KL & 59.79 & 70.41 & -- & 39.24 \\
& TRSD $\Delta$ & +3.10 & -3.15 & -- & +8.63 \\
\midrule
After Medical
& DH-KL & 56.70 & 65.48 & 38.50 & 36.44 \\
& TRSD $\Delta$ & +1.03 & +1.98 & -1.30 & +3.20 \\
\bottomrule
\end{tabular*}
}
\end{center}

\paragraph{\textcolor{revisioncolor}{Milder adaptation settings.}}
\textcolor{revisioncolor}{Table~\ref{tab:milder-training-seeds} provides the per-seed results underlying Table~\ref{tab:milder-training-controls}. P-S, I-S, P-L, and I-L denote prompt- and instruction-level IFEval accuracy under strict and loose evaluation, respectively.}

\begin{center}
\centering
\captionof{table}{\textcolor{revisioncolor}{Per-seed forward-KL Tool Use results under one-epoch adaptation on Qwen2.5-7B-Instruct. Tool Use contains 97 examples, and all values are percentages.}}
\label{tab:milder-training-seeds}
\scriptsize
\setlength{\tabcolsep}{3.4pt}
\renewcommand{\arraystretch}{1.05}
{\color{revisioncolor}
\begin{tabular*}{\textwidth}{@{\extracolsep{\fill}}llrrrrrrr@{}}
\toprule
Learning rate & Method & Seed & Tool Acc. & P-S & I-S & P-L & I-L & IFEval mean \\
\midrule
\multirow{6}{*}{$1{\times}10^{-5}$}
& SDFT & 42 & 61.86 & 53.42 & 64.75 & 57.30 & 68.47 & 60.98 \\
& SDFT & 43 & 64.95 & 52.31 & 64.75 & 56.75 & 68.47 & 60.57 \\
& SDFT & 44 & 61.86 & 50.09 & 62.47 & 55.08 & 66.79 & 58.61 \\
& TRSD & 42 & 64.95 & 55.64 & 66.67 & 61.18 & 70.86 & 63.59 \\
& TRSD & 43 & 63.92 & 55.64 & 66.43 & 60.26 & 70.14 & 63.12 \\
& TRSD & 44 & 67.01 & 57.67 & 68.23 & 61.37 & 71.10 & 64.59 \\
\midrule
\multirow{6}{*}{$5{\times}10^{-6}$}
& SDFT & 42 & 61.86 & 52.68 & 64.63 & 57.67 & 68.71 & 60.92 \\
& SDFT & 43 & 60.82 & 53.97 & 65.23 & 57.49 & 68.71 & 61.35 \\
& SDFT & 44 & 56.70 & 53.60 & 64.99 & 58.04 & 69.30 & 61.48 \\
& TRSD & 42 & 63.92 & 57.12 & 67.87 & 61.55 & 71.82 & 64.59 \\
& TRSD & 43 & 60.82 & 56.19 & 67.03 & 61.55 & 71.34 & 64.03 \\
& TRSD & 44 & 62.89 & 56.56 & 67.27 & 61.00 & 70.98 & 63.95 \\
\bottomrule
\end{tabular*}
}
\end{center}

\clearpage
\section{Expanded Related Work}
\label{app:related-work}

\paragraph{Continual adaptation and forgetting.}
Continual learning studies how a model can acquire new knowledge and skills
without erasing capabilities learned previously~\citep{delange2021continual}.
Classical approaches mitigate forgetting through mechanisms such as parameter
regularization and knowledge preservation~\citep{kirkpatrick2017overcoming,li2018learning}.
The challenge remains pronounced in language models, where sequential
adaptation can degrade both previously learned tasks and broad
instruction-following capabilities~\citep{wang2023trace}. Recent studies
further show that reinforcement fine-tuning and on-policy data can preserve
prior behavior more effectively than conventional supervised
adaptation~\citep{lai2026reinforcementfinetuningnaturallymitigates,shenfeld2025razor,chen2025retaining}.
Complementary recent work introduces on-policy replay as a data-level
mechanism for preserving historical behavior during continual supervised
fine-tuning~\citep{chen2026onpolicyreplay}. Our work instead examines a
distinct source of forgetting within on-policy self-distillation: the
sample-wise divergence induced by the demonstration-conditioned teacher.

\paragraph{On-policy and contextual self-distillation.}
On-policy learning reduces the mismatch between training and inference by
optimizing on trajectories induced by the learner
itself~\citep{ross2011reduction,agarwal2024onpolicy}. Context distillation
instead transfers behavior elicited by additional information into a model
operating without that context~\citep{snell2022learning}, while earlier
self-distillation approaches construct model-aligned offline targets through
self-generated rewriting~\citep{yang2024selfdistillation}. Recent methods form an on-policy self-teacher from reasoning traces or other
contextual information, such as feedback on the model's own
attempt~\citep{zhao2026selfdistilled,hubotter2026reinforcement,ye2026onpolicycontext}.
Their focus is constructing this teacher so the student can absorb privileged
context along its own trajectories. SDFT instead uses a
demonstration-conditioned teacher for continual adaptation, replacing one-hot
supervision so a new skill can be learned with less disruption of prior
behavior~\citep{sdft}. Our focus is the heavy tail that remains: the teacher stays close to the student on most examples, while large divergences on the remaining examples contribute disproportionately to forgetting. We
constrain the teacher sample by sample, so the new skill is acquired while improving the retention of
previously learned capabilities.

\paragraph{Trust-region and divergence-aware teacher construction.}
Trust-region methods stabilize policy optimization by limiting the movement
induced by each update~\citep{schulman2015trust}. Recent work extends this
principle to on-policy distillation. Trust Region Policy Distillation (TOP-D)
directly interpolates an external teacher with the current student in
probability space, using a fixed global coefficient to bound the log-ratio
reward and support efficient internal optimization~\citep{xie2026trustregion}.
TRSD shares the broader idea of moderating teacher-induced updates, but
derives the effective teacher from a divergence-constrained fidelity problem.
The resulting path depends on the chosen $f$-divergence, and its interpolation
coefficient adapts to the divergence geometry of each example. This
formulation connects TRSD's trust-region-constrained teacher construction to
the heavy-tailed self-teacher shifts that arise in continual adaptation,
rather than to teacher--student capacity gaps or optimization variance alone.

\end{document}